\ifdefined\pdfoutput\pdfoutput=1\fi
\documentclass{article}

\usepackage{microtype}
\usepackage{graphicx}
\usepackage{subcaption}
\usepackage{booktabs}
\usepackage{placeins}

\PassOptionsToPackage{hyphens}{url}
\usepackage{hyperref}

\usepackage[preprint]{icml2026}

\usepackage{amsmath}
\usepackage{amssymb}
\usepackage{amsthm}
\newtheorem{proposition}{Proposition}

\usepackage{multirow}
\usepackage{colortbl}
\usepackage{xspace}
\usepackage[capitalize,noabbrev]{cleveref}
\usepackage{tikz}
\usetikzlibrary{arrows.meta,decorations.pathreplacing,positioning}

\newcommand{\method}{FreeLong\xspace}

\newcommand{\tauval}{$\tau$\xspace}
\definecolor{oursrow}{HTML}{E2F3EA}
\newcommand{\ourrow}{\rowcolor{oursrow}}
\newcolumntype{F}{>{\columncolor{oursrow}}r}
\newcommand{\best}[1]{\textbf{#1}}

\icmltitlerunning{Far, Not Just Long: Long-Context Speculative Decoding}

\begin{document}

\twocolumn[
  \icmltitle{Far, Not Just Long: \\
    What Limits Long-Context Speculative Decoding}

  \begin{icmlauthorlist}
    \icmlauthor{Xiaolin Lin}{tuda}
    \icmlauthor{Kai-Chiang Wu}{nycu}
    \icmlauthor{Freddy Gabbay}{huji}
    \icmlauthor{Shaoyi Huang}{stevens}
    \icmlauthor{Bing Li}{ilmenau}
    \icmlauthor{Grace Li Zhang}{tuda}
  \end{icmlauthorlist}

  \icmlaffiliation{tuda}{TU Darmstadt}
  \icmlaffiliation{nycu}{NYCU}
  \icmlaffiliation{huji}{The Hebrew University of Jerusalem}
  \icmlaffiliation{stevens}{Stevens Institute of Technology}
  \icmlaffiliation{ilmenau}{TU Ilmenau}

  \icmlcorrespondingauthor{Xiaolin Lin}{xiaolin.lin@tu-darmstadt.de}

  \icmlkeywords{Speculative Decoding, Long Context, Training-Free, Efficient Inference}

  \vskip 0.3in
]

\printAffiliationsAndNotice{}

% ===== BEGIN latex/0_Abstract.tex =====
\begin{abstract}
Speculative decoding speeds up large language models: a small drafter proposes several tokens, and the target model verifies them in one step.
However, the acceptance of widely used drafters drops sharply on long inputs that the target handles well.
We find that this drop comes mainly from distance: a drafter keeps its acceptance while the text it needs lies well within its \emph{effective range}, the farthest distance it met in training and can attend to, and loses much of it once this text lies farther back.
A longer input also lowers acceptance, but less.
We observe this \emph{proximity law} in EAGLE-3, DFlash and DSpark drafters of several targets, whether training or an attention window sets the range.
It leads to a \emph{placement principle}: a method restores much of the lost acceptance when it places the needed text within the effective range.
As one way to apply this principle, we propose \method, a training-free and lossless method that moves the needed text into the drafter's effective range.
The target picks the needed sentences with its own attention, and the drafter reads only these sentences and the most recent tokens, in a 2K-token working set.
Across ten released drafters at 32K and 128K tokens, \method raises acceptance to 1.8--2.6$\times$ that of the original drafters on RULER and 1.2--2.6$\times$ on AgentLongBench.
In SGLang, it decodes 1.6--6.6$\times$ faster than the target alone and 1.2--2.3$\times$ faster than the original drafters.
\end{abstract}
% ===== END latex/0_Abstract.tex =====

% ===== BEGIN latex/1_Introduction.tex =====
\section{Introduction}
\label{sec:intro}

\begin{figure}[t]
  \centering
  \includegraphics[width=\linewidth]{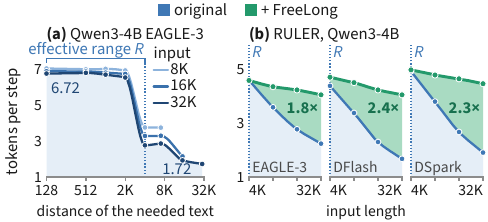}
  \caption{\textbf{The target accepts fewer tokens when the needed text is far; \method moves it close.} (a)~We insert eight numbers into a long text at different distances before its end and ask the model to repeat these numbers (target Qwen3-4B, drafter EAGLE-3). Acceptance length (tokens per step) falls sharply once the numbers lie beyond the drafter's effective range $R$, here its training length of 4K. Within this range, it changes little as the input grows from 8K to 32K (one line per input length). (b)~RULER (13 tasks): acceptance length falls as the input grows, but much less with \method (factors: gain at 32K). Dots are measurements.}
  \label{fig:teaser}
\end{figure}

Large language models (LLMs) take inputs of hundreds of thousands of tokens, such as code repositories and long agent histories~\citep{rando2025longcodebench,fang2026agentlongbench,wang2025basis}.
Their autoregressive decoding produces one token per step, and each step reads the cached keys and values of the whole input~\citep{TriForce}, which makes decoding slow on long inputs.
Speculative decoding~\citep{leviathan2023fast,chen2023accelerating} saves many of these steps: a small \emph{drafter} generates the next few tokens, and the large \emph{target} model verifies all of them in a single step and keeps them up to the first mistake.
However, the acceptance of widely used drafters such as EAGLE-3, DFlash and DSpark drops sharply on long inputs~\citep{SpecExtend,OWL}, as \cref{fig:teaser}b shows, although the target handles these inputs well.

Existing remedies either train the drafter on longer inputs or give a released drafter less to read.
Training the drafter on longer inputs~\citep{LongSpec,chen2026dflash} gets more tokens accepted, but it needs scarce long data and much more memory~\citep{LongSpec} and is repeated for every target, so released drafters are trained on much shorter inputs than their targets read.
Training-free methods instead let the drafter read only the most recent tokens~\citep[Windowed;][]{jafari2026long} or chunks that the target picks~\citep[SpecExtend;][]{SpecExtend}.
A long input, however, does two things to the drafter at once: it gives the drafter more to read, and it pushes the text the drafter needs farther back.
Neither approach tests which of the two lowers acceptance.
The answer decides the fix: if it is the length, the drafter should read less; if it is the distance, the text it needs should be brought closer.

We find that distance matters more than the input length.
When we insert the text the drafter needs at different distances into inputs of different lengths, moving this text farther back lowers acceptance more than lengthening the input around it (\cref{fig:teaser}a).
Acceptance stays high while this text lies well within the drafter's \emph{effective range}, the farthest distance it met in training and can attend to, and collapses once it lies farther back.
We call this pattern the \emph{proximity law}.
We observe it in EAGLE-3, DFlash and DSpark drafters of several targets, including drafters trained on 40K-token inputs that mostly attend to the last 4K tokens.

Two causes lie behind this law, and both also limit LLMs beyond their training length~\citep{han2024lminfinite,xiao2024infllm}.
First, beyond the drafter's effective range, the needed text lies at distances it never met in training or outside its attention window, and its attention on this text falls.
Second, within this range, every unrelated token takes part of the drafter's attention, so a long input dilutes it, but this matters less.

The law leads to a \emph{placement principle}: a method restores much of the lost acceptance when it places the needed text within the drafter's effective range, regardless of how it chooses this text.
If the drafter also reads little else, dilution stays small.

As one way to apply this principle, we propose \method, a training-free and lossless method that moves the needed text into the drafter's effective range.
Since the target handles long inputs well, \method lets it choose the needed text.
After every step, the target picks whole sentences with its semantic retrieval heads~\citep{CompressKV}, the heads that can attend to a fact placed in a long input and to the text around it.
\method places these sentences just before the most recent tokens, with their positions renumbered so that the drafter sees them as nearby text.
The drafter then reads only these sentences and the most recent tokens, in a 2K-token \emph{working set}.

We evaluate \method with ten released drafters across six targets on RULER~\citep{hsieh2024ruler}, AgentLongBench~\citep{fang2026agentlongbench}, AIME reasoning traces~\citep{AIME} and two code tasks, SWE-bench~\citep{jimenez2024swebench} and LoCoDiff~\citep{abanteai2025locodiff}, with inputs of up to 256K tokens.
On RULER, AgentLongBench and the two code tasks, every drafter gets more tokens accepted on average with \method than with the original drafter, Windowed or SpecExtend (\cref{tab:main,tab:swebench}).
On RULER at 32K, \method lifts Qwen3-4B DFlash from 1.67 to 4.03 tokens per step, against 1.96 with Windowed and 2.41 with SpecExtend.
On AgentLongBench at 128K, it lifts the Qwen3.5-9B drafter, trained on 40K-token inputs, from 5.42 to 7.48.
In AIME reasoning, steps of Qwen3-4B DFlash that need text from over 8K tokens back rise from 2.43 to 4.54 tokens per step (\cref{tab:aime-distance}).
Training-free length extrapolation~\citep{su2023rerope} and fine-tuning the drafter on long texts take Qwen3-4B DFlash to 3.19 and 3.32 on RULER at 32K, below the 4.03 of \method (\cref{sec:alternatives}).
Our contributions are as follows:
\begin{itemize}
  \item We identify the proximity law: a drafter keeps its acceptance while the text it needs lies well within its effective range, and loses much of it once this text lies farther back. With the needed text within the range, a longer input lowers acceptance less than moving this text beyond it (\cref{sec:proximity}).
  \item We state a placement principle and test it on eight ways of choosing what the drafter reads: acceptance follows how often the needed text is in range (\cref{sec:alternatives}).
  \item We propose \method, a training-free and lossless method that lets the target layer where retrieval is strongest choose the text the drafter needs and moves it into the drafter's effective range (\cref{sec:method}). Across ten released drafters, it raises acceptance to 1.8--2.6$\times$ that of the original drafters on RULER and 1.2--2.6$\times$ on AgentLongBench. In SGLang, it decodes 1.6--6.6$\times$ faster than the target alone (\cref{sec:experiments}).
\end{itemize}
% ===== END latex/1_Introduction.tex =====

% ===== BEGIN latex/3_Proximity.tex =====
\section{Preliminaries}
\label{sec:background}
In each decoding step of speculative decoding, the drafter proposes the next few tokens, and the target checks all of them in one forward pass.
Under greedy decoding, the target accepts the proposed tokens up to the first one that differs from its own choice and then adds one token of its own, so every step produces at least one token.
When the target samples, as on AgentLongBench and AIME, speculative sampling accepts each draft token with a probability that keeps the target's output distribution unchanged~\citep{leviathan2023fast,chen2023accelerating}.
We report the \emph{acceptance length} $\tau$: the average number of tokens a step produces, that is, the accepted draft tokens plus the one the target adds.
If a step of the target costs $c_T$ and drafting costs $c_D$, the speedup over autoregressive decoding is
\begin{equation}
  S \approx \frac{\tau \, c_T}{c_T + c_D}.
  \label{eq:speedup}
\end{equation}
The speedup rises with $\tau$ and falls as $c_D$ grows relative to $c_T$. Long inputs lower $\tau$, which \cref{sec:proximity} studies. The drafting cost $c_D$ also grows with the input length $L$, since the drafters we study, EAGLE-3~\citep{li2025eagle3scalinginferenceacceleration}, DFlash~\citep{chen2026dflash} and DSpark~\citep{cheng2026dspark}, attend over the target's hidden states of every input token.

\section{What Lowers Acceptance on Long Inputs}
\label{sec:proximity}

A long input gives a drafter more to read and usually pushes the text it needs farther back.
In \cref{sec:distance-task}, we separate these two effects with a task that sets the distance of this text and the input length independently.
We find that the distance matters more: acceptance collapses once the needed text lies farther back than the drafter met in training or can attend to, while a longer input lowers it less (\cref{sec:distance-not-length}).
\Cref{sec:exposure} traces this to two causes and derives what a fix needs.

\subsection{A Controlled Distance Task}
\label{sec:distance-task}

To set the distance and the input length independently, we insert a \emph{needle}, a short text that the answer must reproduce, into a long \emph{haystack} of other text.
The needle is followed by $d$ more tokens up to the end of the input, so the drafter has to look at least $d$ tokens back for it, and the whole input has $L$ tokens.
We use eight values of $d$ (128, 512, 1K, 2K, 4K, 7K, 15K and 30K tokens, with 1K = 1,024) and three values of $L$ (8K, 16K and 32K), pairing each length with every distance that fits into it: 21 combinations, or \emph{cells}.
In each cell, the target answers the same 50 examples greedily, and we record the drafter's acceptance length $\tau$.

Three families of needles run from pure repetition to question answering.
In the \emph{numbers} and \emph{passage} families, eight random 7-digit numbers or a Wikipedia passage sit in the essays that RULER~\citep{hsieh2024ruler} uses as its haystack, and the instruction asks for them word for word.
In the \emph{multi-doc QA} family, the needle is the document that answers a question of \citet{liu2024lost}, placed among retrieved and unrelated documents, and the model answers and then quotes the sentence that supports its answer.

We test 12 drafters as their authors released them, so their training lengths differ: the DFlash, DSpark and EAGLE-3 drafters~\citep{cheng2026dspark} for Qwen3-4B, Qwen3-8B and Qwen3-14B~\citep{qwen3} were trained on sequences of up to 4K tokens, and the DFlash drafters for Qwen3.5-9B and -27B~\citep{chen2026dflash} on 40K-token inputs.
Some drafters attend only to the most recent tokens in most of their layers: four of the five layers of the DFlash drafter for Qwen3.6-27B see only the last 2K tokens.
As \cref{sec:appendix-distance} shows, at every distance the targets repeat the numbers correctly in 98--100\% of the examples and the passage in 78--94\% (three targets at 32K), so moving the needle back does not make the task harder for them.

\subsection{Distance Matters More Than Length}
\label{sec:distance-not-length}
\label{sec:knee}

\begin{figure}[t]
  \centering
  \includegraphics[width=\linewidth]{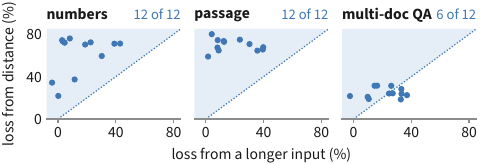}
  \caption{One dot per drafter. $y$: loss in $\tau$ (\%) as the needle moves from 128 to 30K tokens back; $x$: loss as the input grows from 8K to 32K. Above the diagonal (counts at top), distance costs more.}
  \label{fig:distance-length}
\end{figure}

\Cref{fig:distance-length} compares two changes for each drafter and needle family: moving the needle from 128 to 30K tokens back in a 32K input, and growing the input from 8K to 32K with the needle 512 tokens back.
For 30 of the 36 pairs of drafter and needle family, moving the needle back lowers $\tau$ more than lengthening the input.
The other six are Qwen3 drafters on multi-doc QA, where about a third to a half of the target's answers quote a document other than the needle, so moving the needle leaves the text the drafter has to reproduce in place. \Cref{sec:appendix-distance} compares the two in more detail.

\begin{figure*}[t]
  \centering
  \includegraphics[width=\textwidth]{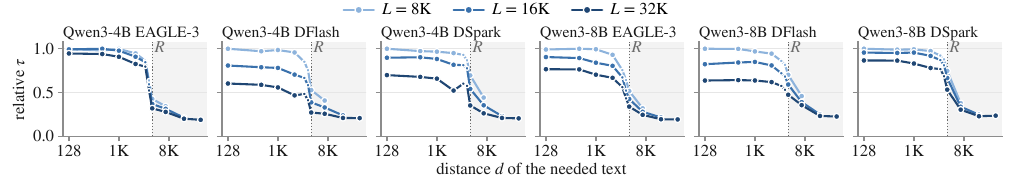}%
  \caption{\textbf{The proximity law} (passage family): relative $\tau$ ($\tau$ divided by the drafter's highest $\tau$ over all cells) falls as $d$ reaches the effective range $R$ (dotted; at $d = R$, the whole needle lies beyond it, \cref{tab:effective-range}; small dots: $0.75R$, $0.875R$); a longer input lowers it less.}
  \label{fig:map}
\end{figure*}

\begin{figure*}[t]
  \centering
  \includegraphics[width=\textwidth]{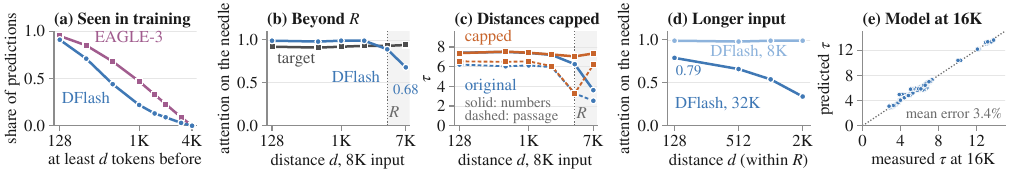}
  \caption{\textbf{Two causes behind the proximity law} (a--d: Qwen3-4B drafters). Cause 1 (a--c), the drafter never learned to look that far: in training, it never predicts a token with 4K or more tokens before it (a); beyond $R$, its attention on the needle drops while the target's does not (b); capping distances at 2K brings back part of $\tau$ (c). Cause 2 (d, e), a longer input dilutes attention: within $R$, the drafter gives the needle less attention at 32K than at 8K (d), and the model of \cref{prop:length}, fitted at 8K and 32K, predicts $\tau$ at 16K for all 12 drafters (e).}
  \label{fig:mechanism}
\end{figure*}

One explanation for the cost of distance is that drafters never met such distances in training.
For the drafters trained on 4K tokens, the drop indeed starts at their training length: in \cref{tab:proximity}, EAGLE-3 for Qwen3-4B produces 6.50 tokens per step with the numbers 2K tokens back in a 32K input but 2.75 at 4K.
Training on longer inputs does not move this point when the drafter cannot attend that far: the DFlash drafter for Qwen3.5-9B was trained on 40K-token inputs, but five of its six layers attend only to the last 4K tokens, and in \cref{fig:map-more}, its $\tau$ also collapses at 4K.
In both scenarios, acceptance collapses once the needed text lies beyond the shorter of the drafter's training length and its attention window, which we call its \emph{effective range} $R$.
\begin{quote}
\emph{Proximity law: a drafter keeps its acceptance while the text it needs lies well within its effective range, and loses much of it once this text lies farther back. With the needed text within the range, a longer input lowers acceptance less than moving this text beyond it.}
\end{quote}
We observe this law in all 12 drafters: each starts to fall around $d = R$, and in 33 of the 36 pairs, the steepest drop between two neighboring distances lies next to $R$.
\Cref{fig:map} shows six, \cref{fig:map-more} all 12, and \cref{tab:proximity-long} one at 128K.

Acceptance also falls with distance in real reasoning, without an inserted needle.
In Qwen3-4B's long solutions to AIME problems~\citep{AIME}, many steps write text that repeats an earlier part of the solution.
DFlash produces 2.43 tokens per step when this earlier text lies more than 8K tokens back, against 3.88 when it lies within the last 256 tokens (\cref{tab:aime-distance}).

Language models also lose text that lies far back: \citet{an2025string} trace this to large distances that are rare in training.
Yet \citet{yang2026sirens} find that a model's attention on distant evidence often suffers less from the distance itself than from competition with the many task-irrelevant tokens near the current position.
In drafters, the distance matters more.

\subsection{Two Causes Behind the Law}
\label{sec:exposure}
\label{sec:clamp}
\label{sec:attention}
\label{sec:theory}
\begin{figure*}[t]
  \centering
  \includegraphics[width=\textwidth]{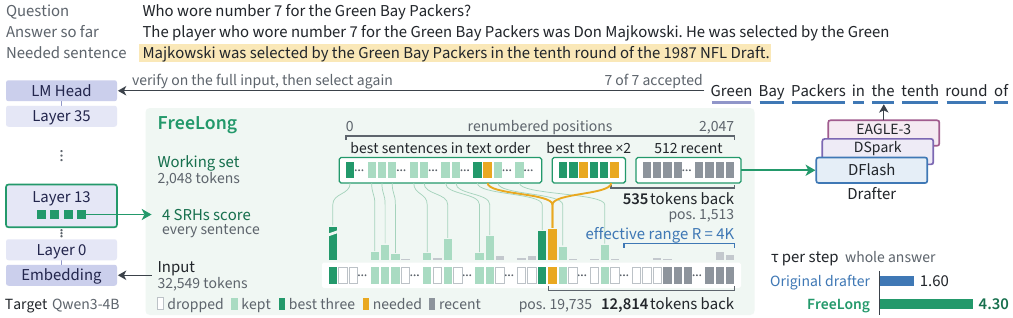}
  \caption{\textbf{\method moves the needed text into the drafter's effective range.} Four semantic retrieval heads (SRHs) of one target layer score the input's sentences. The best sentences, two more copies of the best three, and the 512 most recent tokens form the working set, whose positions are renumbered from 0. In this real step (target Qwen3-4B, drafter DFlash), the needed sentence starts at position 19,735 of the input, 12,814 tokens back and beyond $R$; the working set places it 535 tokens back (position 1,513), within $R$. Over the whole answer, $\tau$ rises from 1.60 with the original drafter to 4.30 with \method.}
  \label{fig:method}
\end{figure*}

Two causes lower the drafter's attention on the needed text: it never learned to look beyond its effective range, and within this range a longer input dilutes this attention.

\paragraph{Cause 1: The drafter never learned to look that far.}
The released Qwen3 drafters~\citep{cheng2026dspark} were trained on sequences of at most 4K tokens, so in training they never had to look back 4K tokens or more (\cref{fig:mechanism}a).
Beyond this distance, DFlash looks at the needle less, but the target does not: in an 8K input, the attention DFlash puts on the needle falls from 0.99 within 2K tokens to 0.68 at 7K, whereas the target's stays at 0.91--0.94 (\cref{fig:mechanism}b; measure in \cref{sec:appendix-distance}).
So the target still finds a far needle; the drafter has not learned to look that far.

If the drafter fails only because it never met such distances, it should recover once far tokens look closer.
For language models, training-free length extrapolation does this by capping or grouping distances~\citep{han2024lminfinite,su2023rerope,jin2024selfextend}.
We cap the drafter's distances at 2K, well within its 4K effective range (\cref{fig:mechanism}c): it still reads the whole input, but every token farther back counts as 2K tokens away.
With the needle at least 4K tokens back in an 8K input, the cap raises $\tau$ on the numbers from 4.93 to 7.19, close to the 7.44 with the numbers within 1K tokens.
A passage gains less, from 2.91 to 4.74 against 6.13 within 1K tokens (\cref{tab:clamp}): the cap brings back most of the loss on numbers and over half of it on a passage.

\paragraph{Cause 2: A longer input dilutes attention.}
A longer input lowers acceptance even when the needed text lies within the effective range: in \cref{tab:clamp}, with the numbers within 1K tokens, DFlash produces 7.44 tokens per step in an 8K input but 4.52 in a 32K input.
Capping distances removes about two thirds of this loss, raising the 4.52 to 6.43; the rest remains.
The drafter's attention shows why: in \cref{fig:mechanism}d, with the numbers 128 tokens back, DFlash gives them 0.99 of its attention in an 8K input but 0.79 in a 32K input, since every additional token takes part of the softmax weight.
This softmax dilution has been studied for transformers~\citep{chiang2022overcoming,han2024lminfinite,nakanishi2025scalable} and for drafters~\citep[SharpDraft;][]{park2026sharpdraft}.
Its standard calculation, \cref{prop:length} with the proof in \cref{sec:appendix-proofs}, shows that the attention on the needed text falls at most in proportion to the input length, and much less when the drafter scores this text far above the other tokens.
\begin{proposition}[Dilution within the effective range]
\label{prop:length}
Consider an input of $L$ tokens in which the needed token's attention logit lies $s \ge 0$ above the logits $z_j$ of the other tokens, averaged as $\log\bigl(\sum_{j} e^{z_j}/(L-1)\bigr)$. Let $p$ be the acceptance probability per draft token, defined from the tokens per step by $\tau = 1 + \sum_{i=1}^{k} p^{i}$, the $\tau$ of $k$ draft tokens accepted independently with probability $p$~\citep{leviathan2023fast}. Suppose that $p = p_{\max}\, a$, where $a$ is the attention weight on the needed token: acceptance grows in proportion to this weight and reaches $p_{\max}$ when all attention is on the needed token. Then
\textup{(i)} the needed token gets the attention weight
\begin{equation}
  a(L) = \frac{e^{s}}{e^{s} + (L-1)};
  \label{eq:attention}
\end{equation}
\textup{(ii)} the tokens per step are $\tau = 1 + \sum_{i=1}^{k} (p_{\max}\, a(L))^{i}$; and \textup{(iii)} if $s$ stays the same, an input of $L' > L$ tokens keeps at least the fraction $L/L'$ of this weight: $a(L') \ge \frac{L}{L'}\, a(L)$.
\end{proposition}
Fitted for each drafter at 8K and 32K, the two-parameter model of \cref{prop:length} predicts $\tau$ at 16K with a mean error of 3.4\% (\cref{fig:mechanism}e); fitted at 8K and 16K, it predicts $\tau$ at 32K with a mean error of 6.9\% (\cref{sec:appendix-results}).
Since the cap removes most of this loss, dilution is the smaller cause.

The two causes set two conditions for a fix: the needed text must lie within the effective range, and the drafter should read little else, the same conditions that \cref{sec:appendix-proofs} derives from a bound on acceptance.
We state the condition on distance as a principle, which \cref{sec:alternatives} tests:
\begin{quote}
\emph{Placement principle: a method restores much of the lost acceptance when it places the needed text within the drafter's effective range, regardless of how it chooses this text.}
\end{quote}
Existing fixes meet one condition each.
Capping distances~\citep{su2023rerope} brings far text within range but the drafter still reads the whole input.
Reading only the first and recent tokens~\citep{xiao2024streamingllm} or scaling the attention~\citep{chiang2022overcoming,nakanishi2025scalable,park2026sharpdraft} counters dilution but leaves far text out of range. \Cref{sec:alternatives} measures what capping and reading only recent tokens recover.
Meeting both requires knowing where the needed text is: the target, trained on long inputs, usually finds it, while many drafters are trained on short inputs and some use sliding-window attention.
\method lets the target pick this text and moves it into the drafter's effective range.
% ===== END latex/3_Proximity.tex =====

% ===== BEGIN latex/4_Method.tex =====
\section{\method: Bring the Needed Text Close}
\label{sec:method}

\method is one way to apply the placement principle of \cref{sec:exposure}: it changes what the drafter reads and leaves the drafter itself unchanged.
After every verification step, it builds a \emph{working set} of about 2K tokens from the input, and the drafter reads this working set instead of the whole input, which stays in the cache (\cref{fig:method}).
The target chooses the sentences the drafter needs; \method moves them close by renumbering their positions and repeats the best ones.
% ===== BEGIN tables/tab_main.tex =====
\begin{table*}[t]
\centering
\caption{Acceptance length \tauval on RULER and AgentLongBench with the baselines and task groups of \cref{sec:setup}, at the input lengths in Len. Bold: the best per drafter and column. \Cref{tab:ruler,tab:agentlongbench} give \tauval per task and question type, also for Qwen3-8B and Qwen3.5-27B.}
\label{tab:main}
\small
\setlength{\tabcolsep}{5pt}
\begin{tabular}{lllc *{9}{>{\hspace{7.7pt}}r}}
\toprule
 & & & & \multicolumn{5}{c}{RULER} & \multicolumn{4}{c}{AgentLongBench} \\
\cmidrule(lr){5-9}\cmidrule(lr){10-13}
Target & Len & Drafter & $k$ & NIAH & VT & Agg. & QA & Avg. & Tool & Env. & Final & Avg. \\
\midrule
 &  & EAGLE-3 &  & 2.24 & 1.51 & 2.82 & 1.95 & 2.23 & 2.69 & 2.87 & 2.66 & 2.77 \\
 &  & + Windowed &  & 1.82 & 1.18 & 3.41 & 1.88 & 2.02 & 2.56 & 3.05 & 2.67 & 2.82 \\
 &  & + SpecExtend &  & 2.49 & 2.29 & \best{3.53} & 1.99 & 2.56 & 2.95 & \best{3.47} & 3.05 & 3.22 \\
\ourrow \cellcolor{white} & \cellcolor{white} & \cellcolor{white}+ \method & \cellcolor{white}\multirow{-4}{*}{7} & \best{4.76} & \best{2.82} & 3.36 & \best{2.41} & \best{4.03} & \best{4.11} & 3.36 & \best{3.67} & \best{3.68} \\
\addlinespace[3pt]
 &  & DFlash &  & 1.56 & 1.32 & 2.10 & 1.82 & 1.67 & 2.00 & 1.70 & 1.91 & 1.84 \\
 &  & + Windowed &  & 1.69 & 1.16 & 3.42 & 1.97 & 1.96 & 2.61 & 3.07 & 2.74 & 2.86 \\
 &  & + SpecExtend &  & 2.27 & 2.01 & 3.47 & 2.08 & 2.41 & 2.85 & 3.17 & 2.81 & 3.00 \\
\ourrow \cellcolor{white} & \cellcolor{white} & \cellcolor{white}+ \method & \cellcolor{white}\multirow{-4}{*}{7} & \best{4.59} & \best{2.43} & \best{3.77} & \best{2.83} & \best{4.03} & \best{4.53} & \best{3.49} & \best{4.03} & \best{3.95} \\
\addlinespace[3pt]
 &  & DSpark &  & 1.77 & 1.29 & 2.62 & 1.96 & 1.90 & 2.70 & 2.49 & 2.60 & 2.58 \\
 &  & + Windowed &  & 1.80 & 1.15 & 3.73 & 2.19 & 2.11 & 2.87 & 3.58 & 2.98 & 3.24 \\
 &  & + SpecExtend &  & 2.47 & 2.22 & \best{4.04} & 2.28 & 2.67 & 3.18 & 3.83 & 3.30 & 3.52 \\
\ourrow \cellcolor{white}\multirow{-12}{*}[3pt]{Qwen3-4B} & \cellcolor{white}\multirow{-12}{*}[3pt]{32K} & \cellcolor{white}+ \method & \cellcolor{white}\multirow{-4}{*}{7} & \best{5.18} & \best{2.37} & 3.98 & \best{2.95} & \best{4.44} & \best{4.92} & \best{3.94} & \best{4.57} & \best{4.39} \\
\midrule
 &  & DFlash &  & 3.38 & 1.95 & 5.58 & 2.90 & 3.53 & 3.86 & 6.95 & 4.01 & 5.42 \\
 &  & + Windowed &  & 2.93 & 1.76 & 5.69 & 2.83 & 3.25 & 3.45 & 6.85 & 3.84 & 5.20 \\
 &  & + SpecExtend &  & 7.50 & 4.31 & 6.12 & 3.32 & 6.40 & 5.57 & 7.91 & 5.57 & 6.74 \\
\ourrow \cellcolor{white}\multirow{-4}{*}{Qwen3.5-9B} & \cellcolor{white}\multirow{-4}{*}{128K} & \cellcolor{white}+ \method & \cellcolor{white}\multirow{-4}{*}{15} & \best{10.25} & \best{5.25} & \best{6.40} & \best{5.01} & \best{8.47} & \best{6.47} & \best{8.55} & \best{6.24} & \best{7.48} \\
\midrule
 &  & DFlash &  & 4.13 & 2.73 & 5.05 & 3.47 & 4.06 & 6.09 & 6.72 & 6.14 & 6.41 \\
 &  & + Windowed &  & 2.80 & 1.93 & 4.57 & 2.90 & 3.02 & 3.90 & 6.44 & 4.38 & 5.23 \\
 &  & + SpecExtend &  & 6.57 & 5.42 & 4.98 & 3.43 & 5.75 & 6.57 & 7.07 & 6.53 & 6.81 \\
\ourrow \cellcolor{white}\multirow{-4}{*}{Qwen3.6-27B} & \cellcolor{white}\multirow{-4}{*}{128K} & \cellcolor{white}+ \method & \cellcolor{white}\multirow{-4}{*}{15} & \best{9.38} & \best{5.84} & \best{5.16} & \best{5.18} & \best{7.81} & \best{8.38} & \best{7.37} & \best{8.18} & \best{7.85} \\
\bottomrule
\end{tabular}
\end{table*}
% ===== END tables/tab_main.tex =====

\paragraph{Choosing the needed sentences.}
As \cref{sec:exposure} showed, the target finds the needed text at every distance, so \method lets it choose.
To score the input, we use four semantic retrieval heads (SRHs) of one target layer, heads that attend to a fact in a long input and to the text around it~\citep{CompressKV}; other ways of choosing the heads work as well.
After each verification step, the queries of the 8 most recent output tokens in these heads attend over the layer's cached keys, and each input token is scored by the attention it receives; \mbox{\cref{sec:appendix-srh}} describes how we find these heads.
From these token scores, \method chooses whole sentences, each scored by the highest score among its tokens; \mbox{\cref{sec:appendix-serving}} describes how the input is cut into sentences.
The working set always holds the 512 most recent tokens, which the drafter needs to continue the text, and the highest-scoring sentences fill the rest of its 2K-token budget.
A 2K working set lies within the effective range of every drafter we study; in \cref{tab:sensitivity}, budgets of 1K and 4K give about the same $\tau$.

\paragraph{Moving the needed sentences close.}
The chosen sentences may still lie far back in the input.
\method places them, in their original order, right before the 512 most recent tokens and renumbers the positions of this working set from 0 to 2K.
Renumbering keeps the distances between the tokens of each sentence, so the drafter, which uses rotary position embeddings, reads each sentence as before; each sentence only comes closer to the end of the text.
The needed text thus lies within the effective range, and the drafter reads only 2K tokens. Under the model of \cref{prop:length}, \cref{prop:working-set} in \cref{sec:appendix-proofs} shows that this text then gets at least the attention it would get in a 2K-token input, whatever the input length and its distance in the input.
One case needs no move: if the best sentence already lies within the last 2K tokens, it is within the effective range.
\method then extends the most recent tokens back to this sentence, so the drafter reads the passage from there to the end without gaps. We call this the \emph{near rule}; \mbox{\cref{sec:appendix-ablation}} shows what it gains.

\paragraph{Repeating the best sentences.}
Within the working set, the needed text still shares the drafter's attention with the other 2K tokens, the second cause in \cref{sec:exposure}.
\method therefore places two more copies of the three best sentences right before the most recent tokens,
so that the drafter gives these sentences more of its attention. We call these copies the \emph{hot block}, since they draw much of the drafter's attention.
In \cref{fig:method}, the needed sentence starts 12,814 tokens back in the input; it ranks second, so its last copy in the hot block starts 535 tokens back.

\paragraph{Cost and output.}
Choosing the working set adds no extra run of the target: it uses queries and keys that the target computes anyway, and the drafter reads the target's hidden states at the working-set positions.
Since the drafter reads only these 2K tokens, its own cost $c_D$ in \cref{eq:speedup} stops growing with the input, and choosing the working set adds a small part of a decoding step, as the timings in \cref{sec:appendix-serving} show.
The output stays the target's own, because the target still verifies every draft token against the full input.
% ===== END latex/4_Method.tex =====

% ===== BEGIN latex/5_Experiments.tex =====
\section{Experiments}
\label{sec:experiments}

\subsection{Experimental Setup}
\label{sec:setup}
\begin{figure*}[t]
  \centering
  \includegraphics[width=\textwidth]{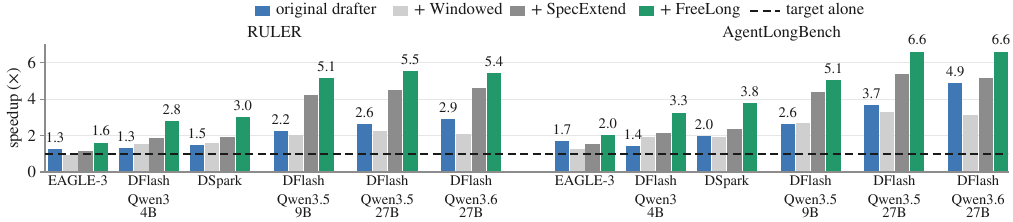}
  \caption{Decoding speedup over the target alone in SGLang, at 32K tokens for Qwen3-4B and 128K for the other targets.}
  \label{fig:speed}
\end{figure*}
We use Qwen3-4B, Qwen3-8B, Qwen3.5-9B, Qwen3.5-27B~\citep{qwen2026qwen35}, Qwen3.6-27B~\citep{qwen2026qwen36} and Llama-3.1-8B~\citep{grattafiori2024llama3herdmodels} as target models, with ten released drafters whose weights we do not change, nine of them from \mbox{\cref{sec:distance-task}}: DFlash~\citep{chen2026dflash}, DSpark and EAGLE-3~\citep{li2025eagle3scalinginferenceacceleration} for the two Qwen3 targets and the DFlash drafters for the others.
\Cref{sec:appendix-llama} gives the results of Llama-3.1-8B.
Each drafter proposes $k$ draft tokens per step, listed in the tables, which bounds $\tau$ by $k + 1$.
\method builds the working set as in \cref{sec:method} for every drafter and benchmark.
We report $\tau$ on five benchmarks, detailed in \cref{sec:appendix-experiments}.

\textbf{RULER}~\citep{hsieh2024ruler} has 13 tasks, grouped in \cref{tab:main} into needle in a haystack (NIAH), variable tracking (VT), common and frequent words extraction (Agg.) and question answering (QA).
\textbf{AgentLongBench}~\citep{fang2026agentlongbench} asks about agent histories: their tool outputs (Tool), the environment feedback (Env.) and a final guess (Final).
We run both at 32K tokens for the Qwen3 targets and at 128K for the others, RULER with greedy decoding and AgentLongBench with its official sampling.
On \textbf{AIME}~\citep{AIME}, we replay each drafter on its target's reasoning traces, and \textbf{SWE-bench}~\citep{jimenez2024swebench} and \textbf{LoCoDiff}~\citep{abanteai2025locodiff} are code tasks with 32K--128K prompts.

As baselines, each drafter reads the whole input (original), the most recent 2,048 tokens (+ Windowed~\citep{jafari2026long}) or 64 renumbered chunks of 32 tokens chosen by the target's last layer (+ SpecExtend~\citep{SpecExtend}).
Speed is the time per token after the first against the target alone, on one H100, one request at a time, in SGLang~\citep{zheng2024sglangefficientexecutionstructured} for six drafter--target pairs, with the setup of \cref{sec:appendix-serving}.

\subsection{Acceptance on Long Inputs}
\label{sec:main-results}

With \method, every drafter accepts more tokens per step on every task group of \cref{tab:main}, at 32K and 128K tokens. Over the ten drafters, $\tau$ rises to 1.8--2.6$\times$ that of the original drafters on RULER and to 1.2--2.6$\times$ on AgentLongBench; its averages are the highest of all methods.
For every drafter, the gain is largest on the needle tasks, 2.1--3.0$\times$, whose answers need text from far back.
On AgentLongBench, tool questions gain more than environment questions for every drafter, 1.4--2.3$\times$ against 1.1--2.1$\times$, since most of their steps with the original drafter need text from 4K tokens or more back, while few steps on environment questions do.
On the two code tasks in \cref{tab:swebench}, \method also gets the most tokens accepted for every drafter, 1.3--2.3$\times$ those of the original drafters on SWE-bench and 1.6--2.8$\times$ on LoCoDiff.
% ===== BEGIN tables/tab_sampling_main.tex =====
\begin{table}[t]
\centering
\caption{\tauval on RULER at the lengths of \cref{tab:main}, under greedy decoding and speculative sampling at temperature 1. orig.: the original drafter. Bold: the better of each pair.}
\label{tab:sampling-main}
\small
\setlength{\tabcolsep}{5pt}
\begin{tabular}{l rF rF}
\toprule
 & \multicolumn{2}{c}{Greedy} & \multicolumn{2}{c}{Sampling, $T = 1$} \\
\cmidrule(lr){2-3} \cmidrule(l){4-5}
Drafter & orig. & \method & orig. & \method \\
\midrule
Qwen3-4B EAGLE-3 & 2.23 & \best{4.03} & 2.11 & \best{3.65} \\
Qwen3-4B DFlash & 1.67 & \best{4.03} & 1.47 & \best{3.88} \\
Qwen3-4B DSpark & 1.90 & \best{4.44} & 1.88 & \best{4.39} \\
Qwen3.5-9B DFlash & 3.53 & \best{8.47} & 3.05 & \best{7.12} \\
\bottomrule
\end{tabular}
\end{table}
% ===== END tables/tab_sampling_main.tex =====
In \cref{tab:sampling-main}, the gains carry over to speculative sampling: 1.7--2.6$\times$.
\Cref{sec:block-size} shows that a larger $k$ gains more, and it also adds the concurrent DLite drafters~\citep{xu2026dlite}.

\begin{figure*}[t]
  \centering
  \includegraphics[width=\textwidth]{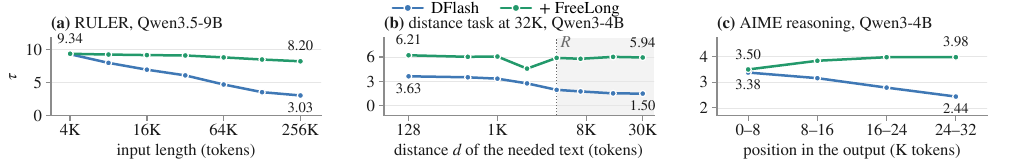}
  \caption{\textbf{\method keeps acceptance as the input grows (a), as the needed text moves back (b) and as the output grows (c).} \Cref{sec:appendix-ablation} traces the dip at 2K in (b) to the near rule. The drafter of (a) proposes 15 tokens per step, that of (b) and (c) 7.}
  \label{fig:keep}
\end{figure*}

\subsection{Decoding Speed}
\label{sec:speed}

The higher acceptance makes decoding faster: over all six pairs, \method decodes 1.6--5.5$\times$ faster than the target alone on RULER and 2.0--6.6$\times$ on AgentLongBench, against 1.3--2.9$\times$ and 1.4--4.9$\times$ for the original drafters, and faster than Windowed and SpecExtend on every pair (\mbox{\cref{fig:speed}}). \method is 1.2--2.3$\times$ faster than the original drafters: on RULER at 32K, Qwen3-4B DFlash goes from 1.3$\times$ to 2.8$\times$.
\method also speeds up EAGLE-3, which drafts one token per forward pass: from 1.3$\times$ to 1.6$\times$ on RULER and from 1.7$\times$ to 2.0$\times$ on AgentLongBench.

\subsection{Other Approaches and the Placement Principle}
\label{sec:alternatives}
\label{sec:long-training}
\label{sec:oracle}

\paragraph{One condition at a time.}
Fixes that meet one of the two conditions of \cref{sec:exposure} recover part of the loss.
On RULER at 32K, Qwen3-4B DFlash produces 1.67 tokens per step. Capping its distances at 2K brings far text within range and reaches 3.19, and reading only the most recent tokens counters dilution and reaches 1.96.
\method does both and reaches 4.03, more than the 3.32 of our fine-tune on long documents, which \cref{sec:appendix-cap} describes.

\paragraph{Input length.}
\label{sec:length}
\method also keeps its acceptance as the input grows: from 4K to the longest input each target supports (\cref{tab:ruler-length}), the original drafters keep only 33--49\% of their $\tau$, and \method 78--96\%. In \cref{fig:keep}a, the Qwen3.5-9B drafter, trained on 40K-token inputs but attending mostly to the last 4K tokens, falls from 9.27 tokens per step at 4K to 3.03 at 256K. With \method, it reaches 8.20 there.

\paragraph{Distance.}
\method removes most of the loss with distance. In \cref{fig:keep}b, as the needle of the distance task moves from 128 to 30K tokens back at 32K, Qwen3-4B DFlash falls from 3.63 tokens per step to 1.50. With \method, it falls only from 6.21 to 5.94.
In AIME reasoning, steps gain about two tokens at every distance (\cref{tab:aime-distance}), and in \cref{fig:keep}c the gain grows with the output length.

% ===== BEGIN tables/tab_principle.tex =====
\begin{table}[t]
\centering
\caption{Eight ways of choosing what the drafter reads: Qwen3-4B DFlash, RULER NIAH and VT at 32K. Recall: among steps that write the answer, the share (\%) in which the drafter reads the needle holding it within its effective range. In range / out: \tauval of these and of the rest. $^\ast$: \method's layout. --: under 1\% of them.}
\label{tab:principle}
\small
\setlength{\tabcolsep}{4pt}
\begin{tabular}{l rrrr}
\toprule
 & & & \multicolumn{2}{c}{answer steps} \\
\cmidrule(l){4-5}
Chosen by & Recall & \tauval & in range & out \\
\midrule
Most recent 2K tokens & 0.4 & 1.63 & -- & 1.18 \\
SpecExtend & 7.7 & 2.24 & 3.43 & 1.27 \\
4 SRHs, last layer$^\ast$ & 12.4 & 2.78 & 3.58 & 1.26 \\
16-token chunks, layer 13 & 48.4 & 3.83 & 3.56 & 2.07 \\
4 random heads, layer 13$^\ast$ & 86.7 & 4.16 & 3.75 & 2.17 \\
All 32 heads, layer 13$^\ast$ & 97.1 & 4.32 & 3.96 & 1.23 \\
\ourrow 4 SRHs, layer 13 (\method)$^\ast$ & 97.5 & 4.35 & 4.15 & 1.33 \\
Oracle$^\ast$ & 100.0 & 4.39 & 4.23 & -- \\
\bottomrule
\end{tabular}
\end{table}
% ===== END tables/tab_principle.tex =====
\paragraph{Choosing the text.}
\Cref{tab:principle} tests the principle with eight ways of choosing what the drafter reads by their \emph{recall}: among the steps that write the answer, the share in which the working set holds the needed text within the effective range.
Recall runs from 0.4\% with the most recent tokens and 7.7\% with SpecExtend to 97.5\% with \method, and $\tau$ rises in the same order.
With this text in range, all ways but the most recent tokens produce 3.4--4.2 tokens per step, and 1.2--2.2 otherwise (\cref{sec:appendix-principle}).
With Qwen3.5-9B DFlash at 128K, six ways reach a recall of at least 99.7\% and 9.42--9.84 tokens per step, against 84.8\% and 7.14 for SpecExtend and 0.1\% and 2.80 for the most recent tokens (\cref{tab:principle-9b}).

\subsection{Ablation Study}
\label{sec:analysis}

\paragraph{Parts of \method.}
Placing the chosen text within the effective range matters most. \Cref{tab:ablation} in \cref{sec:appendix-ablation} adds the parts of \method one at a time: at 32K, the chosen sentences left at their original positions raise $\tau$ only from 1.67 to 2.14, since the drafter still sees them far away. Renumbering them into the effective range raises $\tau$ to 3.69.
Putting the best sentence last adds 0.27, and the hot block another 0.07. \Cref{tab:sensitivity} also varies the hot block: one or three copies give about the same $\tau$, but a hot block of a single sentence lowers it from 4.03 to 3.84.

\paragraph{Scoring layer.}
On Qwen3-4B, choosing the layer where retrieval is strongest matters more than choosing heads within it: in layer 13, four retrieval heads, four random heads and all 32 heads give 3.89--4.03 at 32K (\cref{tab:ablation-more}), while the retrieval heads of the last layer give only 2.90.
% ===== END latex/5_Experiments.tex =====

% ===== BEGIN latex/6_Related.tex =====
\section{Related Work}
\label{sec:related}

\paragraph{Drafters on long inputs.}
SpecExtend~\citep{SpecExtend} traces the drop in acceptance to drafters trained on short contexts.
To close this gap, LongSpec~\citep{LongSpec}, the DFlash drafters released for Qwen3.5 and the EAGLE3-L baseline of OWL~\citep{OWL} are trained on long inputs, and the concurrent DLite~\citep{xu2026dlite} trains one that keeps no history.
The concurrent SharpDraft~\citep{park2026sharpdraft} scales a drafter's queries to counter the dilution of its attention as keys accumulate.
None of these works separates the distance of the needed text from the input length.

\paragraph{Shortening what the drafter reads.}
Other methods leave the drafter unchanged and shorten what it reads.
Windowed-MTP~\citep{valliappan2026windowed} keeps a sliding window with attention sinks, and \citet{jafari2026long} keep only the most recent tokens and argue that the target's hidden states carry the distant context to the drafter.
Closest to us, SpecExtend lets the target's last layer choose 32-token chunks by the average attention of all its heads. \method instead chooses whole sentences with semantic retrieval heads~\citep{CompressKV} of the layer where retrieval is strongest and moves them within the effective range (\cref{sec:alternatives}).
\Cref{sec:appendix-related} reviews more related work.
% ===== END latex/6_Related.tex =====

% ===== BEGIN latex/7_Conclusion.tex =====
\section{Conclusion}
\label{sec:conclusion}

On long inputs, a drafter loses acceptance mainly because the text it needs lies beyond its effective range, and less because a long input dilutes its attention.
This proximity law leads to a placement principle: placing the needed text in this range restores much of the lost acceptance.
As one way to apply it, \method, training-free and lossless, moves text chosen by the target into this range: it raises the acceptance of ten released drafters to 1.8--2.6$\times$ that of the original drafters on RULER and decodes 1.6--6.6$\times$ faster than the target alone.
On Qwen3-4B DFlash, \method also raises acceptance more than fine-tuning the drafter on long texts.
% ===== END latex/7_Conclusion.tex =====

\clearpage
\section*{Impact Statement}
This paper makes large language models decode faster on long inputs. \method leaves their output unchanged, since the target model verifies every draft token, so it adds no capability or risk beyond those of the target itself. Faster decoding can lower the latency and the compute needed to serve long-context models, such as agents that read long histories, and it also makes such models cheaper to run for any purpose.

\section*{Use of AI Assistants}
AI assistants were used to refine the text, to help write and debug code, and to help derive the formulas and proofs.
All technical content, experimental results, claims, and final text were reviewed and verified by the authors, who made all authorship decisions.
\section*{Acknowledgement}

This work is funded in part by Federal Ministry of Research, Technology and Space of Germany (BMFTR) - project ID 16IS26046 and by the European Union - European Research Council (ERC) Starting Grant -
Project-ID 101219243. Views and opinions expressed are however those of the author(s) only and do
not necessarily reflect those of the European Union or the European Research Council. Neither the
European Union nor the granting authority can be held responsible for them.

\bibliography{references}
\bibliographystyle{icml2026}

\newpage
\appendix
\onecolumn

% ===== BEGIN latex/Appendix_Proofs.tex =====
\section{Proofs}
\label{sec:appendix-proofs}

\begin{proof}[Proof of \cref{prop:length}]
Let $z_1, \dots, z_L$ be the attention logits of the $L$ tokens of the input, and let token $n$ be the needed one.
The softmax gives it the attention weight
\begin{equation}
  a = \frac{e^{z_n}}{\sum_{j=1}^{L} e^{z_j}} = \frac{e^{z_n}}{e^{z_n} + \sum_{j \ne n} e^{z_j}}.
  \label{eq:softmax}
\end{equation}

(i) The other $L-1$ tokens enter \cref{eq:softmax} only through the sum of their exponentials.
We write this sum through its average level $\bar{z}$, defined by
\begin{equation}
  \sum_{j \ne n} e^{z_j} = (L-1)\,e^{\bar{z}}, \qquad\text{that is,}\qquad \bar{z} = \log\biggl(\frac{1}{L-1}\sum_{j \ne n} e^{z_j}\biggr).
  \label{eq:zbar}
\end{equation}
When the other tokens share one logit, $\bar{z}$ is that logit.
The proposition measures the logit of the needed token from this level:
\begin{equation}
  z_n = \bar{z} + s.
  \label{eq:margin}
\end{equation}
Putting \cref{eq:zbar,eq:margin} into \cref{eq:softmax} and dividing the numerator and the denominator by $e^{\bar{z}}$ gives
\begin{equation}
  a(L) = \frac{e^{\bar{z}+s}}{e^{\bar{z}+s} + (L-1)\,e^{\bar{z}}} = \frac{e^{s}}{e^{s}+L-1},
  \label{eq:attention-derived}
\end{equation}
which is \cref{eq:attention}. In log-odds, it reads
\begin{equation}
  \log\frac{a(L)}{1-a(L)} = s - \log(L-1),
  \label{eq:log-odds}
\end{equation}
so every doubling of the other tokens lowers the log-odds of the needed token by $\log 2$.
With one needed token, \cref{eq:attention-derived} is the identity that \citet{park2026sharpdraft} give for the attention on the highest-scoring keys, and \citet{nakanishi2025scalable} bounds the largest softmax weight by the same expression with the lowest logit in place of $\bar{z}$.

(ii) A step drafts $k$ tokens. The target keeps them up to the first one it rejects and then adds one token of its own.
For each draft position $i$ from $1$ to $k$, we define the indicator
\begin{equation}
  X_i =
  \begin{cases}
    1 & \text{if the first $i$ draft tokens are all accepted,} \\
    0 & \text{otherwise.}
  \end{cases}
  \label{eq:indicator}
\end{equation}
The $i$-th draft token is kept exactly when $X_i$ is one, so the number of draft tokens that the step keeps is
\begin{equation}
  N = X_1 + X_2 + \dots + X_k.
  \label{eq:kept}
\end{equation}
The step produces these $N$ tokens and the target's own.
The mean of a sum is the sum of the means, and the mean of $X_i$ is the probability that $X_i$ is one, so
\begin{equation}
  \tau = 1 + \mathbb{E}[N] = 1 + \sum_{i=1}^{k} \mathbb{E}[X_i] = 1 + \sum_{i=1}^{k} \Pr[X_i = 1],
  \label{eq:tau-sum}
\end{equation}
where $\mathbb{E}[\cdot]$ is the mean and $\Pr[\cdot]$ the probability over the steps.
Let $q_i$ be the probability that the $i$-th draft token is accepted given that the $i-1$ before it were, the position-wise conditional acceptance of \citet{cheng2026dspark}.
The first $i$ draft tokens are all accepted when the first $i-1$ are and the $i$-th then is too:
\begin{equation}
  \Pr[X_i = 1] = \Pr[X_{i-1} = 1]\, q_i, \qquad\text{with}\qquad \Pr[X_0 = 1] = 1.
  \label{eq:chain}
\end{equation}
Applying \cref{eq:chain} $i$ times gives
\begin{equation}
  \Pr[X_i = 1] = q_1 q_2 \cdots q_i,
  \label{eq:product}
\end{equation}
and putting this into \cref{eq:tau-sum} gives
\begin{equation}
  \tau = 1 + \sum_{i=1}^{k} \prod_{j=1}^{i} q_j.
  \label{eq:tau-exact}
\end{equation}
This holds for every drafter, with no assumption on the $q_j$.

The proposition describes the step by one acceptance probability $p$ in place of the $k$ values $q_j$.
If every $q_j$ had the same value $p$, \cref{eq:tau-exact} would read
\begin{equation}
  \tau = 1 + g(p), \qquad\text{where}\qquad g(p) = \sum_{i=1}^{k} p^{i}.
  \label{eq:p-def}
\end{equation}
This is the expected number of tokens per step that \citet{leviathan2023fast} derive for draft tokens accepted independently with one probability.
We define the $p$ of a drafter as the value at which \cref{eq:p-def} gives its actual $\tau$: the one acceptance probability that would produce as many tokens per step.
This $p$ exists and is unique.
A step accepts between $0$ and $k$ draft tokens, so their mean lies in the same range:
\begin{equation}
  0 \le \tau - 1 \le k.
  \label{eq:mean-range}
\end{equation}
As $p$ goes from $0$ to $1$, every term of $g$ grows, so $g$ rises continuously between
\begin{equation}
  g(0) = 0 \qquad\text{and}\qquad g(1) = k.
  \label{eq:g-ends}
\end{equation}
By \cref{eq:mean-range}, $g$ therefore passes through the value $\tau - 1$ on the way, and only once, since it never falls; the $p$ at which it does is the $p$ of the proposition.
This $p$ lies among the $q_j$: replacing every $q_j$ in \cref{eq:tau-exact} by the smallest of them cannot raise the sum, and replacing every $q_j$ by the largest cannot lower it, so
\begin{equation}
  g\bigl(\min_j q_j\bigr) \le g(p) \le g\bigl(\max_j q_j\bigr).
  \label{eq:g-bounds}
\end{equation}
Since $g$ rises with its argument, the arguments stand in the same order:
\begin{equation}
  \min_j q_j \le p \le \max_j q_j.
  \label{eq:p-bounds}
\end{equation}
When the $q_j$ are equal, as for draft tokens accepted independently with one probability, $p$ is their common value; the proposition does not need this.
\Cref{tab:step-independence} gives the measured $q_j$, one column for each draft position $j$, and the $p$ of the nine Qwen3 drafters.
The proposition assumes that
\begin{equation}
  p = p_{\max}\, a(L).
  \label{eq:p-assumption}
\end{equation}
With this assumption, the definition of $p$ in \cref{eq:p-def} reads
\begin{equation}
  \tau = 1 + \sum_{i=1}^{k} \bigl(p_{\max}\, a(L)\bigr)^{i}.
  \label{eq:tau-length}
\end{equation}

(iii) We compare the weight of the needed token in an input of $L$ tokens and in a longer one of $L'$ tokens, with the same $s$. By \cref{eq:attention-derived},
\begin{equation}
  \frac{a(L')}{a(L)} = \frac{e^{s}}{e^{s}+L'-1} \cdot \frac{e^{s}+L-1}{e^{s}} = \frac{e^{s}+L-1}{e^{s}+L'-1} = 1 - \frac{L'-L}{e^{s}+L'-1}.
  \label{eq:ratio}
\end{equation}
The last fraction is the share of its weight that the needed token loses in the longer input.
The proposition takes $s$ to be zero or more, so $e^{s}$ is at least one and the denominator of this fraction is at least $L'$:
\begin{equation}
  \frac{L'-L}{e^{s}+L'-1} \le \frac{L'-L}{L'}.
  \label{eq:lost-share}
\end{equation}
Putting \cref{eq:lost-share} into \cref{eq:ratio} gives
\begin{equation}
  \frac{a(L')}{a(L)} \ge 1 - \frac{L'-L}{L'} = \frac{L}{L'}, \qquad\text{that is,}\qquad a(L') \ge \frac{L}{L'}\,a(L).
  \label{eq:length-bound}
\end{equation}
An input four times as long leaves the needed token at least a quarter of its weight.
Equality holds when $s$ is zero: the needed token is then scored like the others, and each of the $L$ tokens gets the same weight.
A larger $s$ makes the denominator larger and the lost share smaller: the higher the drafter scores the needed token above the others, the less of its weight a longer input takes.
\end{proof}

\Cref{sec:method} uses the following bound for the working set.
\begin{proposition}[Working set]
\label{prop:working-set}
Under the assumptions of \cref{prop:length}, let the drafter read $W$ tokens that, with probability $r$, contain the needed text within the effective range as $m \ge 1$ copies, and let
\begin{equation}
  \bar{a} = r\,\frac{m e^{s}}{m e^{s} + W - m}.
  \label{eq:ws-abar}
\end{equation}
Then, whatever the input length $L$ and the distance $d$ of the needed text in the input, the attention $a$ on the needed text satisfies
\begin{equation}
  \mathbb{E}[a] \ge \bar{a},
  \label{eq:ws-attention}
\end{equation}
and the tokens per step $\tau$ satisfy
\begin{equation}
  \mathbb{E}[\tau] \ge 1 + \sum_{i=1}^{k} (p_{\max}\,\bar{a})^{i},
  \label{eq:ws-tau}
\end{equation}
where $\mathbb{E}[\cdot]$ is the mean over the steps.
\end{proposition}
The bound has the budget $W$ where \cref{eq:attention} has the input length $L$; the target's choice sets $r$, and the hot block raises $m$. The copies do not help every drafter: EAGLE-3 accepts fewer tokens with the hot block (\cref{sec:appendix-ablation}).
The bound depends on the method only through $r$, $W$ and $m$, so it holds for every way of choosing and placing the text: in the model of \cref{prop:length}, this is the placement principle of \cref{sec:exposure}.

\begin{proof}[Proof of \cref{prop:working-set}]
Consider first a step whose working set holds the needed text within the effective range.
The drafter then reads $W$ keys, of which $m$ are copies of the needed token.
As in the proof of \cref{prop:length}, let $\bar{z}$ be the average level of the other keys, and let the logit of each copy lie $s$ above it.
The exponentials of the logits of the $W$ keys then sum to
\begin{equation}
  m\,e^{\bar{z}+s} + (W-m)\,e^{\bar{z}},
  \label{eq:ws-sum}
\end{equation}
where the first term comes from the $m$ copies and the second from the other keys.
The softmax of \cref{eq:softmax} gives the copies the first term divided by the whole sum:
\begin{equation}
  a_{\mathrm{in}} = \frac{m\,e^{\bar{z}+s}}{m\,e^{\bar{z}+s} + (W-m)\,e^{\bar{z}}} = \frac{m e^{s}}{m e^{s}+W-m}.
  \label{eq:ws-in}
\end{equation}
This weight contains neither the input length $L$ nor the distance $d$.
It is the identity of \citet{park2026sharpdraft} with the $m$ copies as the group of keys.

Such steps have probability $r$.
At the other steps, the needed text gets some mean weight $a_{\mathrm{out}}$, which is at least zero.
The mean over all steps is therefore
\begin{equation}
  \mathbb{E}[a] = r\, a_{\mathrm{in}} + (1-r)\, a_{\mathrm{out}} \ge r\, a_{\mathrm{in}} = \bar{a},
  \label{eq:ws-mean}
\end{equation}
which is \cref{eq:ws-attention}.

For the tokens per step, part (ii) of \cref{prop:length} holds over the steps that share one weight $a$:
\begin{equation}
  \tau = 1 + f(a), \qquad\text{where}\qquad f(a) = \sum_{i=1}^{k} (p_{\max}\, a)^{i}.
  \label{eq:ws-f}
\end{equation}
Taking the mean of \cref{eq:ws-f} over all steps gives
\begin{equation}
  \mathbb{E}[\tau] = 1 + \mathbb{E}[f(a)].
  \label{eq:ws-mean-tau}
\end{equation}
For a weight of zero or more, every term of $f$ is increasing and convex, and so is their sum $f$.
For a convex function, the mean of its values is at least its value at the mean (Jensen's inequality):
\begin{equation}
  \mathbb{E}[f(a)] \ge f(\mathbb{E}[a]).
  \label{eq:ws-jensen}
\end{equation}
Since $f$ is increasing and the mean weight is at least $\bar{a}$ by \cref{eq:ws-attention},
\begin{equation}
  f(\mathbb{E}[a]) \ge f(\bar{a}).
  \label{eq:ws-monotone}
\end{equation}
Putting \cref{eq:ws-mean-tau,eq:ws-jensen,eq:ws-monotone} one after the other gives
\begin{equation}
  \mathbb{E}[\tau] = 1 + \mathbb{E}[f(a)] \ge 1 + f(\mathbb{E}[a]) \ge 1 + f(\bar{a}) = 1 + \sum_{i=1}^{k} (p_{\max}\,\bar{a})^{i},
  \label{eq:ws-chain}
\end{equation}
which is \cref{eq:ws-tau}.
\end{proof}

\paragraph{A bound on acceptance.}
The bound below gives the two conditions of \cref{sec:exposure}: the needed text lies within the effective range, and the drafter reads little else.
Let $p_t$ be the target's next-token distribution given the whole input, $q_t$ the drafter's, and $\tilde{p}_t$ the target's given only the tokens the drafter reads.
The total variation distance between two distributions $u$ and $v$ over the vocabulary is
\begin{equation}
  \mathrm{TV}(u, v) = \frac{1}{2} \sum_{x} \lvert u(x) - v(x) \rvert.
  \label{eq:tv}
\end{equation}
Under speculative sampling, a draft token is accepted with probability one minus this distance between the target's distribution and the drafter's~\citep[Theorem~3.5, where this distance is written $D_{LK}$]{leviathan2023fast}:
\begin{equation}
  \alpha_t = 1 - \mathrm{TV}(p_t, q_t).
  \label{eq:accept-tv}
\end{equation}
Total variation is a distance, so it obeys the triangle inequality: the distance between two distributions is at most the sum of their distances to a third one.
\citet[Equation~3]{jafari2026long} take as the third the target restricted to what the drafter can access, which is $\tilde{p}_t$ here:
\begin{equation}
  \mathrm{TV}(p_t, q_t) \le \mathrm{TV}(p_t, \tilde{p}_t) + \mathrm{TV}(\tilde{p}_t, q_t).
  \label{eq:triangle}
\end{equation}
Putting \cref{eq:triangle} into \cref{eq:accept-tv} gives
\begin{equation}
  \alpha_t \ge 1 - \mathrm{TV}(p_t, \tilde{p}_t) - \mathrm{TV}(\tilde{p}_t, q_t).
  \label{eq:split}
\end{equation}
The first term, between $p_t$ and $\tilde{p}_t$, compares the same target on the whole input and on the tokens the drafter reads, so it measures what these tokens leave out. The second, between $\tilde{p}_t$ and $q_t$, compares the target and the drafter on the same tokens, so it measures what the drafter misses among them.
The original drafter reads the whole input, so its first term is zero, and both causes of \cref{sec:exposure} raise the second.
Putting the needed text within the effective range and letting the drafter read little else lower the second term, and letting the target choose what the drafter reads keeps the first small.

\paragraph{Greedy decoding.}
Under greedy decoding, \cref{eq:split} holds with each term replaced by the rate at which the greedy tokens of the two distributions differ.
% ===== END latex/Appendix_Proofs.tex =====

% ===== BEGIN latex/Appendix_Related.tex =====
\section{Related Work: Full Review}
\label{sec:appendix-related}

\paragraph{Drafters on long inputs.}
Drafters that read the target's hidden states~\citep{cai2024medusasimplellminference,li2024eagle,li2024eagle2fasterinferencelanguage,li2025eagle3scalinginferenceacceleration,chen2026dflash,cheng2026dspark} are mostly trained on short chat and instruction data, far shorter than long-context inputs.
To close this gap, LongSpec~\citep{LongSpec} trains on long inputs, with position indices that mitigate the mismatch between short-context training and long-context inference.
OWL~\citep{OWL} finds that drafters such as EAGLE-3 degrade severely on long inputs, and reports that EAGLE3-L, trained with a much longer context, stays below OWL's own drafter.
DFlash~\citep{chen2026dflash} shows that its base drafters, trained on 4K context, adapt to longer inputs after fine-tuning on LongAlign-10k~\citep{bai2024longalign}.
Its drafters released for Qwen3.5 are trained on 40K-token inputs, according to their model cards, but most of their layers attend only to the last 4K tokens, and in our tests their acceptance collapses once the needed text lies farther back.
\method keeps each drafter unchanged and moves the needed text within its effective range.

\paragraph{Shortening what the drafter reads.}
BudgetDraft~\citep{he2026budgetdraft} trains a drafter on sparse views of its KV cache under several budgets and aligns each view with the full-cache predictions.
OWL conditions an LSTM drafter only on the target's state of the last token, so that it generalizes to various lengths.
Without training, Windowed-MTP~\citep{valliappan2026windowed} applies a sliding window with attention sinks to the attention of the multi-token-prediction head inside the target, which removes the cost of reading the full cache at million-token contexts.
\citet{jafari2026long} likewise freeze released short-context drafters, let them attend only to the most recent tokens, and re-base their rotary position indices modulo the drafter's maximum position.
They argue that the distant context still reaches the drafter through the target's hidden states.
A window of recent tokens, however, loses the needed text when it lies farther back.
SpecExtend selects the context instead: its Cross-model Retrieval~\citep{SpecExtend} uses the target's attention scores to pick relevant context for the smaller draft model, without retraining.
RAPID~\citep{chen2025rapid} lets a RAG drafter, a model of the target's scale or larger that reads retrieved chunks, speculate for the long-context target, and enriches the target distribution through inference-time knowledge transfer from this drafter.
In \method, the target's retrieval heads choose whole sentences after every step, and these sentences are placed within the drafter's effective range.

\paragraph{Self-speculation.}
TriForce~\citep{TriForce} uses the target's own weights with a sparse KV cache as its draft model, and a smaller model speculates for this draft in turn.
This cache keeps the chunks of the context that the last prompt token attends to most, and TriForce rebuilds it when acceptance drops or at a fixed stride.
MagicDec~\citep{MagicDec} likewise lets the target draft for itself over a sparse KV cache, such as a recent window with sink tokens or the tokens that SnapKV~\citep{li2024snapkv} keeps, and shows that this speeds up long-context serving at batch sizes of 32 to 256.
Each of their guesses runs the whole target, so it costs far more than a guess of a small drafter, and their acceptance lengths are not comparable with ours.

\paragraph{Length generalization.}
Large language models (LLMs) do worse at relative distances they did not see in training~\citep{han2024lminfinite,jin2024selfextend}.
Several training-free approaches address these unseen distances: \mbox{LM-Infinite}~\citep{han2024lminfinite} and ReRoPE~\citep{su2023rerope} put a ceiling on them, SelfExtend~\citep{jin2024selfextend} maps them to distances seen in training, STRING~\citep{an2025string} shifts well-trained positions over the rarely trained ones, \mbox{LM-Infinite} and StreamingLLM~\citep{xiao2024streamingllm} keep the first tokens and a recent window, and InfLLM~\citep{xiao2024infllm} retrieves blocks of distant context into a limited window.
Position interpolation~\citep{chen2023extending} instead down-scales the position indices into the trained range and then fine-tunes the model.
Drafters face the same problem: a drafter's effective range ends at the longest distance it saw in training, unless its attention window is shorter and sets it first.
Capping its distances recovers much of what it loses beyond this range and part of what a long input dilutes (\cref{sec:clamp}).
To keep attention focused on long inputs, \citet{chiang2022overcoming} and \citet{nakanishi2025scalable} multiply the attention logits by the logarithm of the input length.
\method keeps the drafter's position encoding as trained: the target chooses the needed text with heads it computes anyway, and \method moves this text within the drafter's effective range.

\paragraph{Retrieval heads and input selection.}
Some attention heads retrieve relevant information from long contexts, and \citet{wu2024retrieval} call them retrieval heads.
QRHead~\citep{zhang2025qrhead} picks the heads whose attention from the query falls most on the relevant documents in a few real-task examples, and selects the parts of a long context that these heads attend to most.
DuoAttention~\citep{xiao2024duoattention} keeps a full KV cache only for retrieval heads and a short cache of recent tokens and attention sinks for the other heads.
SnapKV~\citep{li2024snapkv} compresses the KV cache: each head keeps only the tokens that the last few prompt tokens attend to most.
CompressKV~\citep{CompressKV} picks these tokens with semantic retrieval heads instead of all heads.
GemFilter~\citep{shi2024gemfilter} selects tokens by the attention of the last query token in an early layer and runs the full model again on them.
LongLLMLingua~\citep{jiang2024longllmlingua} compresses the prompt by question-aware perplexity from a small model and reorders its documents by relevance.
In these methods the target reads less, so its output can change.
\method also scores with retrieval heads, but it keeps the target's cache whole and uses their attention only to decide what the drafter reads and where.
% ===== END latex/Appendix_Related.tex =====

% ===== BEGIN latex/Appendix_Experiments.tex =====
\section{Experiment Details}
\label{sec:appendix-experiments}

Every method reads the same rows of a task, in the same order.
\begin{itemize}
\item \textbf{RULER:} the 13 tasks of the official generator, 100 rows per task; greedy decoding with thinking off; each task's own output limit, at most 128 tokens.
\item \textbf{AgentLongBench:} its eight question types on agent histories from environment rollouts, in its four settings, up to 50 rows per type and setting that fit the target's context window; the official prompts, scoring and sampling (temperature 0.7, top-p 0.9), with thinking as the chat template sets it; an output limit of 4,096 tokens.
\item \textbf{AIME:} the 30 problems of 2025 and of 2026; each target writes four traces per problem with thinking on (temperature 0.6, top-k 20, top-p 0.95, up to 32,768 tokens), and every drafter replays these traces with the same random numbers.
\item \textbf{SWE-bench:} the oracle setting, in which a GitHub issue comes with the files its fix edits; the 484 test issues with prompts of 32K--128K tokens (436 for Qwen3-4B); greedy decoding with thinking off, up to 4,096 tokens.
\item \textbf{LoCoDiff:} the full git history of one file, from which the model writes the file's final version; the 123 cases with prompts of 32K--128K tokens (116 for Qwen3-4B); greedy decoding with thinking off, up to 16,384 tokens.
\item \textbf{Distance task:} 50 rows per cell of the numbers, passage and multi-doc QA families; greedy decoding with thinking off; an output limit of 192 tokens.
\item \textbf{Speculative sampling:} RULER with its 100 rows per task, at temperature 1.
\item \textbf{Speed:} 64 RULER requests drawn at random from 20 rows of each task (Llama-3.1-8B: 4 rows of each task) and 2 rows of each AgentLongBench type and setting, one request at a time, with the decoding of each benchmark.
\end{itemize}
% ===== END latex/Appendix_Experiments.tex =====

% ===== BEGIN latex/Appendix_Models.tex =====
\section{Models}
\label{sec:appendix-models}

\Cref{tab:models} lists the target models and the released drafters we evaluate; each repository name links to its page on Hugging Face.

% ===== BEGIN tables/tab_models.tex =====
\begin{table}[h]
\centering
\caption{Hugging Face repositories of the target models and the drafters, used with their released weights. $k$: draft tokens per step.}
\label{tab:models}
\small
\setlength{\tabcolsep}{6pt}
\begin{tabular}{l l l r}
\toprule
Target & Model & Hugging Face repository & $k$ \\
\midrule
Qwen3-4B & target & \href{https://huggingface.co/Qwen/Qwen3-4B}{\texttt{Qwen/Qwen3-4B}} & \\
 & EAGLE-3 & \href{https://huggingface.co/deepseek-ai/eagle3_qwen3_4b_ttt7}{\texttt{deepseek-ai/eagle3\_qwen3\_4b\_ttt7}} & 7 \\
 & DFlash & \href{https://huggingface.co/deepseek-ai/dflash_qwen3_4b_block7}{\texttt{deepseek-ai/dflash\_qwen3\_4b\_block7}} & 7 \\
 & DSpark & \href{https://huggingface.co/deepseek-ai/dspark_qwen3_4b_block7}{\texttt{deepseek-ai/dspark\_qwen3\_4b\_block7}} & 7 \\
 & DFlash & \href{https://huggingface.co/z-lab/Qwen3-4B-DFlash-b16}{\texttt{z-lab/Qwen3-4B-DFlash-b16}} & 15 \\
 & DLite & \href{https://huggingface.co/SJTU-DAI-Sys/Qwen3-4B-DLite}{\texttt{SJTU-DAI-Sys/Qwen3-4B-DLite}} & 7 \\
\specialrule{\lightrulewidth}{1.8pt}{2.3pt}
Qwen3-8B & target & \href{https://huggingface.co/Qwen/Qwen3-8B}{\texttt{Qwen/Qwen3-8B}} & \\
 & EAGLE-3 & \href{https://huggingface.co/deepseek-ai/eagle3_qwen3_8b_ttt7}{\texttt{deepseek-ai/eagle3\_qwen3\_8b\_ttt7}} & 7 \\
 & DFlash & \href{https://huggingface.co/deepseek-ai/dflash_qwen3_8b_block7}{\texttt{deepseek-ai/dflash\_qwen3\_8b\_block7}} & 7 \\
 & DSpark & \href{https://huggingface.co/deepseek-ai/dspark_qwen3_8b_block7}{\texttt{deepseek-ai/dspark\_qwen3\_8b\_block7}} & 7 \\
 & DFlash & \href{https://huggingface.co/z-lab/Qwen3-8B-DFlash-b16}{\texttt{z-lab/Qwen3-8B-DFlash-b16}} & 15 \\
 & DLite & \href{https://huggingface.co/SJTU-DAI-Sys/Qwen3-8B-DLite}{\texttt{SJTU-DAI-Sys/Qwen3-8B-DLite}} & 7 \\
\specialrule{\lightrulewidth}{1.8pt}{2.3pt}
Qwen3-14B & target & \href{https://huggingface.co/Qwen/Qwen3-14B}{\texttt{Qwen/Qwen3-14B}} & \\
 & EAGLE-3 & \href{https://huggingface.co/deepseek-ai/eagle3_qwen3_14b_ttt7}{\texttt{deepseek-ai/eagle3\_qwen3\_14b\_ttt7}} & 7 \\
 & DFlash & \href{https://huggingface.co/deepseek-ai/dflash_qwen3_14b_block7}{\texttt{deepseek-ai/dflash\_qwen3\_14b\_block7}} & 7 \\
 & DSpark & \href{https://huggingface.co/deepseek-ai/dspark_qwen3_14b_block7}{\texttt{deepseek-ai/dspark\_qwen3\_14b\_block7}} & 7 \\
\specialrule{\lightrulewidth}{1.8pt}{2.3pt}
Llama-3.1-8B & target & \href{https://huggingface.co/meta-llama/Llama-3.1-8B-Instruct}{\texttt{meta-llama/Llama-3.1-8B-Instruct}} & \\
 & DFlash & \href{https://huggingface.co/z-lab/LLaMA3.1-8B-Instruct-DFlash-UltraChat}{\texttt{z-lab/LLaMA3.1-8B-Instruct-DFlash-UltraChat}} & 9 \\
\specialrule{\lightrulewidth}{1.8pt}{2.3pt}
Qwen3.5-9B & target & \href{https://huggingface.co/Qwen/Qwen3.5-9B}{\texttt{Qwen/Qwen3.5-9B}} & \\
 & DFlash & \href{https://huggingface.co/z-lab/Qwen3.5-9B-DFlash}{\texttt{z-lab/Qwen3.5-9B-DFlash}} & 15 \\
 & DLite & \href{https://huggingface.co/SJTU-DAI-Sys/Qwen3.5-9B-DLite}{\texttt{SJTU-DAI-Sys/Qwen3.5-9B-DLite}} & 7 \\
\specialrule{\lightrulewidth}{1.8pt}{2.3pt}
Qwen3.5-27B & target & \href{https://huggingface.co/Qwen/Qwen3.5-27B}{\texttt{Qwen/Qwen3.5-27B}} & \\
 & DFlash & \href{https://huggingface.co/z-lab/Qwen3.5-27B-DFlash}{\texttt{z-lab/Qwen3.5-27B-DFlash}} & 15 \\
\specialrule{\lightrulewidth}{1.8pt}{2.3pt}
Qwen3.6-27B & target & \href{https://huggingface.co/Qwen/Qwen3.6-27B}{\texttt{Qwen/Qwen3.6-27B}} & \\
 & DFlash & \href{https://huggingface.co/z-lab/Qwen3.6-27B-DFlash}{\texttt{z-lab/Qwen3.6-27B-DFlash}} & 15 \\
\bottomrule
\end{tabular}
\end{table}
% ===== END tables/tab_models.tex =====
% ===== END latex/Appendix_Models.tex =====

% ===== BEGIN latex/Limitations.tex =====
\section{Limitations}
\label{sec:appendix-limitations}

\paragraph{Scope.}
We mainly target drafters such as DFlash that read the target's hidden states, on Qwen3, Qwen3.5, Qwen3.6 and Llama-3.1 targets with inputs of up to 256K tokens.
Most results use greedy decoding, and speculative sampling is checked on RULER.
We measure the proximity law on a synthetic task, reasoning traces and AgentLongBench, and \cref{prop:length} takes the effective range as given.

\paragraph{Serving.}
We measure speed on one H100, mostly one request at a time.
With up to 8 requests sent together, the speedup changes by at most 0.3$\times$ (\cref{sec:appendix-serving}).

\paragraph{One configuration.}
\method applies the placement principle with one configuration for all drafters, and we do not tune it for each model or each kind of drafter.
The distance task gives such tuning a starting point: each drafter's effective range and the distance at which its acceptance starts to fall.
In \cref{tab:effective-range}, the fall starts before $R$ for EAGLE-3 and only at $R$ for the three drafters with an attention window.
The parts of \method also suit some drafters better than others: for EAGLE-3 on Qwen3-4B, leaving out the hot block alone raises $\tau$ at 32K from 4.03 to 4.20 (\cref{sec:appendix-ablation}).
For a new way of choosing the text, recall measures how often it brings the needed text within the effective range (\cref{tab:principle}).
Tuning for each drafter changes the settings of the working set, another way of choosing the text changes its content, and attention scaling~\citep{park2026sharpdraft} changes how the drafter weighs it.
Each can be added while the rest of \method stays as it is.

\paragraph{Draft models.}
No long-trained drafter is released for the Qwen3 targets: LongSpec~\citep{LongSpec} targets other models, and the Qwen3 drafters of LongSpark~\citep{he2026longspark} see at most 4,096 tokens in training.
We compare instead with our own fine-tune of the Qwen3-4B DFlash drafter on LongAlign-10k, one recipe that a longer run might improve.
The DFlash drafters released for Qwen3.5 are trained on 40K-token inputs, and \method still raises their acceptance (\cref{sec:length}).
% ===== END latex/Limitations.tex =====

% ===== BEGIN latex/Appendix.tex =====
\section{Distance Task Details}
\label{sec:appendix-distance}

\paragraph{Construction.}
Each cell holds the same 50 needles or questions; only their position and the text around them change.
\begin{itemize}
\item \textbf{Numbers:} ``The access code for \textit{key} is:'' followed by eight random 7-digit numbers, under a random two-word key, between two spans of RULER's essays; the model is asked for the numbers, and its reply starts with ``The access code for \textit{key} mentioned in the provided text is:''.
\item \textbf{Passage:} a Wikipedia passage from the Natural Questions documents of \citet{liu2024lost}, placed and keyed in the same way; the model is asked to repeat it word for word.
\item \textbf{Multi-doc QA:} a numbered list of about 52, 106 and 213 documents at 8K, 16K and 32K, with the gold document, the question's retrieved distractors and documents of other questions; only the gold document holds an answer, and only it moves across distances, as in \citet{liu2024lost}; the model answers and quotes the supporting sentence.
\end{itemize}
The distance $d$ counts the prompt tokens after the needle, including the question and the end of the chat template.
We test eight distances, 128, 512, 1K, 2K, 4K, 7K, 15K and 30K tokens, at three lengths, 8K, 16K and 32K, and skip the three that do not fit (15K and 30K at 8K, 30K at 16K), which leaves 21 of the 24 cells.
We adjust the text before and after the needle until $d$ is within 16 tokens of its target. \Cref{tab:proximity-long} extends one drafter to 128K, and \cref{tab:proximity-ft} adds a fine-tuned one.

\paragraph{The target's accuracy.}
The targets barely depend on the distance (\cref{tab:target-accuracy}): they repeat the numbers correctly in 98--100\% of the rows and the passage in 78--94\% at every distance.
On multi-doc QA at 32K, Qwen3.5 stays at 66--78\%, while Qwen3-4B falls from 58\% with the gold document 128 tokens back to 42\% at 30K, as do the other Qwen3 targets, which matches the side of the U shape of \citet{liu2024lost} that falls away from the end.
Past the effective range, from 2K to 7K tokens back, accuracy changes by 0--8 points, while the drafters' $\tau$ falls by 9--26\%.

% ===== BEGIN tables/tab_target_accuracy.tex =====
\begin{table}[h]
\centering
\caption{The target's own accuracy (\%) on the distance task at $L =$ 32K, by the distance $d$ of the needed text. Correct: all eight numbers, the passage verbatim (case and whitespace folded), or an answer string in the reply.}
\label{tab:target-accuracy}
\small
\setlength{\tabcolsep}{6pt}
\begin{tabular}{l rrrrrrrr}
\toprule
Target & 128 & 512 & 1K & 2K & 4K & 7K & 15K & 30K \\
\midrule
\multicolumn{9}{l}{\textit{numbers}} \\
\quad Qwen3-4B & 100 & 98 & 98 & 98 & 100 & 100 & 98 & 100 \\
\quad Qwen3.5-9B & 100 & 100 & 100 & 100 & 100 & 98 & 100 & 100 \\
\quad Qwen3.5-27B & 100 & 100 & 100 & 100 & 100 & 100 & 100 & 100 \\
\addlinespace[2pt]
\multicolumn{9}{l}{\textit{passage}} \\
\quad Qwen3-4B & 84 & 90 & 90 & 90 & 88 & 94 & 90 & 88 \\
\quad Qwen3.5-9B & 82 & 84 & 84 & 84 & 88 & 78 & 82 & 84 \\
\quad Qwen3.5-27B & 92 & 92 & 94 & 92 & 94 & 94 & 90 & 92 \\
\addlinespace[2pt]
\multicolumn{9}{l}{\textit{multi-doc QA}} \\
\quad Qwen3-4B & 58 & 54 & 52 & 56 & 48 & 48 & 46 & 42 \\
\quad Qwen3.5-9B & 68 & 66 & 66 & 70 & 68 & 76 & 78 & 78 \\
\quad Qwen3.5-27B & 70 & 70 & 72 & 72 & 72 & 72 & 76 & 76 \\
\bottomrule
\end{tabular}
\end{table}
% ===== END tables/tab_target_accuracy.tex =====

\begin{figure*}[h]
  \centering
  \includegraphics[width=\textwidth]{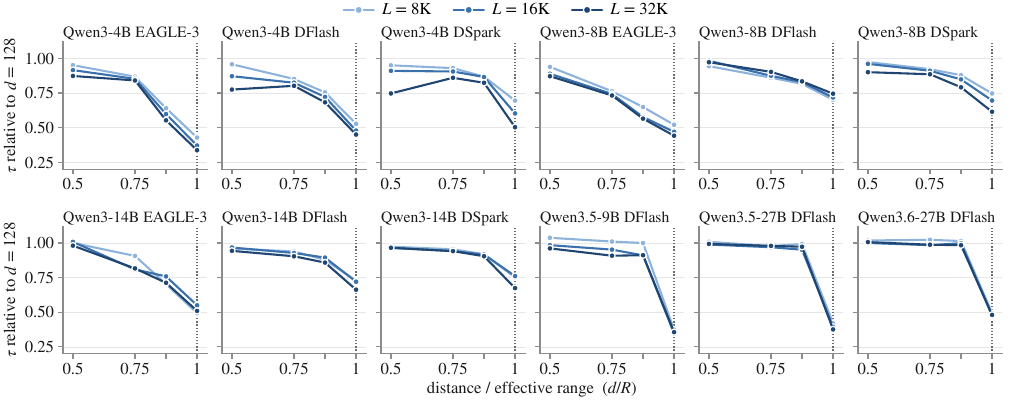}
  \caption{The edge of the effective range (passage family): $\tau$ of the 12 drafters at $d = R/2$, $0.75R$, $0.875R$ and $R$ (dotted), divided by $\tau$ with the passage 128 tokens back in the same input. The three drafters with an attention window (Qwen3.5 and Qwen3.6) change little up to $0.875R$ and drop at $R$; EAGLE-3 declines from $R/2$ on.}
  \label{fig:edge}
\end{figure*}

\paragraph{Effective range.}
The proximity law says that a drafter keeps its acceptance while the needed text lies well within its effective range $R$, the shorter of its training length and its attention window. \Cref{tab:effective-range} lists $R$ for each drafter and shows how close to $R$ the needed text can come.
A needle at distance $d$ lies $d$ or more tokens back, so at $d = R$ it is already beyond the range; we therefore also test $d = 0.75R$ and $0.875R$.
At $R/2$, the drafters keep 96--102\% of the $\tau$ they reach with the needle 128 tokens back in an 8K input, and 79--100\% in a 32K input; at $d = R$, they keep 59--88\% and 51--81\%.
Between these two distances, the fall starts at different points (\cref{fig:edge} shows the passage family).
The three drafters with an attention window keep 97--101\% at $0.875R$ and fall only at $R$.
The DFlash and DSpark drafters for Qwen3 keep 78--95\% at $0.875R$.
EAGLE-3 falls earliest: it keeps 82--92\% at $0.75R$ and 65--81\% at $0.875R$.
Acceptance thus falls gradually before $R$ for the nine drafters whose range is their training length, and only at $R$ for the three with an attention window, which is why the law asks for the needed text well within the range.

% ===== BEGIN tables/tab_effective_range.tex =====
\begin{table}[h]
\centering
\caption{The effective range $R$ of the 12 drafters, and the $\tau$ they keep on the distance task as the needle nears and reaches it: $\tau$ divided by $\tau$ with the needle 128 tokens back in the same input (\%), mean over the three families. At $d = R$, the whole needle lies beyond the range. Trained on: the longest training sequence; window: the attention window of the drafter's layers.}
\label{tab:effective-range}
\small
\setlength{\tabcolsep}{4pt}
\begin{tabular}{l lll rrrr rrrr}
\toprule
 & & & & \multicolumn{4}{c}{8K input, $d =$} & \multicolumn{4}{c}{32K input, $d =$} \\
\cmidrule(lr){5-8} \cmidrule(l){9-12}
Drafter & Trained on & Window & $R$ & $R/2$ & $0.75R$ & $0.875R$ & $R$ & $R/2$ & $0.75R$ & $0.875R$ & $R$ \\
\midrule
Qwen3-4B EAGLE-3 & 4K & none & 4K & 98 & 92 & 73 & 59 & 93 & 87 & 65 & 51 \\
Qwen3-4B DFlash & 4K & none & 4K & 97 & 93 & 85 & 73 & 79 & 84 & 78 & 59 \\
Qwen3-4B DSpark & 4K & none & 4K & 97 & 96 & 89 & 82 & 81 & 90 & 89 & 68 \\
\addlinespace[2pt]
Qwen3-8B EAGLE-3 & 4K & none & 4K & 98 & 88 & 81 & 71 & 91 & 82 & 71 & 63 \\
Qwen3-8B DFlash & 4K & none & 4K & 96 & 90 & 89 & 81 & 98 & 91 & 89 & 81 \\
Qwen3-8B DSpark & 4K & none & 4K & 100 & 96 & 94 & 88 & 94 & 92 & 87 & 78 \\
\addlinespace[2pt]
Qwen3-14B EAGLE-3 & 4K & none & 4K & 98 & 91 & 79 & 62 & 95 & 87 & 79 & 64 \\
Qwen3-14B DFlash & 4K & none & 4K & 98 & 97 & 92 & 84 & 96 & 93 & 89 & 81 \\
Qwen3-14B DSpark & 4K & none & 4K & 99 & 97 & 95 & 87 & 97 & 97 & 93 & 81 \\
\addlinespace[2pt]
Qwen3.5-9B DFlash & 40K & 4K & 4K & 101 & 102 & 100 & 65 & 100 & 98 & 97 & 64 \\
Qwen3.5-27B DFlash & 40K & 4K & 4K & 99 & 98 & 99 & 71 & 100 & 98 & 99 & 69 \\
Qwen3.6-27B DFlash & not stated & 2K & 2K & 102 & 102 & 101 & 72 & 100 & 101 & 99 & 70 \\
\bottomrule
\end{tabular}
\end{table}
% ===== END tables/tab_effective_range.tex =====

\paragraph{Distance against length.}
Moving the needed text farther back costs more than lengthening the input by about the same factor: from 2K to 7K tokens back (1K to 4K for Qwen3.6-27B, whose effective range is 2K), the move lowers $\tau$ more in 29 of the 36 drafter--family combinations.
In 33 of the 36 combinations, the steepest drop between two neighboring distances lies next to the effective range; in the other three, all on Qwen3-8B, it comes one step later.
On the numbers family in \cref{tab:proximity}, moving the numbers from 128 to 30K tokens back lowers $\tau$ of the six Qwen3 drafters by 70--76\%, and growing the input from 8K to 32K by 3--43\%.
On multi-doc QA, the drop from 128 to 30K tokens back at 32K is smaller than on a passage, 19--31\% against 59--80\%, since only the quote in the answer comes from a document and some answers quote another one.

% ===== BEGIN tables/tab_proximity.tex =====
\begin{table}[h]
\centering
\caption{\tauval of the Qwen3 drafters on the numbers family of the distance task. Distance $d$: the numbers move within a 32K input. Length $L$: the input grows with the numbers 512 tokens back.}
\label{tab:proximity}
\small
\setlength{\tabcolsep}{6pt}
\begin{tabular}{l rrrrr rr}
\toprule
 & \multicolumn{5}{c}{Distance $d$ (input of 32K)} & \multicolumn{2}{c}{Length $L$} \\
\cmidrule(lr){2-6} \cmidrule(l){7-8}
Drafter & 128 & 2K & 4K & 7K & 30K & 8K & 32K \\
\midrule
Qwen3-4B EAGLE-3 & 6.72 & 6.50 & 2.75 & 2.85 & 1.72 & 6.95 & 6.76 \\
Qwen3-4B DFlash & 4.78 & 3.17 & 2.20 & 1.71 & 1.38 & 7.50 & 4.57 \\
Qwen3-4B DSpark & 4.54 & 3.44 & 3.15 & 1.68 & 1.30 & 7.16 & 4.08 \\
\addlinespace[2pt]
Qwen3-8B EAGLE-3 & 5.47 & 4.90 & 3.22 & 1.89 & 1.62 & 6.71 & 5.45 \\
Qwen3-8B DFlash & 5.45 & 5.37 & 4.35 & 2.93 & 1.51 & 7.16 & 5.54 \\
Qwen3-8B DSpark & 6.63 & 6.49 & 5.84 & 3.59 & 1.59 & 7.20 & 6.61 \\
\bottomrule
\end{tabular}
\end{table}
% ===== END tables/tab_proximity.tex =====

\paragraph{Attention on the needle.}
In \cref{fig:mechanism}b and d, the attention on the needle is the share of attention that falls on the needle's numbers while the model predicts the first 15 tokens of the answer, which reproduce them. In each layer, we take the head with the largest share for each of 20 examples and average over them; we report the layer with the highest average, for each model.

\paragraph{What the replies quote.}
On multi-doc QA, the drop with distance is smaller partly because many replies quote another document.
We find the document each reply quotes by counting the 8-word sequences it shares with each document.
At 32K, 35--63\% of a target's replies quote the gold document and 34--52\% a retrieved distractor, which lies about 15--20K tokens back whatever $d$ is.
A reply's $\tau$ follows the distance of the document it quotes: averaged over the 12 drafters, $\tau$ is 4.17 with the gold document and 3.92 with a distractor within 1K tokens, but 2.69 and 2.47 with them more than 16K back.
Among the replies that quote the gold document, moving it from 128 to 30K tokens back lowers $\tau$ by 27--47\%.
On 10 of the 12 drafters this costs more than lengthening the input from 8K to 32K; on Qwen3-4B and Qwen3-8B DFlash, lengthening costs 33\% and 32\% against 30\% and 27\%.

\begin{figure*}[h]
  \centering
  \includegraphics[width=\textwidth]{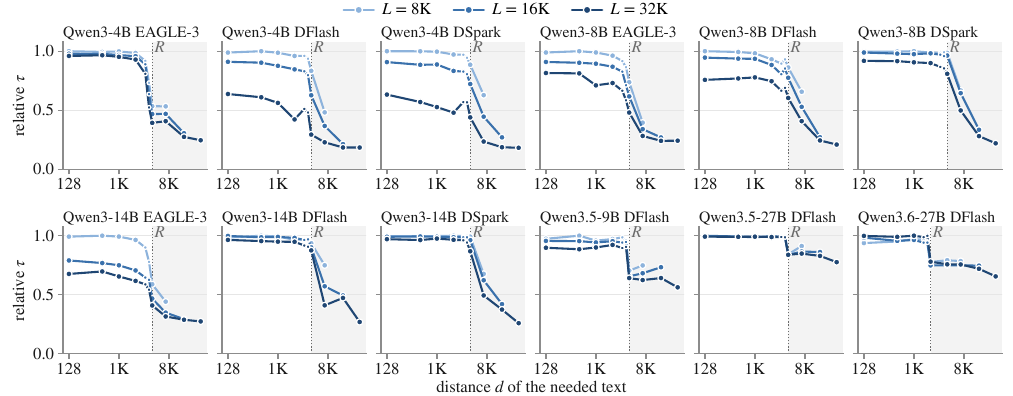}%
  \caption{Relative $\tau$, as in \cref{fig:map}, of all 12 drafters on the numbers family, against the distance $d$ of the eight numbers.}
  \label{fig:map-code}
\end{figure*}

\begin{figure*}[h]
  \centering
  \includegraphics[width=\textwidth]{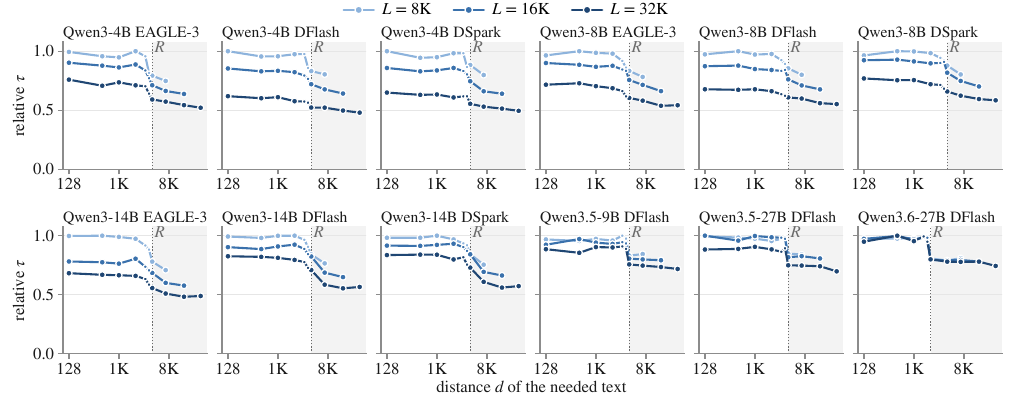}%
  \caption{Relative $\tau$, as in \cref{fig:map}, of all 12 drafters on the multi-doc QA family, against the distance $d$ of the gold document.}
  \label{fig:map-litm}
\end{figure*}

\begin{figure*}[h]
  \centering
  \includegraphics[width=\textwidth]{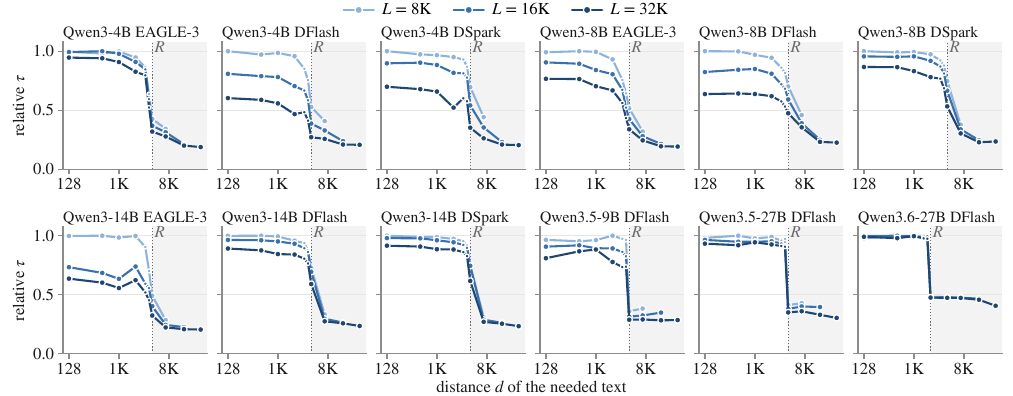}%
  \caption{Relative $\tau$, as in \cref{fig:map}, of all 12 drafters on the passage family.}
  \label{fig:map-more}
\end{figure*}

\begin{figure*}[h]
  \centering
  \includegraphics[width=\textwidth]{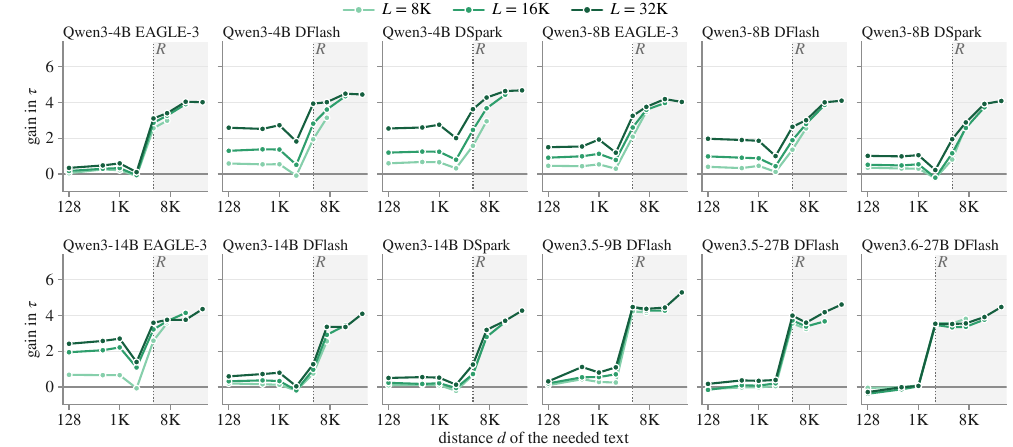}
  \caption{Gain in $\tau$ of \method over the original drafter ($\tau$ with \method minus $\tau$ of the original drafter) on the distance task (mean over the three families), for all 12 drafters. The gain is larger beyond $R$ (shaded) than within it for every drafter and input length; for the dip at 2K of the Qwen3 drafters, see \cref{sec:appendix-ablation}.}
  \label{fig:gain-more}
\end{figure*}

\paragraph{More drafters and families.}
\Cref{fig:map-code,fig:map-litm,fig:map-more} extend \cref{fig:map} to all 12 drafters on the numbers, multi-doc QA and passage families, and \cref{fig:gain-more} gives the gain of \method for them.

\FloatBarrier

\begin{figure}[h]
  \centering
  \includegraphics[width=3.25in]{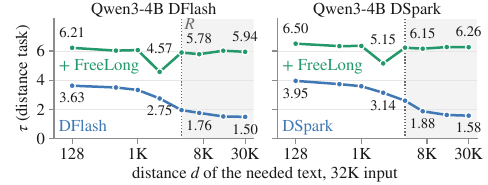}
  \caption{$\tau$ of the Qwen3-4B DFlash and DSpark drafters on the distance task at 32K (mean over the three families).}
  \label{fig:gain}
\end{figure}

\paragraph{Distance to the needed text.}
\label{sec:distance-gain}
\method removes most of the loss with distance: on the distance task at 32K, Qwen3-4B DFlash falls from 3.63 tokens per step with the needle 128 tokens back to 1.50 at 30K, but with \method only from 6.21 to 5.94, and Qwen3-4B DSpark behaves the same (\cref{fig:gain}). \Cref{sec:appendix-ablation} traces the small dip at 2K to a passage beyond the near rule. With the numbers at least 4K tokens back in an 8K input, beyond the effective range, \method raises Qwen3-4B DFlash from 4.93 to 7.66, but within 1K only from 7.44 to 7.68 (\cref{sec:appendix-cap}). Within 1K, the gain grows with the input length, since a longer input dilutes the attention more: at 32K, \method raises $\tau$ from 4.52 to 7.50. In AIME reasoning, steps gain about two tokens at every distance (\cref{tab:aime-distance}), and the gain grows with the output length (\cref{sec:appendix-aime-traces}).

\section{Retrieval Head Selection}
\label{sec:appendix-srh}
We follow CompressKV~\citep{CompressKV} to find the semantic retrieval heads, with its released procedure and data, and keep the four best heads of the layer where they score highest (\cref{tab:srh}).
CompressKV uses these heads to decide which tokens the target keeps in its KV cache; \method uses them to choose the sentences the drafter reads and leaves the target's cache whole.
This is done once per target and needs no drafter.
Other heads that retrieve, such as the retrieval heads of \citet{wu2024retrieval} or QRHead~\citep{zhang2025qrhead}, can take their place, since within this layer the choice of heads matters little: on Qwen3-4B, four random heads and all 32 heads reach 3.89 and 4.01 tokens per step on RULER at 32K, against 4.03 with the four SRHs (\cref{tab:ablation-more}).

% ===== BEGIN tables/tab_srh.tex =====
\begin{table}[h]
\centering
\caption{The scoring layer and its four semantic retrieval heads (SRHs) per target. Only full-attention layers are scored; on the Qwen3.5 and Qwen3.6 targets these are every fourth layer. Layers and heads are numbered from 0; the heads are listed best first.}
\label{tab:srh}
\small
\setlength{\tabcolsep}{6pt}
\begin{tabular}{l rrl}
\toprule
Target & Layers scored & Layer & Heads \\
\midrule
Qwen3-4B & 36 & 13 & 13, 29, 15, 28 \\
Qwen3-8B & 36 & 13 & 13, 29, 15, 28 \\
Qwen3-14B & 40 & 17 & 7, 9, 8, 6 \\
Llama-3.1-8B & 32 & 15 & 30, 1, 29, 3 \\
Qwen3.5-9B & 8 & 19 & 12, 15, 2, 10 \\
Qwen3.5-27B & 16 & 51 & 20, 6, 23, 7 \\
Qwen3.6-27B & 16 & 51 & 20, 23, 6, 7 \\
\bottomrule
\end{tabular}
\end{table}
% ===== END tables/tab_srh.tex =====

% ===== BEGIN tables/tab_ablation_more.tex =====
\begin{table}[h]
\centering
\caption{\tauval of Qwen3-4B DFlash on RULER. Shaded: \method. Bold: the best in each group and column.}
\label{tab:ablation-more}
\small
\setlength{\tabcolsep}{5pt}
\begin{tabular}{l rrrr}
\toprule
 & 4K & 8K & 16K & 32K \\
\midrule
\multicolumn{5}{l}{\textit{Unit, in the ``+ renumbered'' layout of \cref{tab:ablation}}} \\
16-token chunks & 4.22 & 4.05 & 3.76 & 3.56 \\
Whole sentences & \best{4.30} & \best{4.16} & \best{3.87} & \best{3.69} \\
\midrule
\multicolumn{5}{l}{\textit{Scoring heads, in the final layout}} \\
\ourrow 4 SRHs, layer 13 & 4.68 & \best{4.48} & \best{4.21} & \best{4.03} \\
4 random heads, layer 13 & 4.67 & 4.38 & 4.11 & 3.89 \\
All 32 heads, layer 13 & \best{4.71} & 4.45 & 4.18 & 4.01 \\
4 SRHs, last layer & 4.43 & 4.09 & 3.43 & 2.90 \\
\bottomrule
\end{tabular}
\end{table}
% ===== END tables/tab_ablation_more.tex =====

\FloatBarrier

\section{The Layouts on the Way to \method}
\label{sec:appendix-ablation}

\paragraph{Hot block.}
The working set holds about 2K tokens, so the three best sentences still compete with many other tokens for the drafter's attention.
To give them more attention, \method adds two more copies of these sentences right before the 512 most recent tokens.
We call these repeated sentences the \emph{hot block}.
The hot block raises $\tau$ for DFlash and DSpark at both 4K and 32K (\cref{tab:layouts}).
For EAGLE-3, which drafts one token at a time, it lowers $\tau$ at 32K from 4.20 to 4.03 with Qwen3-4B.
We use one configuration for all drafters, so EAGLE-3 also reads the hot block.

\paragraph{Near rule.}
If the best sentence already lies within the last 2K tokens, \method does not move it.
Instead, it extends the recent tokens back to this sentence, so the drafter reads from there to the end without gaps.
This is the near rule.
Without it, nearby text is cut into sentences and ranked like any other text.
On the distance task at 32K, when the needed passage lies 1K tokens back, Qwen3-4B DFlash produces 4.32 tokens per step without the rule and 6.48 with it (\cref{tab:near-rule}).
The rule covers only the last 2K tokens, the size of the working set.
A passage 2K tokens back therefore falls just outside it and is split between the hot block and the recent tokens.
This causes the dip at 2K in \cref{fig:keep}b and \cref{fig:gain}: there, \method produces 3.72 tokens per step on the passage, and 5.23 with the rule at 4K.
On RULER, moving the rule to 4K changes $\tau$ by at most 0.07 (\cref{tab:layouts}).

% ===== BEGIN tables/tab_near_rule.tex =====
\begin{table}[h]
\centering
\caption{\tauval of Qwen3-4B DFlash on the passage family of the distance task at 32K, by the distance $d$ of the passage, with and without the near rule. Shaded: \method.}
\label{tab:near-rule}
\small
\setlength{\tabcolsep}{5pt}
\begin{tabular}{l rrrrrrrr}
\toprule
Working set & 128 & 512 & 1K & 2K & 4K & 7K & 15K & 30K \\
\midrule
Original (whole input) & 3.75 & 3.66 & 3.47 & 2.90 & 1.69 & 1.60 & 1.30 & 1.29 \\
\addlinespace[2pt]
Best sentence last, no near rule & 6.76 & 6.58 & 4.32 & 2.61 & 6.37 & 4.87 & 6.39 & 6.17 \\
\quad + near rule at 4K & 6.76 & 6.68 & 6.48 & 5.27 & 6.37 & 4.87 & 6.39 & 6.17 \\
\addlinespace[2pt]
\ourrow \method{} (near rule at 2K) & 6.80 & 6.72 & 6.78 & 3.72 & 6.30 & 6.05 & 6.44 & 6.29 \\
\method{} with the near rule at 4K & 6.80 & 6.72 & 6.78 & 5.23 & 6.30 & 6.05 & 6.44 & 6.29 \\
\bottomrule
\end{tabular}
\end{table}
% ===== END tables/tab_near_rule.tex =====

\paragraph{Layouts.}
Before fixing one configuration, we tried the layouts of \cref{tab:layouts} on three drafters.
Laying the chosen sentences out contiguously recovers most of the loss; putting the best sentence last, with the 512 most recent tokens after it, adds 0.06--0.27 at 32K.
In \cref{tab:ablation}, the chosen sentences at their own positions come with the first 64 and the last 128 tokens of the input.
Inputs shorter than the budget are passed through unchanged.

% ===== BEGIN tables/tab_layouts.tex =====
\begin{table}[h]
\centering
\caption{The layouts tried before fixing \method: \tauval of the Qwen3-4B drafters on RULER. Each indented row adds one part of \cref{tab:ablation} to the row it sits under. Shaded: the configuration used everywhere else. Bold: the best per drafter and length.}
\label{tab:layouts}
\small
\setlength{\tabcolsep}{12.1pt}
\begin{tabular}{l rrr rrr}
\toprule
 & \multicolumn{3}{c}{RULER at 4K} & \multicolumn{3}{c}{RULER at 32K} \\
\cmidrule(lr){2-4}\cmidrule(lr){5-7}
Working set & EAGLE-3 & DFlash & DSpark & EAGLE-3 & DFlash & DSpark \\
\midrule
Original (whole input) & 4.57 & 4.36 & 4.90 & 2.23 & 1.67 & 1.90 \\
Chosen sentences, renumbered & 4.55 & 4.30 & 4.74 & 4.05 & 3.69 & 4.29 \\
\hspace{0.8em}+ best sentence last & 4.56 & 4.56 & 4.83 & 4.19 & 3.96 & 4.35 \\
\hspace{1.6em}+ nearby passage kept whole (4K) & \best{4.61} & 4.54 & 4.88 & \best{4.21} & 3.96 & 4.36 \\
\hspace{2.4em}+ three best repeated once & \best{4.61} & 4.60 & 4.93 & 4.10 & 4.00 & \best{4.44} \\
\hspace{2.4em}+ three best repeated twice & 4.58 & 4.61 & 4.94 & 4.03 & \best{4.03} & \best{4.44} \\
\hspace{1.6em}+ nearby passage kept whole (2K) & 4.60 & 4.60 & 4.88 & 4.20 & 3.96 & 4.36 \\
\hspace{2.4em}+ three best repeated twice & \cellcolor{oursrow}4.56 & \cellcolor{oursrow}\best{4.68} & \cellcolor{oursrow}\best{4.95} & \cellcolor{oursrow}4.03 & \cellcolor{oursrow}\best{4.03} & \cellcolor{oursrow}\best{4.44} \\
\bottomrule
\end{tabular}
\end{table}
% ===== END tables/tab_layouts.tex =====
% ===== BEGIN tables/tab_ablation.tex =====
\begin{table}[h]
\centering
\caption{\tauval of Qwen3-4B DFlash on RULER, adding one part of \method at a time. Bold: the best in each column.}
\label{tab:ablation}
\small
\setlength{\tabcolsep}{4pt}
\begin{tabular}{l rrrr}
\toprule
Working set & 4K & 8K & 16K & 32K \\
\midrule
Original (whole input) & 4.36 & 3.36 & 2.29 & 1.67 \\
Chosen sentences, own positions & 4.43 & 3.49 & 2.54 & 2.14 \\
\quad + renumbered & 4.30 & 4.16 & 3.87 & 3.69 \\
\quad + best sentence last & 4.56 & 4.41 & 4.12 & 3.96 \\
\quad + nearby passage kept whole & 4.60 & 4.43 & 4.13 & 3.96 \\
\ourrow \quad + three best repeated (\method) & \best{4.68} & \best{4.48} & \best{4.21} & \best{4.03} \\
\bottomrule
\end{tabular}
\end{table}
% ===== END tables/tab_ablation.tex =====

\paragraph{First tokens.}
The first tokens of the input, the opening of the chat template, also get high scores.
On the five questions behind \cref{fig:method}, they rank among the three best in 246 of 259 selections, so they almost always take a place in the hot block.
We tried keeping the first 16, 32 or 64 tokens at the start of the working set and leaving them out of the ranking, which frees this place for a sentence.
This lowers $\tau$ by 0.11--0.18 (\cref{tab:head-tail}), so \method ranks the first tokens like any other text.
In \cref{fig:method}, the score bar of these tokens is cut, the other bars use a square-root scale, and the sentences are not drawn to scale.

% ===== BEGIN tables/tab_head_tail.tex =====
\begin{table}[h]
\centering
\caption{\tauval of Qwen3-4B DFlash on RULER when the first tokens of the input are kept at the start of the working set and left out of the ranking. Shaded: \method. Bold: the best in each column.}
\label{tab:head-tail}
\small
\setlength{\tabcolsep}{8pt}
\begin{tabular}{l rr rr}
\toprule
 & \multicolumn{2}{c}{256 recent tokens} & \multicolumn{2}{c}{512 recent tokens} \\
\cmidrule(lr){2-3} \cmidrule(l){4-5}
First tokens fixed & 8K & 32K & 8K & 32K \\
\midrule
none & \best{4.50} & \best{4.04} & \cellcolor{oursrow}\best{4.48} & \cellcolor{oursrow}\best{4.03} \\
16 & 4.38 & 3.93 & 4.34 & 3.91 \\
32 & 4.37 & 3.91 & 4.33 & 3.89 \\
64 & 4.33 & 3.91 & 4.30 & 3.89 \\
\bottomrule
\end{tabular}
\end{table}
% ===== END tables/tab_head_tail.tex =====

\FloatBarrier

\section{Serving with SGLang}
\label{sec:appendix-serving}

\paragraph{Implementation.}
In SGLang, \method chooses each request's working set after every verification step, with fused Triton kernels.
One kernel scores the cached keys of the four retrieval heads and keeps the best score of each sentence.
A sort and a layout kernel then build the working set, and a copy kernel moves the drafter's keys and values into it.
The input is cut at sentence ends and line breaks into sentences of at most 128 tokens.
These boundaries are found once when the input is read (0.4~ms for 113K tokens) and extended with each step's new tokens.
Choosing the working set takes 0.15--0.37~ms per step for inputs of 32K to 131K tokens on an H100.
Scoring reads only the keys of at most three KV heads in one layer, while verification reads the keys and values of every KV head in every attention layer.
The time to the first token barely changes.

\paragraph{All pairs.}
On RULER, \method is faster than the original drafter for all six drafter--target pairs of \cref{fig:speed}, up to 5.5$\times$ over the target alone for Qwen3.5-27B at 128K.
Decoded greedily, \method's outputs equal the original drafter's in all 384 RULER requests.

\paragraph{Windowed and SpecExtend.}
Both baselines follow the settings of their papers~\citep{jafari2026long,SpecExtend}.
We reimplement SpecExtend from its code, with each drafter's own block of draft tokens in place of its draft tree (\cref{sec:appendix-specextend}).

\paragraph{Concurrency.}
In \cref{tab:concurrency}, we send 64 RULER and 64 AgentLongBench requests to one H100 in groups of 1, 2, 4 or 8, and compare the decoding speed with that of the target alone for the same group size.
A group's prompts are read one after another, so each request is timed as in \cref{fig:speed}, but from the first token of the last request of its group.
\method is faster than the original drafter in every cell.
It keeps its speedup, which changes by at most 0.3$\times$ from its value at one request.

% ===== BEGIN tables/tab_concurrency.tex =====
\begin{table*}[h]
\centering
\caption{Decoding speedup over the target alone ($\times$) in SGLang on one H100, by the number of requests sent together (64 requests per cell). --: more requests than one H100 holds at this length. Bold: the better of each pair.}
\label{tab:concurrency}
\small
\setlength{\tabcolsep}{4pt}
\begin{tabular}{lll *{4}{r} c *{4}{r}}
\toprule
 & & & \multicolumn{4}{c}{RULER} & & \multicolumn{4}{c}{AgentLongBench} \\
\cmidrule(lr){4-7}\cmidrule(lr){9-12}
Target & Len & Drafter & 1 & 2 & 4 & 8 & & 1 & 2 & 4 & 8 \\
\midrule
 &  & DFlash & 1.3 & 1.3 & 1.3 & 1.3 &  & 1.4 & 1.5 & 1.5 & 1.4 \\
\ourrow \cellcolor{white}\multirow{-2}{*}{Qwen3-4B} & \cellcolor{white}\multirow{-2}{*}{32K} & \cellcolor{white}+ \method & \best{2.8} & \best{2.8} & \best{2.9} & \best{3.0} &  & \best{3.3} & \best{3.5} & \best{3.2} & \best{3.3} \\
\midrule
 &  & DSpark & 1.8 & 1.8 & 1.8 & 1.8 &  & 2.3 & 2.3 & 2.2 & 2.3 \\
\ourrow \cellcolor{white}\multirow{-2}{*}{Qwen3-8B} & \cellcolor{white}\multirow{-2}{*}{32K} & \cellcolor{white}+ \method & \best{3.2} & \best{3.3} & \best{3.3} & \best{3.4} &  & \best{3.4} & \best{3.5} & \best{3.4} & \best{3.5} \\
\midrule
 &  & DFlash & 2.7 & 2.7 & 2.6 & 2.6 &  & 2.8 & 3.2 & 3.1 & 3.2 \\
\ourrow \cellcolor{white} & \cellcolor{white}\multirow{-2}{*}{64K} & \cellcolor{white}+ \method & \best{4.6} & \best{4.6} & \best{4.6} & \best{4.5} &  & \best{5.1} & \best{4.9} & \best{5.3} & \best{5.0} \\
\addlinespace[3pt]
 &  & DFlash & 2.2 & 2.2 & 2.2 & -- &  & 2.6 & 2.8 & 2.7 & -- \\
\ourrow \cellcolor{white}\multirow{-4}{*}[1.5pt]{Qwen3.5-9B} & \cellcolor{white}\multirow{-2}{*}{128K} & \cellcolor{white}+ \method & \best{5.1} & \best{5.0} & \best{5.0} & -- &  & \best{5.1} & \best{5.4} & \best{5.2} & -- \\
\midrule
 &  & DFlash & 2.9 & -- & -- & -- &  & 4.9 & -- & -- & -- \\
\ourrow \cellcolor{white}\multirow{-2}{*}{Qwen3.6-27B} & \cellcolor{white}\multirow{-2}{*}{128K} & \cellcolor{white}+ \method & \best{5.4} & -- & -- & -- &  & \best{6.6} & -- & -- & -- \\
\bottomrule
\end{tabular}
\end{table*}
% ===== END tables/tab_concurrency.tex =====

\FloatBarrier

\section{Additional Results}
\label{sec:appendix-results}

\paragraph{Input length.}
\Cref{tab:main} reports one input length per target, 32K for Qwen3-4B and 128K for the other targets.
\Cref{tab:ruler-length} gives $\tau$ on RULER from 4K up to each target's native context window: 32K for the Qwen3 targets, 128K for Llama-3.1-8B and 256K for Qwen3.5-9B.
With limited compute, we run the two 27B targets only at the 128K of \cref{tab:main}.
From 4K to the longest length, every original drafter loses at least half of its $\tau$, while every drafter keeps at least three quarters of it with \method.
The Qwen3.5-9B drafter, for example, falls from 9.27 at 4K to 3.03 at 256K, and with \method from 9.34 to 8.20.

% ===== BEGIN tables/tab_ruler_length.tex =====
\begin{table*}[h]
\centering
\caption{\tauval on RULER (mean over the 13 tasks) by input length. --: beyond the target's native context window. $k$: draft tokens per step. Bold: the better of each pair.}
\label{tab:ruler-length}
\small
\setlength{\tabcolsep}{7pt}
\begin{tabular}{llc *{7}{r}}
\toprule
Target & Drafter & $k$ & 4K & 8K & 16K & 32K & 64K & 128K & 256K \\
\midrule
 & EAGLE-3 &  & \best{4.57} & 3.57 & 2.76 & 2.23 & -- & -- & -- \\
\ourrow \cellcolor{white} & \cellcolor{white}+ \method & \cellcolor{white}\multirow{-2}{*}{7} & 4.56 & \best{4.33} & \best{4.21} & \best{4.03} & -- & -- & -- \\
\addlinespace[3pt]
 & DFlash &  & 4.36 & 3.36 & 2.29 & 1.67 & -- & -- & -- \\
\ourrow \cellcolor{white} & \cellcolor{white}+ \method & \cellcolor{white}\multirow{-2}{*}{7} & \best{4.68} & \best{4.48} & \best{4.21} & \best{4.03} & -- & -- & -- \\
\addlinespace[3pt]
 & DSpark &  & 4.90 & 3.78 & 2.66 & 1.90 & -- & -- & -- \\
\ourrow \cellcolor{white}\multirow{-6}{*}[3pt]{Qwen3-4B} & \cellcolor{white}+ \method & \cellcolor{white}\multirow{-2}{*}{7} & \best{4.95} & \best{4.76} & \best{4.62} & \best{4.44} & -- & -- & -- \\
\midrule
 & EAGLE-3 &  & 4.32 & 3.03 & 2.32 & 1.85 & -- & -- & -- \\
\ourrow \cellcolor{white} & \cellcolor{white}+ \method & \cellcolor{white}\multirow{-2}{*}{7} & \best{4.33} & \best{4.21} & \best{4.07} & \best{4.15} & -- & -- & -- \\
\addlinespace[3pt]
 & DFlash &  & 4.37 & 3.65 & 2.59 & 1.92 & -- & -- & -- \\
\ourrow \cellcolor{white} & \cellcolor{white}+ \method & \cellcolor{white}\multirow{-2}{*}{7} & \best{4.65} & \best{4.49} & \best{4.37} & \best{4.34} & -- & -- & -- \\
\addlinespace[3pt]
 & DSpark &  & 4.75 & 3.79 & 2.90 & 2.29 & -- & -- & -- \\
\ourrow \cellcolor{white}\multirow{-6}{*}[3pt]{Qwen3-8B} & \cellcolor{white}+ \method & \cellcolor{white}\multirow{-2}{*}{7} & \best{4.82} & \best{4.64} & \best{4.52} & \best{4.49} & -- & -- & -- \\
\midrule
 & DFlash &  & 3.06 & 2.34 & 1.91 & 1.72 & 1.44 & 1.29 & -- \\
\ourrow \cellcolor{white}\multirow{-2}{*}{Llama-3.1-8B} & \cellcolor{white}+ \method & \cellcolor{white}\multirow{-2}{*}{9} & \best{4.25} & \best{3.96} & \best{3.87} & \best{3.79} & \best{3.66} & \best{3.32} & -- \\
\midrule
 & DFlash &  & 9.27 & 7.96 & 6.93 & 6.07 & 4.69 & 3.53 & 3.03 \\
\ourrow \cellcolor{white}\multirow{-2}{*}{Qwen3.5-9B} & \cellcolor{white}+ \method & \cellcolor{white}\multirow{-2}{*}{15} & \best{9.34} & \best{9.22} & \best{9.14} & \best{9.08} & \best{8.79} & \best{8.47} & \best{8.20} \\
\bottomrule
\end{tabular}
\end{table*}
% ===== END tables/tab_ruler_length.tex =====

\paragraph{SWE-bench and LoCoDiff.}
\label{sec:appendix-swebench}
\Cref{tab:swebench} gives $\tau$ by prompt length, with each drafter in its configuration of \cref{tab:main}.
\method gets the most tokens accepted in every cell, ahead of the other methods.
On SWE-bench, it reaches 3.99 with Qwen3-4B DFlash and 5.27 with the Qwen3.5-9B drafter, against 3.22 and 4.92 with SpecExtend.
On LoCoDiff, the gap is wider: 5.56 and 11.01, against 3.81 and 8.54.
Longer prompts do not lower acceptance with \method on SWE-bench: from 32K--64K to 64K--128K tokens, every drafter accepts slightly more with it, while the original Qwen3-4B DFlash and DSpark drafters fall from 1.87 to 1.31 and from 2.10 to 1.48.

% ===== BEGIN tables/tab_swebench.tex =====
\begin{table*}[t]
\centering
\caption{Acceptance length \tauval (tokens per step) on SWE-bench with the files to edit in the prompt (oracle retrieval) and on LoCoDiff (the cases that end before 16,384 new tokens), with the baselines of \cref{sec:setup}, by prompt length in target tokens (\cref{sec:appendix-experiments}). Qwen3-4B runs with YaRN. $k$: draft tokens per step. Bold: the best per drafter and column.}
\label{tab:swebench}
\small
\setlength{\tabcolsep}{5pt}
\begin{tabular}{llc *{6}{>{\hspace{7.7pt}}r}}
\toprule
 & & & \multicolumn{3}{c}{SWE-bench (oracle)} & \multicolumn{3}{c}{LoCoDiff} \\
\cmidrule(lr){4-6}\cmidrule(lr){7-9}
Target & Drafter & $k$ & 32K--64K & 64K--128K & All & 32K--64K & 64K--128K & All \\
\midrule
 & EAGLE-3 &  & 2.91 & 2.83 & 2.90 & 3.04 & 2.70 & 2.93 \\
 & + Windowed &  & 3.11 & 3.25 & 3.14 & 3.07 & 2.98 & 3.04 \\
 & + SpecExtend &  & 3.55 & 3.63 & 3.57 & 3.83 & 3.53 & 3.73 \\
\ourrow \cellcolor{white} & \cellcolor{white}+ \method & \cellcolor{white}\multirow{-4}{*}{7} & \best{4.04} & \best{4.09} & \best{4.05} & \best{5.13} & \best{4.98} & \best{5.08} \\
\addlinespace[3pt]
 & DFlash &  & 1.87 & 1.31 & 1.75 & 2.18 & 1.66 & 2.01 \\
 & + Windowed &  & 3.06 & 3.25 & 3.10 & 3.21 & 3.20 & 3.21 \\
 & + SpecExtend &  & 3.19 & 3.33 & 3.22 & 3.91 & 3.61 & 3.81 \\
\ourrow \cellcolor{white} & \cellcolor{white}+ \method & \cellcolor{white}\multirow{-4}{*}{7} & \best{3.97} & \best{4.10} & \best{3.99} & \best{5.59} & \best{5.50} & \best{5.56} \\
\addlinespace[3pt]
 & DSpark &  & 2.10 & 1.48 & 1.96 & 2.42 & 1.78 & 2.21 \\
 & + Windowed &  & 3.12 & 3.29 & 3.16 & 3.29 & 3.28 & 3.28 \\
 & + SpecExtend &  & 3.51 & 3.64 & 3.54 & 4.15 & 3.89 & 4.06 \\
\ourrow \cellcolor{white}\multirow{-12}{*}[3pt]{Qwen3-4B} & \cellcolor{white}+ \method & \cellcolor{white}\multirow{-4}{*}{7} & \best{4.18} & \best{4.29} & \best{4.20} & \best{5.94} & \best{5.91} & \best{5.93} \\
\midrule
 & DFlash &  & 4.01 & 3.92 & 3.99 & 7.12 & 6.64 & 6.91 \\
 & + Windowed &  & 3.58 & 3.81 & 3.62 & 5.43 & 5.64 & 5.52 \\
 & + SpecExtend &  & 4.92 & 4.94 & 4.92 & 8.70 & 8.32 & 8.54 \\
\ourrow \cellcolor{white}\multirow{-4}{*}{Qwen3.5-9B} & \cellcolor{white}+ \method & \cellcolor{white}\multirow{-4}{*}{15} & \best{5.25} & \best{5.35} & \best{5.27} & \best{11.25} & \best{10.72} & \best{11.01} \\
\bottomrule
\end{tabular}
\end{table*}
% ===== END tables/tab_swebench.tex =====

\paragraph{Fitting Proposition 1.}
Within the effective range, a longer input dilutes the drafter's attention on the needed text (the second cause of \cref{sec:exposure}).
\Cref{prop:length} turns this dilution into a formula for $\tau$, and we test whether the formula predicts $\tau$ at an input length that the fit did not use.
Part (ii) gives $\tau$ at an input length $L$ from two numbers per drafter (\cref{eq:tau-length}, with the weight $a(L)$ of \cref{eq:attention}): $p_{\max}$, the acceptance when all attention is on the needed token, and $s$, by which the logit of the needed token stands above the rest.
We use the distance task with the original drafters, and only the cells in which the needed text lies at most a quarter of the effective range back (at most 1K tokens for an effective range of 4K), where distance does not lower acceptance.
For each drafter and each of the three families, we choose the $p_{\max}$ and $s$ with which the formula comes closest to the $\tau$ measured at 8K and 32K.
With these values, the formula predicts $\tau$ at 16K with a mean error of 3.4\% over the 105 cells of all 12 drafters; \cref{fig:mechanism}e plots the predicted $\tau$ of these cells against the measured one.
Predicting beyond the fitted lengths is harder: fitted at 8K and 16K, the formula predicts $\tau$ at 32K with a mean error of 6.9\%.
Two simpler predictions do worse there: reusing the 16K value, as if length did not matter, gives 16.4\%, and a straight line in $\log L$ through 8K and 16K gives 9.8\%.
Two numbers per drafter thus describe how $\tau$ falls with the input length, which supports dilution as the cause of this fall.
The fitted $s$ tells how much attention a longer input takes from the needed text.
On a passage, $s$ ranges from 11.5 to 15.0 for all drafters except that of Qwen3.6-27B; by \cref{eq:attention}, the needed token then keeps 0.92--1.00 of the attention at 8K and 0.75--0.99 at 32K.
For Qwen3.6-27B, $s$ is 19.0, and the weight stays above 0.99 at 32K.
The formula does not predict the effective range itself, which we take from \cref{sec:distance-not-length}.

\paragraph{Independent acceptance.}
\Cref{eq:p-def} is the tokens per step of draft tokens that are accepted independently with one probability~\citep{leviathan2023fast}, and real drafters need not accept their tokens in this way.
\Cref{prop:length} therefore does not assume independence: it defines $p$ from $\tau$ by this equation, so that $p$ is the one probability that would give the drafter's tokens per step.
\Cref{tab:step-independence} shows what this $p$ stands for in each drafter: it compares $p$ with the acceptance $q_j$ measured at each draft position $j$, among the steps that accepted all earlier positions, on the cells of the fit.
If the draft tokens were accepted independently with one probability, every $q_j$ would equal $p$, and a fraction $p^{7}$ of the steps would accept all seven tokens.
For five drafters, this nearly holds: the three DFlash drafters and the DSpark drafters of Qwen3-8B and Qwen3-14B.
Each of their positions is within 0.07 of $p$, and the share of steps that accept all seven tokens is within 0.02 of $p^{7}$.
For Qwen3-4B DFlash, for example, $\tau = 3.67$ gives $p = 0.76$: the seven positions are accepted at 0.69 to 0.77, and 0.13 of the steps accept all seven tokens, against 0.14 for $p^{7}$.
The other four drafters deviate in two ways.
The EAGLE-3 drafters of Qwen3-4B and Qwen3-8B reject the first draft token more often than independence predicts but, once it is accepted, more often accept all seven.
The EAGLE-3 drafter of Qwen3-14B and the DSpark drafter of Qwen3-4B accept the later positions and all seven tokens less often than independence predicts.
For every drafter, $p$ lies between the lowest and the highest $q_j$, as \cref{eq:p-bounds} requires.
For five of the nine drafters, $p$ is thus close to the acceptance of every draft position; for the other four, it is one number between positions that differ.
In both cases, \cref{prop:length} holds as stated, since it uses only $\tau$ and this $p$.
% ===== BEGIN tables/tab_step_independence.tex =====
\begin{table}[!htb]
\centering
\caption{Conditional acceptance by draft position~\citep{cheng2026dspark} of the original drafters on the distance task, in the cells with the needed text within a quarter of the effective range (8K, 16K and 32K; three families): among the steps that accepted all earlier positions, the fraction that also accepts this one, the $q_j$ in the proof of \cref{prop:length}. $p$: the acceptance probability of \cref{prop:length}, defined from the measured \tauval by \cref{eq:p-def} with $k = 7$. If the draft tokens were accepted independently, every position would be accepted with probability $p$, and a fraction $p^{7}$ of the steps would accept all seven draft tokens.}
\label{tab:step-independence}
\small
\setlength{\tabcolsep}{5pt}
\begin{tabular}{l rr rrrrrrr rr}
\toprule
 & & & \multicolumn{7}{c}{$q_j$ at draft position $j$} & \multicolumn{2}{c}{All seven accepted} \\
\cmidrule(lr){4-10} \cmidrule(l){11-12}
Drafter & \tauval & $p$ & 1 & 2 & 3 & 4 & 5 & 6 & 7 & measured & $p^{7}$ \\
\midrule
\multicolumn{12}{l}{\textit{Qwen3-4B}} \\
\quad EAGLE-3 & 4.15 & 0.80 & 0.68 & 0.81 & 0.86 & 0.89 & 0.90 & 0.90 & 0.89 & 0.31 & 0.21 \\
\quad DFlash & 3.67 & 0.76 & 0.76 & 0.76 & 0.76 & 0.77 & 0.75 & 0.73 & 0.69 & 0.13 & 0.14 \\
\quad DSpark & 4.11 & 0.80 & 0.78 & 0.82 & 0.84 & 0.80 & 0.75 & 0.70 & 0.66 & 0.15 & 0.20 \\
\addlinespace[2pt]
\multicolumn{12}{l}{\textit{Qwen3-8B}} \\
\quad EAGLE-3 & 3.73 & 0.76 & 0.68 & 0.77 & 0.83 & 0.84 & 0.83 & 0.80 & 0.77 & 0.18 & 0.15 \\
\quad DFlash & 3.97 & 0.78 & 0.83 & 0.75 & 0.75 & 0.80 & 0.80 & 0.76 & 0.74 & 0.16 & 0.18 \\
\quad DSpark & 4.64 & 0.84 & 0.83 & 0.84 & 0.84 & 0.85 & 0.84 & 0.83 & 0.81 & 0.28 & 0.29 \\
\addlinespace[2pt]
\multicolumn{12}{l}{\textit{Qwen3-14B}} \\
\quad EAGLE-3 & 3.76 & 0.77 & 0.78 & 0.81 & 0.77 & 0.71 & 0.69 & 0.69 & 0.73 & 0.12 & 0.15 \\
\quad DFlash & 5.31 & 0.88 & 0.86 & 0.87 & 0.90 & 0.90 & 0.90 & 0.88 & 0.81 & 0.39 & 0.40 \\
\quad DSpark & 5.71 & 0.90 & 0.87 & 0.90 & 0.92 & 0.93 & 0.92 & 0.91 & 0.87 & 0.49 & 0.48 \\
\bottomrule
\end{tabular}
\end{table}
% ===== END tables/tab_step_independence.tex =====

\begin{figure}[h]
  \centering
  \includegraphics[width=\textwidth]{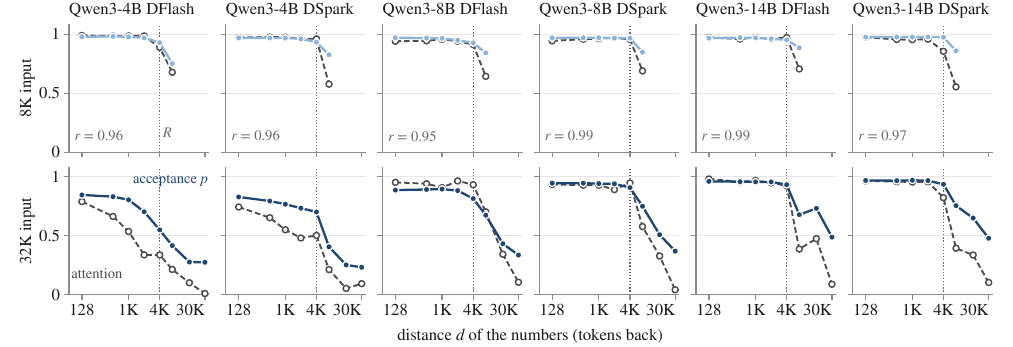}
  \caption{The attention on the numbers (dashed) and the acceptance probability $p$ of a draft token (solid), computed from the measured $\tau$ by \cref{eq:p-def}, fall together as the numbers move back; six Qwen3 drafters in an 8K and a 32K input. Dotted: the effective range $R$. $r$: the correlation of the two over each drafter's 14 points (6 distances at 8K, 8 at 32K).}
  \label{fig:attention-accept}
\end{figure}

\paragraph{Acceptance and attention.}
\label{sec:appendix-attention-accept}
\Cref{prop:length} makes one assumption about acceptance: $p$ grows in proportion to the attention on the needed token (\cref{eq:p-assumption}).
The fit above tests it only through $\tau$; \cref{fig:attention-accept} tests it with measured attention.
For the six DFlash and DSpark drafters of Qwen3, we measure the attention on the numbers as for \cref{fig:mechanism}b, at six distances in an 8K input and eight in a 32K input.
For each of these 14 cells, the figure shows this attention next to the $p$ that \cref{eq:p-def} gives for the measured $\tau$.
Acceptance follows the attention whether the distance or the input length lowers it: the correlation over the 14 cells is 0.95--0.99 for the six drafters.
The proportional form does not hold at low attention: in the cell where the numbers get the least attention, 0.01--0.11, $p$ is still 0.25--0.49.
The fit of \cref{prop:length} uses only cells with the needed text within a quarter of the effective range, where the numbers get most of the attention.
A formula with such a floor $p_0$,
\begin{equation}
  p = p_0 + (p_{\max} - p_0)\,a,
  \label{eq:floor}
\end{equation}
with $p_0$ taken from the cell with the farthest needle, does not predict $\tau$ better in these cells: its mean errors are 3.9\% at 16K and 7.8\% at 32K, against 3.4\% and 6.9\% for the formula of \cref{prop:length}.
The assumption thus describes these six drafters where \cref{prop:length} is applied, with most of the attention on the needed text; once this attention is nearly gone, acceptance keeps a floor, and the proportional form predicts too low an acceptance.

\paragraph{Test of the placement principle.}
\label{sec:appendix-principle}
The placement principle says that a method restores acceptance when it places the needed text within the effective range, however it chooses this text (\cref{sec:exposure}).
\Cref{tab:principle} tests it with eight ways of choosing what the drafter reads, on nine RULER tasks at 32K, the needle tasks and variable tracking, with Qwen3-4B DFlash and 100 rows per task.
An answer step is a step whose committed tokens all belong to the answer, which these tasks take from a needle.
The needle is within the range at such a step when the drafter reads all of it with its farthest token at most 4,096 tokens back, and the recall of a way is the share of its answer steps in which this holds.
Five of the eight ways share the layout of \method and differ only in how they score the input; the other three are the most recent 2K tokens, SpecExtend, and 16-token chunks kept in the order of the input.
In this layout (\cref{sec:method}), whole sentences fill a 2K-token working set that ends with the 512 most recent tokens, and two more copies of the three best sentences stand right before these tokens.
SpecExtend ranks chunks by the averaged attention of all heads in the target's last layer, and such an average can be dominated by heads that look only at the start and end of the input~\citep{CompressKV}; \method scores with the retrieval heads of the strongest layer (\cref{sec:appendix-srh}).
If the principle holds, $\tau$ follows the recall, whichever way reaches it.

$\tau$ rises with recall, from 1.63 with the most recent tokens to 4.35 with \method and 4.39 with the oracle.
The last two columns of \cref{tab:principle} show why: with the needle within the range, an answer step produces 3.43--4.23 tokens whichever way chose the text, and 1.18--2.17 without.
The ways thus differ mainly in how often they place the needle within the range, which is what the principle states.
How the input is scored matters in two smaller ways.
It sets the recall: with four retrieval heads and \method's layout, recall is 12.4\% in the last layer and 97.5\% in layer 13, and other heads of layer 13 reach 86.7--97.1\%.
It also changes $\tau$ within the range, by up to 18\% among the five ways with \method's layout, which produce 3.58--4.23 tokens per step there.
Where the drafter does not read the needle at all, the seven ways other than the oracle produce 1.16--1.39 tokens per step.
With the most recent tokens, the needle is within the range in only 42 of 11,468 answer steps, those in which it lies among the last 2K tokens anyway; these steps produce 6.36 tokens each and are left out of \cref{tab:principle}.
$\tau$ does not rise along a straight line with recall, since a way with low recall needs more steps for the same answers: 8,805 answer steps with SpecExtend, against 1,851 with the oracle.
Compared with a straight line from the most recent tokens to the oracle, SpecExtend, the 16-token chunks and the last layer lie 18--29\% higher, and the three ways that score with layer 13 within 3.4\%.

\Cref{tab:principle-9b} repeats the test with the Qwen3.5-9B DFlash drafter at 128K.
Recall separates three levels there: the most recent tokens reach 0.1\% and 2.80 tokens per step, SpecExtend 84.8\% and 7.14, and the other six ways at least 99.7\% and 9.42--9.84.
These six score the input with different heads and layers, the retrieval heads of the last attention layer among them, and their $\tau$ differs by less than 5\%: once the needle is within the range, the way of choosing it matters little.
Where the needle is absent, a step produces 1.15 tokens with SpecExtend and 1.93 with the most recent tokens.
The layout is what still matters within the range: with the needle in 16-token chunks kept in the input's order, the answer steps produce 4.81 tokens each, against 7.91--8.26 with \method's layout, and the same answers take 1,107 such steps, against 576--636.
% ===== BEGIN tables/tab_principle_9b.tex =====
\begin{table}[h]
\centering
\caption{The comparison of \cref{tab:principle} with Qwen3.5-9B DFlash at 128K; columns and marks as there. Last attention layer: layer 31.}
\label{tab:principle-9b}
\small
\setlength{\tabcolsep}{4pt}
\begin{tabular}{l rrrr}
\toprule
 & & & \multicolumn{2}{c}{answer steps} \\
\cmidrule(l){4-5}
Chosen by & Recall & \tauval & in range & out \\
\midrule
Most recent 2K tokens & 0.1 & 2.80 & -- & 1.93 \\
SpecExtend & 84.8 & 7.14 & 6.33 & 1.83 \\
16-token chunks, layer 19 & 99.7 & 9.62 & 4.81 & -- \\
4 random heads, layer 19$^\ast$ & 99.8 & 9.65 & 8.26 & -- \\
All 16 heads, layer 19$^\ast$ & 99.8 & 9.64 & 8.09 & -- \\
4 SRHs, last attention layer$^\ast$ & 99.8 & 9.42 & 8.01 & -- \\
\ourrow 4 SRHs, layer 19 (\method)$^\ast$ & 100.0 & 9.70 & 7.94 & -- \\
Oracle$^\ast$ & 100.0 & 9.84 & 7.91 & -- \\
\bottomrule
\end{tabular}
\end{table}
% ===== END tables/tab_principle_9b.tex =====

\paragraph{Oracle.}
An oracle that scores the answer's text above everything else and keeps \method's layout leaves little to gain: on the nine RULER needle tasks, it reaches 4.39 tokens per step against 4.35 with \method, and on the three families of the distance task, \method reaches 100--104\% of the oracle's $\tau$ (\cref{tab:oracle}).

% ===== BEGIN tables/tab_oracle.tex =====
\begin{table}[h]
\centering
\caption{\tauval at 32K with an oracle that scores the answer's text above everything else and keeps \method's layout. orig.: the original drafter. Distance task: mean over the eight distances. RULER: the nine tasks whose answer comes from needles in the input (the needle tasks and variable tracking). Bold: the best in each row.}
\label{tab:oracle}
\small
\setlength{\tabcolsep}{5pt}
\begin{tabular}{l rFrr}
\toprule
Task & orig. & \method & Oracle & \method / oracle \\
\midrule
\multicolumn{5}{l}{\textit{Qwen3-4B DFlash}} \\
\quad RULER, 9 needle tasks & 1.54 & 4.35 & \best{4.39} & 99\% \\
\quad Distance, numbers & 2.93 & 7.36 & \best{7.37} & 100\% \\
\quad Distance, passage & 2.46 & \best{6.14} & 5.91 & 104\% \\
\quad Distance, multi-doc QA & 2.10 & 3.93 & \best{3.94} & 100\% \\
\bottomrule
\end{tabular}
\end{table}
% ===== END tables/tab_oracle.tex =====

\paragraph{Sensitivity.}
Changing one setting of \method at a time (\cref{tab:sensitivity}) moves $\tau$ by at most 0.07 tokens per step at 8K and 32K, except a hot block of a single sentence, which lowers it to 4.36 and 3.84.

% ===== BEGIN tables/tab_sensitivity.tex =====
\begin{table}[h]
\centering
\caption{\tauval of Qwen3-4B DFlash on RULER, one setting of \method changed at a time. \method: a budget of 2K tokens, 512 recent tokens, a hot block of 3 sentences placed twice and the near rule at 2K. Bold: the best in each column.}
\label{tab:sensitivity}
\small
\setlength{\tabcolsep}{8pt}
\begin{tabular}{l rr}
\toprule
Setting & 8K & 32K \\
\midrule
\ourrow \method & 4.48 & 4.03 \\
\midrule
budget 1K & 4.45 & 4.03 \\
budget 4K & 4.45 & \best{4.05} \\
recent 256 & \best{4.50} & 4.04 \\
recent 1024 & 4.42 & 3.96 \\
hot block of 1 sentence & 4.36 & 3.84 \\
hot block of 5 sentences & 4.48 & \best{4.05} \\
hot block once & 4.47 & 4.00 \\
hot block 3 times & 4.47 & 4.02 \\
near rule at the effective range (4K) & 4.44 & 4.03 \\
\bottomrule
\end{tabular}
\end{table}
% ===== END tables/tab_sensitivity.tex =====
\FloatBarrier

\paragraph{Capping distances and fine-tuning.}
\label{sec:appendix-cap}
We compare \method with two fixes that change the drafter: capping its distances (\cref{sec:clamp}) and fine-tuning it on long texts. \Cref{tab:clamp} reports the cap, the original drafter and \method on the three families of the distance task.
The cap helps most when the needed text lies far back: at 32K, it raises $\tau$ from 1.67 to 6.10 on numbers and from 1.47 to 3.72 on a passage, against 7.51 and 6.27 with \method.
It removes about two thirds of the loss with length: with the numbers within 1K tokens, $\tau$ falls from 7.44 at 8K to 4.52 at 32K, and only to 6.43 with the cap; \method stays at 7.50 or above.
\Cref{tab:alternatives} also lists Qwen3-4B DFlash fine-tuned on long texts: we train it for 4 epochs on 8,742 documents of up to 32K tokens from LongAlign-10k~\citep{bai2024longalign}.
On RULER at 32K, it reaches 3.32, against 3.19 with the cap and 4.03 with \method.
Both fixes thus recover part of the loss, and \method recovers more than either.

% ===== BEGIN tables/tab_clamp.tex =====
\begin{table}[h]
\centering
\caption{\tauval of Qwen3-4B DFlash on the distance task, averaged over the cells with the needed text within 1K tokens (near) or at least 4K tokens back (far). Bold: the best per family and column.}
\label{tab:clamp}
\small
\setlength{\tabcolsep}{5pt}
\begin{tabular}{l rr rr rr}
\toprule
 & \multicolumn{2}{c}{8K} & \multicolumn{2}{c}{16K} & \multicolumn{2}{c}{32K} \\
\cmidrule(lr){2-3} \cmidrule(lr){4-5} \cmidrule(l){6-7}
Working set & near & far & near & far & near & far \\
\midrule
\multicolumn{7}{l}{\textit{numbers}} \\
\quad Original & 7.44 & 4.93 & 6.72 & 3.02 & 4.52 & 1.67 \\
\quad Distances capped at 2K & 7.44 & 7.19 & 7.21 & 6.90 & 6.43 & 6.10 \\
\ourrow \quad \method & \best{7.68} & \best{7.66} & \best{7.75} & \best{7.67} & \best{7.50} & \best{7.51} \\
\addlinespace[2pt]
\multicolumn{7}{l}{\textit{passage}} \\
\quad Original & 6.13 & 2.91 & 4.93 & 1.98 & 3.62 & 1.47 \\
\quad Distances capped at 2K & 6.53 & 4.74 & 6.18 & 4.43 & 5.58 & 3.72 \\
\ourrow \quad \method & \best{6.84} & \best{6.54} & \best{6.86} & \best{6.39} & \best{6.77} & \best{6.27} \\
\addlinespace[2pt]
\multicolumn{7}{l}{\textit{multi-doc QA}} \\
\quad Original & 3.68 & 3.10 & 3.18 & 2.58 & 2.31 & 1.92 \\
\quad Distances capped at 2K & 4.12 & 3.89 & 3.78 & 3.62 & 3.28 & 3.15 \\
\ourrow \quad \method & \best{4.38} & \best{4.36} & \best{4.26} & \best{4.28} & \best{4.02} & \best{3.94} \\
\bottomrule
\end{tabular}
\end{table}
% ===== END tables/tab_clamp.tex =====
% ===== BEGIN tables/tab_alternatives.tex =====
\begin{table}[h]
\centering
\caption{Qwen3-4B DFlash on RULER at 32K: \tauval and speedup over the target alone in SGLang (--: not run). Bold: the best per column.}
\label{tab:alternatives}
\small
\setlength{\tabcolsep}{5pt}
\begin{tabular}{l rr}
\toprule
Drafting at 32K & \tauval & Speedup ($\times$) \\
\midrule
\multicolumn{3}{l}{\textit{Same drafter, whole input}} \\
\quad Original & 1.67 & 1.3 \\
\quad Distances capped at 2K & 3.19 & -- \\
\quad Fine-tuned on long texts & 3.32 & -- \\
\addlinespace[2pt]
\multicolumn{3}{l}{\textit{Same drafter, 2K tokens}} \\
\ourrow \quad \method & \best{4.03} & \best{2.8} \\
\bottomrule
\end{tabular}
\end{table}
% ===== END tables/tab_alternatives.tex =====

\begin{figure}[h]
  \centering
  \includegraphics[width=3.25in]{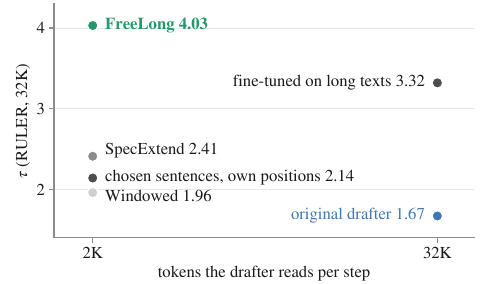}
  \caption{\tauval against the tokens the drafter reads per step, Qwen3-4B DFlash on RULER at 32K. Chosen sentences, own positions: the chosen sentences without renumbering (\cref{tab:ablation}). Fine-tuned on long texts: \cref{tab:alternatives}.}
  \label{fig:plane}
\end{figure}

\paragraph{Cost against acceptance.}
Among the drafter-based methods of \cref{sec:experiments}, \method reads as little context per step as the other 2K methods and gets the most tokens accepted (\cref{fig:plane}).

\FloatBarrier

\paragraph{Sampling.}
\label{sec:appendix-sampling}
The gains of \method carry over from greedy decoding to sampling.
\Cref{tab:main} reports RULER under greedy decoding and AgentLongBench under its official sampling at temperature 0.7.
Here we also run RULER under speculative sampling at temperature 1, which keeps the target's output distribution: the drafter's guesses are sampled from its own distribution and accepted with the usual rejection rule.
\Cref{tab:sampling} compares greedy decoding and sampling at 4K and 32K.
At 32K, \method raises $\tau$ of the Qwen3.5-9B DFlash drafter from 4.99 to 7.87 tokens per step under sampling, close to 6.07 to 9.08 under greedy decoding.
At 4K, the change ranges from $-0.09$ to $+0.48$ under sampling and from $-0.01$ to $+0.32$ under greedy decoding.
\Cref{tab:sampling-long} extends \cref{tab:sampling-main} to 256K: $\tau$ with \method is 1.7--2.6$\times$ that of the original drafter under sampling, against 1.8--2.7$\times$ under greedy decoding.

% ===== BEGIN tables/tab_sampling.tex =====
\begin{table}[h]
\centering
\caption{\tauval on RULER at 4K and 32K under greedy decoding and speculative sampling at temperature 1; the Qwen3-4B cells at 32K are those of \cref{tab:sampling-long}. orig.: the original drafter. $k$: draft tokens per step. Bold: the better of each pair.}
\label{tab:sampling}
\small
\setlength{\tabcolsep}{4.5pt}
\begin{tabular}{lc *{3}{rF} rF}
\toprule
 & & \multicolumn{4}{c}{Greedy} & \multicolumn{4}{c}{Sampling, $T = 1$} \\
\cmidrule(lr){3-6} \cmidrule(l){7-10}
 & & \multicolumn{2}{c}{4K} & \multicolumn{2}{c}{32K} & \multicolumn{2}{c}{4K} & \multicolumn{2}{c}{32K} \\
\cmidrule(lr){3-4} \cmidrule(lr){5-6} \cmidrule(lr){7-8} \cmidrule(lr){9-10}
Drafter & $k$ & orig. & \method & orig. & \method & orig. & \method & orig. & \method \\
\midrule
Qwen3-4B EAGLE-3 & 7 & \best{4.57} & 4.56 & 2.23 & \best{4.03} & \best{4.18} & 4.09 & 2.11 & \best{3.65} \\
Qwen3-4B DFlash & 7 & 4.36 & \best{4.68} & 1.67 & \best{4.03} & 4.00 & \best{4.48} & 1.47 & \best{3.88} \\
Qwen3-4B DSpark & 7 & 4.90 & \best{4.95} & 1.90 & \best{4.44} & 4.85 & \best{4.88} & 1.88 & \best{4.39} \\
Qwen3.5-9B DFlash & 15 & 9.27 & \best{9.34} & 6.07 & \best{9.08} & 8.17 & \best{8.21} & 4.99 & \best{7.87} \\
\bottomrule
\end{tabular}
\end{table}
% ===== END tables/tab_sampling.tex =====
% ===== BEGIN tables/tab_sampling_long.tex =====
\begin{table}[h]
\centering
\caption{\tauval on RULER at 32K to 256K under greedy decoding and speculative sampling at temperature 1. orig.: the original drafter. Bold: the better of each pair.}
\label{tab:sampling-long}
\small
\setlength{\tabcolsep}{5pt}
\begin{tabular}{l rF rF}
\toprule
 & \multicolumn{2}{c}{Greedy} & \multicolumn{2}{c}{Sampling, $T = 1$} \\
\cmidrule(lr){2-3} \cmidrule(lr){4-5}
Drafter & orig. & \method & orig. & \method \\
\midrule
\multicolumn{5}{l}{\textit{Qwen3-4B, 32K}} \\
\quad EAGLE-3 & 2.23 & \best{4.03} & 2.11 & \best{3.65} \\
\quad DFlash & 1.67 & \best{4.03} & 1.47 & \best{3.88} \\
\quad DSpark & 1.90 & \best{4.44} & 1.88 & \best{4.39} \\
\addlinespace[2pt]
\multicolumn{5}{l}{\textit{Qwen3.5-9B DFlash}} \\
\quad 128K & 3.53 & \best{8.47} & 3.05 & \best{7.12} \\
\quad 256K & 3.03 & \best{8.20} & 2.72 & \best{6.75} \\
\bottomrule
\end{tabular}
\end{table}
% ===== END tables/tab_sampling_long.tex =====
\FloatBarrier

\paragraph{Block size.}
\label{sec:block-size}
A DFlash drafter proposes a block of draft tokens in one forward pass.
Its block size $k$ is the number of draft tokens it proposes per step: 7 for the drafters of \cref{tab:main}, and 15 for the DFlash drafters of \citet{chen2026dflash}, whose blocks of 16 positions start with the last accepted token.
A larger block can raise $\tau$, but only while the drafter keeps guessing right.
\Cref{tab:block} compares the two block sizes at 32K.
\method gains more with the larger block: on RULER, it raises $\tau$ of the Qwen3-4B drafter with $k = 15$ from 1.74 to 5.86 (3.4$\times$), against 1.67 to 4.03 (2.4$\times$) with $k = 7$.
The same holds for Qwen3-8B and on AgentLongBench.
The two sets of drafters were trained separately, so the comparison also reflects how each set was trained.
% ===== BEGIN tables/tab_block.tex =====
\begin{table}[h]
\centering
\caption{Mean \tauval at 32K of DFlash drafters with two block sizes $k$ (draft tokens per step) on RULER and AgentLongBench; $k = 7$: the drafters of \cref{tab:main} and, for Qwen3-8B, of \cref{tab:ruler,tab:agentlongbench}; $k = 15$: those of \citet{chen2026dflash}. orig.: the original drafter; Gain: $\tau$ with \method divided by orig. Bold: the better of the two block sizes in each column.}
\label{tab:block}
\small
\setlength{\tabcolsep}{3pt}
\begin{tabular}{l rFr rFr}
\toprule
 & \multicolumn{3}{c}{RULER} & \multicolumn{3}{c}{AgentLongBench} \\
\cmidrule(lr){2-4} \cmidrule(lr){5-7}
Drafter & orig. & \method & Gain & orig. & \method & Gain \\
\midrule
\multicolumn{7}{l}{\textit{Qwen3-4B DFlash, 32K}} \\
\quad $k = 7$ & 1.67 & 4.03 & 2.4$\times$ & 1.84 & 3.95 & 2.1$\times$ \\
\quad $k = 15$ & \best{1.74} & \best{5.86} & \best{3.4}$\times$ & \best{1.85} & \best{4.36} & \best{2.4}$\times$ \\
\addlinespace[2pt]
\multicolumn{7}{l}{\textit{Qwen3-8B DFlash, 32K}} \\
\quad $k = 7$ & \best{1.92} & 4.34 & 2.3$\times$ & \best{2.29} & 3.82 & 1.7$\times$ \\
\quad $k = 15$ & 1.71 & \best{6.18} & \best{3.6}$\times$ & 1.74 & \best{4.03} & \best{2.3}$\times$ \\
\bottomrule
\end{tabular}
\end{table}
% ===== END tables/tab_block.tex =====
\FloatBarrier

\begin{figure*}[h]
  \centering
  \includegraphics[width=\textwidth]{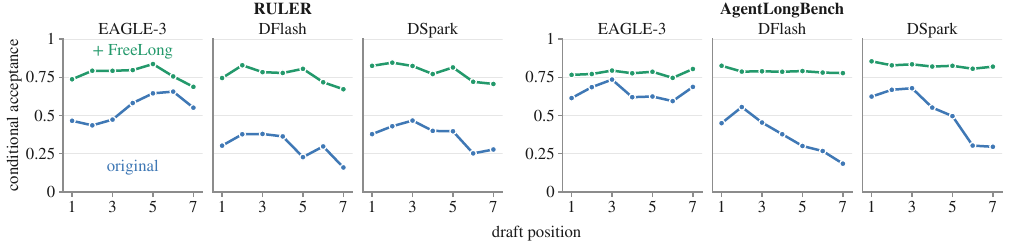}
  \caption{Conditional acceptance by draft position on Qwen3-4B at 32K: among the steps that accepted all earlier positions, the fraction that also accepts this one (averaged over the tasks or question types, without each request's last step). RULER is decoded greedily and AgentLongBench with sampling.}
  \label{fig:cond-accept}
\end{figure*}

\paragraph{Acceptance by draft position.}
For the three Qwen3-4B drafters at 32K, \cref{fig:cond-accept} shows how often each draft position is accepted, counted over the steps in which all earlier positions were accepted~\citep{cheng2026dspark}, on RULER and AgentLongBench.
At every position and for every drafter, this acceptance is higher with \method than with the original drafter.

\FloatBarrier

\paragraph{The law in long reasoning.}
\label{sec:appendix-aime-traces}
\label{sec:output-length}
\label{sec:workloads}
\Cref{sec:distance-not-length} shows the proximity law in Qwen3-4B's AIME solutions, and \cref{sec:experiments} how \method raises acceptance there.
\Cref{tab:aime-distance} gives the full result for the DFlash drafters of Qwen3-4B and Qwen3-8B, on the first of the four traces of each AIME 2025 problem.
It groups the steps 16K to 32K tokens into a trace by how far back the earlier text lies that their next tokens repeat.
For both drafters, steps that need text from fewer than 256 tokens back produce 1.5--1.6$\times$ as many tokens per step as steps that need text from more than 8K tokens back, and the latter about 1.1$\times$ as many as steps that repeat no earlier text.
With \method, Qwen3-4B DFlash accepts more at every distance, and beyond 8K it rises from 2.43 to 4.54 tokens per step.

% ===== BEGIN tables/tab_aime_distance.tex =====
\begin{table}[h]
\centering
\caption{\tauval on AIME 2025 traces (the first of each problem, 30 per target) for the steps 16K to 32K tokens into the generation, by how far back the earlier text lies that their next tokens repeat; none: the steps that repeat no earlier text. Bold: the better of each pair (Qwen3-4B).}
\label{tab:aime-distance}
\small
\setlength{\tabcolsep}{6pt}
\begin{tabular}{l rrrrrr}
\toprule
Drafter & $<$256 & 256--1K & 1--4K & 4--8K & $>$8K & none \\
\midrule
\multicolumn{7}{l}{\textit{Qwen3-4B}} \\
\quad DFlash & 3.88 & 3.35 & 2.89 & 2.65 & 2.43 & 2.28 \\
\ourrow \quad + \method & \best{6.06} & \best{5.38} & \best{4.88} & \best{4.82} & \best{4.54} & \best{3.34} \\
\addlinespace[2pt]
\multicolumn{7}{l}{\textit{Qwen3-8B}} \\
\quad DFlash & 4.61 & 4.21 & 3.75 & 3.30 & 3.01 & 2.85 \\
\bottomrule
\end{tabular}
\end{table}
% ===== END tables/tab_aime_distance.tex =====
\FloatBarrier

\paragraph{Gain along a generation.}
In \cref{tab:aime-others}, each trace is cut into 8K bins of output, and $\tau$ is given per bin for the DFlash drafters of Qwen3-4B and Qwen3-8B.
For both drafters and both years, the gain of \method grows from bin to bin, from $+0.12$ to $+0.15$ tokens per step in the first 8K tokens to $+1.00$ to $+1.63$ between 24K and 32K.
This agrees with the law: as the output grows, more of the earlier text lies beyond the drafter's effective range.
For Qwen3-4B DFlash, \method stays above Windowed and SpecExtend in every bin.
The 2025 traces were sampled with Transformers, the 2026 traces with SGLang.
% ===== BEGIN tables/tab_aime_others.tex =====
\begin{table*}[h]
\centering
\caption{\tauval in AIME reasoning for the DFlash drafters of Qwen3-4B and Qwen3-8B, by where in the output a step starts, on the same traces for every method. $k$: draft tokens per step. Bold: the best per drafter and column.}
\label{tab:aime-others}
\small
\setlength{\tabcolsep}{5pt}
\begin{tabular}{llc *{8}{r}}
\toprule
 & & & \multicolumn{4}{c}{AIME 2025} & \multicolumn{4}{c}{AIME 2026} \\
\cmidrule(lr){4-7}\cmidrule(lr){8-11}
Target & Drafter & $k$ & 0--8K & 8--16K & 16--24K & 24--32K & 0--8K & 8--16K & 16--24K & 24--32K \\
\midrule
 & DFlash &  & 3.38 & 3.16 & 2.79 & 2.44 & 3.36 & 3.12 & 2.76 & 2.60 \\
 & + Windowed &  & 3.32 & 3.45 & 3.54 & 3.47 & 3.30 & 3.42 & 3.44 & 3.75 \\
 & + SpecExtend &  & 3.42 & 3.68 & 3.78 & 3.75 & 3.40 & 3.64 & 3.69 & 4.02 \\
\ourrow \cellcolor{white}\multirow{-4}{*}{Qwen3-4B} & \cellcolor{white}+ \method & \cellcolor{white}\multirow{-4}{*}{7} & \best{3.50} & \best{3.84} & \best{3.98} & \best{3.98} & \best{3.48} & \best{3.78} & \best{3.87} & \best{4.23} \\
\midrule
 & DFlash &  & 3.38 & 3.37 & 3.19 & 2.96 & 3.33 & 3.39 & 3.30 & 2.99 \\
 & + Windowed &  & 3.36 & 3.43 & 3.45 & 3.47 & 3.32 & 3.43 & 3.54 & 3.51 \\
 & + SpecExtend &  & 3.48 & 3.65 & 3.69 & 3.71 & 3.44 & 3.65 & 3.78 & 3.75 \\
\ourrow \cellcolor{white}\multirow{-4}{*}{Qwen3-8B} & \cellcolor{white}+ \method & \cellcolor{white}\multirow{-4}{*}{7} & \best{3.52} & \best{3.78} & \best{3.89} & \best{3.96} & \best{3.48} & \best{3.78} & \best{3.98} & \best{3.99} \\
\bottomrule
\end{tabular}
\end{table*}
% ===== END tables/tab_aime_others.tex =====
\FloatBarrier

\paragraph{The distance task at 64K and 128K.}
\label{sec:appendix-distance-long}
The distance task of \cref{sec:distance-task} stops at 32K, while \cref{tab:main} reports results at 128K, so we extend it to 64K and 128K for the Qwen3.5-9B DFlash drafter, with the same 50 needles and distances of up to 120K tokens (\cref{tab:proximity-long}). The drop stays at the effective range of 4K: at 128K, moving the needle from 2K to 4K tokens back lowers $\tau$ from 11.11 to 4.81 on numbers, from 5.72 to 2.75 on the passage and from 4.09 to 3.38 on multi-doc QA. Changes of about the same factor keep the order of \cref{fig:distance-length}: at 128K, moving the needle from 512 to 7K tokens back lowers $\tau$ by 59\%, 60\% and 20\% in the three families, and growing the input from 8K to 128K with the needle 512 tokens back by 17\%, 35\% and 17\%. Within the range, distance costs little: from 128 to 2K tokens back, 1\%, 14\% and 6\%. Length weighs most on the passage: with the passage 512 tokens back, $\tau$ falls from 10.71 at 8K to 6.91 at 128K. With \method, $\tau$ changes little with distance or length on numbers (12.34--13.07 at 128K, 12.78--13.47 at 8K) and on multi-doc QA (5.42--5.92 at 128K, 5.34--5.56 at 8K). On the passage, it reaches 8.00--9.81 beyond the range at 128K, against 2.67--2.76 for the original drafter, and with the passage 512 tokens back it falls from 11.75 at 8K to 9.87. The proximity law thus holds at the lengths of our main results, and \method removes most of the loss with distance there; on the passage, part of the loss with length remains.

% ===== BEGIN tables/tab_proximity_long.tex =====
\begin{table}[h]
\centering
\caption{\tauval of the Qwen3.5-9B DFlash drafter on the distance task in inputs of 8K to 128K tokens, with the needle $d$ tokens back, for the original drafter and with \method. $R$: the drafter's effective range, 4K. --: the input is shorter than the distance. Bold: the better of each pair.}
\label{tab:proximity-long}
\small
\setlength{\tabcolsep}{5pt}
\begin{tabular}{ll rrrr rrrrrr}
\toprule
 & & \multicolumn{4}{c}{$d$ within $R$} & \multicolumn{6}{c}{$d$ beyond $R$} \\
\cmidrule(lr){3-6} \cmidrule(l){7-12}
Input & Drafter & 128 & 512 & 1K & 2K & 4K & 7K & 15K & 30K & 60K & 120K \\
\midrule
\multicolumn{12}{l}{\textit{numbers}} \\
\quad 8K & Original & \best{13.38} & \best{13.75} & \best{13.17} & \best{13.36} & 9.68 & 10.28 & -- & -- & -- & -- \\
\ourrow & \method & 13.36 & 13.47 & 12.78 & 12.91 & \best{13.10} & \best{13.15} & -- & -- & -- & -- \\
\quad 32K & Original & 12.34 & 12.17 & 12.37 & \best{12.67} & 8.81 & 8.58 & 8.82 & 7.73 & -- & -- \\
\ourrow & \method & \best{12.66} & \best{12.49} & \best{12.56} & 12.60 & \best{12.43} & \best{12.37} & \best{12.56} & \best{12.65} & -- & -- \\
\quad 64K & Original & 11.74 & 11.61 & 11.93 & 11.68 & 7.29 & 7.24 & 7.21 & 5.38 & 3.18 & -- \\
\ourrow & \method & \best{12.58} & \best{12.69} & \best{12.43} & \best{12.44} & \best{12.79} & \best{12.57} & \best{12.44} & \best{12.52} & \best{13.06} & -- \\
\quad 128K & Original & 11.26 & 11.42 & 11.32 & 11.11 & 4.81 & 4.67 & 4.06 & 3.36 & 2.75 & 2.62 \\
\ourrow & \method & \best{13.07} & \best{12.67} & \best{12.35} & \best{12.34} & \best{12.53} & \best{12.43} & \best{12.61} & \best{12.56} & \best{12.53} & \best{12.85} \\
\addlinespace[2pt]
\multicolumn{12}{l}{\textit{passage}} \\
\quad 8K & Original & \best{10.85} & 10.71 & 10.83 & 11.25 & 4.06 & 4.31 & -- & -- & -- & -- \\
\ourrow & \method & 10.59 & \best{11.75} & \best{11.57} & \best{12.01} & \best{12.14} & \best{12.69} & -- & -- & -- & -- \\
\quad 32K & Original & \best{9.10} & 9.76 & 9.93 & 8.74 & 3.24 & 3.27 & 3.18 & 3.21 & -- & -- \\
\ourrow & \method & 8.87 & \best{11.43} & \best{11.27} & \best{10.96} & \best{11.20} & \best{10.58} & \best{10.84} & \best{12.05} & -- & -- \\
\quad 64K & Original & 7.68 & 8.60 & 7.97 & 7.42 & 2.97 & 2.97 & 2.93 & 2.85 & 2.81 & -- \\
\ourrow & \method & \best{8.16} & \best{11.04} & \best{10.56} & \best{10.74} & \best{10.28} & \best{9.57} & \best{9.65} & \best{9.22} & \best{11.93} & -- \\
\quad 128K & Original & 6.63 & 6.91 & 7.04 & 5.72 & 2.75 & 2.76 & 2.75 & 2.72 & 2.69 & 2.67 \\
\ourrow & \method & \best{7.67} & \best{9.87} & \best{9.99} & \best{10.10} & \best{9.43} & \best{8.62} & \best{8.87} & \best{8.00} & \best{9.55} & \best{9.81} \\
\addlinespace[2pt]
\multicolumn{12}{l}{\textit{multi-doc QA}} \\
\quad 8K & Original & 4.97 & 4.90 & 4.99 & 4.92 & 4.26 & 4.33 & -- & -- & -- & -- \\
\ourrow & \method & \best{5.54} & \best{5.43} & \best{5.46} & \best{5.34} & \best{5.45} & \best{5.56} & -- & -- & -- & -- \\
\quad 32K & Original & 4.54 & 4.39 & 4.63 & 4.62 & 3.88 & 3.83 & 3.77 & 3.68 & -- & -- \\
\ourrow & \method & \best{5.38} & \best{5.74} & \best{5.52} & \best{5.76} & \best{5.72} & \best{5.83} & \best{5.69} & \best{5.80} & -- & -- \\
\quad 64K & Original & 4.49 & 4.61 & 4.52 & 4.60 & 3.64 & 3.64 & 3.69 & 3.55 & 3.49 & -- \\
\ourrow & \method & \best{5.45} & \best{5.83} & \best{5.86} & \best{5.92} & \best{5.74} & \best{5.63} & \best{5.76} & \best{5.69} & \best{5.83} & -- \\
\quad 128K & Original & 4.37 & 4.09 & 4.18 & 4.09 & 3.38 & 3.27 & 3.30 & 3.23 & 3.27 & 3.29 \\
\ourrow & \method & \best{5.63} & \best{5.68} & \best{5.73} & \best{5.76} & \best{5.67} & \best{5.71} & \best{5.82} & \best{5.54} & \best{5.92} & \best{5.42} \\
\bottomrule
\end{tabular}
\end{table}
% ===== END tables/tab_proximity_long.tex =====

\paragraph{DLite.}
\label{sec:appendix-dlite}
The concurrent DLite~\citep{xu2026dlite} trains a history-free drafter: it reads the target's hidden states around the current position and keeps no draft KV cache of earlier tokens.
We run its released drafters for Qwen3-4B, Qwen3-8B and Qwen3.5-9B with its own decoding code on RULER and AgentLongBench, on the rows and at the lengths of the other drafters (\cref{tab:ruler,tab:agentlongbench}); for AgentLongBench, we add top-p sampling to this code.
On RULER at 32K, DLite produces 2.63 and 2.91 tokens per step with the two Qwen3 targets, more than the six released drafters (1.67--2.29) and fewer than these drafters with \method (4.03--4.49).
At 128K with Qwen3.5-9B, it produces 3.54, against 3.53 for the DFlash drafter and 8.47 with \method; DLite drafts 7 tokens per step there and DFlash 15.
On AgentLongBench, it produces 2.87 and 2.82 at 32K, within the range of the six released drafters (1.84--2.97) and below these drafters with \method (3.60--4.39), and 3.74 at 128K with Qwen3.5-9B, against 5.42 for the DFlash drafter and 7.48 with \method.
The DFlash drafter for Qwen3.5-9B was trained on 40K-token inputs, while \citet{xu2026dlite} train DLite on sequences of at most 4,096 tokens.
Across these settings, DLite accepts more tokens than the released drafters in some and fewer in others, and in all of them fewer than these drafters with \method.

\paragraph{SpecExtend and the placement principle.}
\label{sec:appendix-specextend}
The placement principle also explains the results of SpecExtend, which lets the target choose chunks for the drafter: such a choice helps as far as it brings the needed text within the drafter's effective range. As in its code, the target's last layer scores the input by the attention of the newest token, averaged over all heads, and the 64 best chunks of 32 tokens are kept in input order and renumbered from zero. With Qwen3-4B DFlash at 32K, SpecExtend brings it there in only 7.7\% of the answer steps of \cref{tab:principle}. Within the range, its drafter accepts nearly as much as with \method, 3.43 against 4.15 tokens per step, and beyond it the two fall alike, to 1.27 and 1.33: where the needed text lands matters more than which method chooses it. With Qwen3.5-9B at 128K, SpecExtend brings the needed text within the range in 84.8\% of the answer steps and reaches 7.14 (\cref{tab:principle-9b}). \method, built from this principle, does so in 97.5\% and 100\% of the answer steps and reaches 4.35 and 9.70; \cref{tab:ablation,tab:ablation-more} give $\tau$ after each of its design choices.

\paragraph{More target models and per-task results.}
\label{sec:appendix-llama}
Besides the targets of \cref{tab:main}, we test Qwen3-8B, with the same three drafters as Qwen3-4B, Qwen3.5-27B, with its DFlash drafter ($k = 15$), and Llama-3.1-8B, with its DFlash drafter ($k = 9$).
\Cref{tab:ruler,tab:agentlongbench} give $\tau$ per RULER task and per AgentLongBench question type for all targets, these three included.
For Llama-3.1-8B, we also run the baselines and measure speed.
On RULER at 128K, Windowed and SpecExtend reach 1.87 and 2.29 tokens per step, against 1.29 for the original drafter and 3.32 with \method.
In SGLang at 128K, \method decodes 3.0$\times$ faster than the target alone, against 1.3$\times$ for the original drafter, 1.9$\times$ for Windowed and 2.3$\times$ for SpecExtend (\cref{tab:speed-llama}).
On AgentLongBench at 128K, \method raises $\tau$ from 1.51 to 3.96, against 3.09 with Windowed and 3.54 with SpecExtend.
This target has no thinking mode and answers few of these questions correctly.

% ===== BEGIN tables/tab_speed_llama.tex =====
\begin{table}[h]
\centering
\caption{Llama-3.1-8B with its DFlash drafter on RULER at 128K: \tauval and speedup over the target alone in SGLang, measured as in \cref{fig:speed}. Bold: the best per column.}
\label{tab:speed-llama}
\small
\setlength{\tabcolsep}{5pt}
\begin{tabular}{l rr}
\toprule
Drafting at 128K & \tauval & Speedup ($\times$) \\
\midrule
Original & 1.29 & 1.3 \\
+ Windowed & 1.87 & 1.9 \\
+ SpecExtend & 2.29 & 2.3 \\
\ourrow + \method & \best{3.32} & \best{3.0} \\
\bottomrule
\end{tabular}
\end{table}
% ===== END tables/tab_speed_llama.tex =====

% ===== BEGIN tables/tab_ruler_tasks.tex =====
\begin{table*}[!b]
\centering
\caption{\tauval on each RULER task, with the lengths and baselines of \cref{tab:main}. NIAH: needle in a haystack with a single needle (S), multiple keys (MK), values (MV) or queries (MQ); VT: variable tracking; CWE and FWE: common and frequent words extraction; Avg.: mean over the 13 tasks. $k$: draft tokens per step. Bold: the best per drafter and column. DLite: the released drafters of \citet{xu2026dlite}, run with their own code.}
\label{tab:ruler}
\small
\setlength{\tabcolsep}{2.6pt}
\begin{tabular}{lllc *{14}{r}}
\toprule
 & & & & \multicolumn{8}{c}{NIAH} & & \multicolumn{2}{c}{Aggregation} & \multicolumn{2}{c}{QA} & \\
\cmidrule(lr){5-12}\cmidrule(lr){14-15}\cmidrule(lr){16-17}
Target & Len & Drafter & $k$ & S1 & S2 & S3 & MK1 & MK2 & MK3 & MV & MQ & VT & CWE & FWE & 1 & 2 & Avg. \\
\midrule
 &  & EAGLE-3 &  & 2.62 & 2.13 & 2.02 & 2.42 & 2.08 & 1.68 & 2.32 & 2.64 & 1.51 & 2.45 & 3.20 & 1.80 & 2.10 & 2.23 \\
 &  & + Windowed &  & 1.70 & 1.68 & 1.60 & 1.92 & 1.88 & 1.62 & 1.93 & 2.21 & 1.18 & 2.99 & 3.83 & 1.84 & 1.92 & 2.02 \\
 &  & + SpecExtend &  & 4.18 & 2.47 & 2.78 & 2.24 & 1.81 & 1.64 & 2.28 & 2.49 & 2.29 & \best{3.13} & \best{3.92} & 1.99 & 1.99 & 2.56 \\
\ourrow \cellcolor{white} & \cellcolor{white} & \cellcolor{white}+ \method & \cellcolor{white}\multirow{-4}{*}{7} & \best{5.01} & \best{4.53} & \best{6.47} & \best{4.86} & \best{3.39} & \best{4.93} & \best{4.44} & \best{4.41} & \best{2.82} & 3.06 & 3.65 & \best{2.50} & \best{2.32} & \best{4.03} \\
\addlinespace[3pt]
 &  & DFlash &  & 1.80 & 1.40 & 1.33 & 1.53 & 1.67 & 1.29 & 1.68 & 1.81 & 1.32 & 1.89 & 2.30 & 1.71 & 1.93 & 1.67 \\
 &  & + Windowed &  & 1.63 & 1.57 & 1.45 & 1.48 & 1.72 & 1.54 & 1.92 & 2.20 & 1.16 & 3.39 & 3.46 & 2.09 & 1.86 & 1.96 \\
 &  & + SpecExtend &  & 3.48 & 2.34 & 2.56 & 1.85 & 1.74 & 1.59 & 2.17 & 2.46 & 2.01 & 3.38 & 3.57 & 2.12 & 2.04 & 2.41 \\
\ourrow \cellcolor{white} & \cellcolor{white} & \cellcolor{white}+ \method & \cellcolor{white}\multirow{-4}{*}{7} & \best{5.01} & \best{4.00} & \best{5.66} & \best{3.44} & \best{3.92} & \best{5.28} & \best{4.74} & \best{4.66} & \best{2.43} & \best{3.47} & \best{4.07} & \best{3.11} & \best{2.55} & \best{4.03} \\
\addlinespace[3pt]
 &  & DSpark &  & 1.73 & 1.77 & 1.54 & 1.91 & 1.78 & 1.41 & 1.91 & 2.15 & 1.29 & 2.72 & 2.52 & 1.98 & 1.94 & 1.90 \\
 &  & + Windowed &  & 1.72 & 1.63 & 1.52 & 1.68 & 1.82 & 1.60 & 2.09 & 2.37 & 1.15 & 3.79 & 3.68 & 2.27 & 2.11 & 2.11 \\
 &  & + SpecExtend &  & 4.20 & 2.55 & 2.53 & 1.97 & 1.80 & 1.66 & 2.41 & 2.67 & 2.22 & \best{3.87} & 4.21 & 2.35 & 2.20 & 2.67 \\
\ourrow \cellcolor{white} & \cellcolor{white} & \cellcolor{white}+ \method & \cellcolor{white}\multirow{-4}{*}{7} & \best{5.01} & \best{4.33} & \best{6.67} & \best{4.72} & \best{4.19} & \best{6.05} & \best{5.44} & \best{5.08} & \best{2.37} & 3.74 & \best{4.22} & \best{3.28} & \best{2.62} & \best{4.44} \\
\addlinespace[3pt]
\multirow{-13}{*}[4.5pt]{Qwen3-4B} & \multirow{-13}{*}[4.5pt]{32K} & DLite & 7 & 3.51 & 2.86 & 2.33 & 3.09 & 3.17 & 2.53 & 3.02 & 2.70 & 1.43 & 2.85 & 2.22 & 2.59 & 1.92 & 2.63 \\
\midrule
 &  & EAGLE-3 &  & 1.61 & 1.82 & 1.75 & 1.72 & 1.66 & 1.59 & 1.83 & 2.04 & 1.22 & 2.41 & 2.75 & 1.67 & 2.04 & 1.85 \\
 &  & + Windowed &  & 1.43 & 1.57 & 1.54 & 1.60 & 1.60 & 1.55 & 1.99 & 2.48 & 1.17 & 3.06 & 3.88 & 1.65 & 1.90 & 1.95 \\
 &  & + SpecExtend &  & 3.33 & 2.92 & 3.95 & 2.53 & 1.50 & 1.58 & 3.20 & 2.92 & 2.30 & 3.55 & \best{4.02} & 1.71 & 2.02 & 2.73 \\
\ourrow \cellcolor{white} & \cellcolor{white} & \cellcolor{white}+ \method & \cellcolor{white}\multirow{-4}{*}{7} & \best{4.86} & \best{4.92} & \best{6.49} & \best{4.47} & \best{3.39} & \best{5.31} & \best{4.84} & \best{4.44} & \best{2.73} & \best{3.56} & 3.97 & \best{2.43} & \best{2.50} & \best{4.15} \\
\addlinespace[3pt]
 &  & DFlash &  & 1.79 & 2.21 & 1.84 & 2.21 & 1.69 & 1.40 & 2.01 & 2.45 & 1.34 & 2.36 & 2.14 & 1.58 & 1.94 & 1.92 \\
 &  & + Windowed &  & 1.65 & 1.79 & 1.57 & 1.78 & 1.71 & 1.55 & 2.08 & 2.60 & 1.20 & \best{3.99} & 3.69 & 1.85 & 2.00 & 2.11 \\
 &  & + SpecExtend &  & 3.60 & 3.31 & 3.86 & 2.68 & 1.80 & 1.59 & 3.22 & 3.00 & 2.38 & 3.87 & 3.77 & 1.90 & 2.11 & 2.85 \\
\ourrow \cellcolor{white} & \cellcolor{white} & \cellcolor{white}+ \method & \cellcolor{white}\multirow{-4}{*}{7} & \best{5.03} & \best{5.00} & \best{6.42} & \best{4.81} & \best{4.19} & \best{5.60} & \best{4.95} & \best{4.79} & \best{2.67} & 3.73 & \best{4.11} & \best{2.56} & \best{2.61} & \best{4.34} \\
\addlinespace[3pt]
 &  & DSpark &  & 2.16 & 2.27 & 2.16 & 2.22 & 1.87 & 1.49 & 2.44 & 2.97 & 1.39 & 4.01 & 2.71 & 1.95 & 2.19 & 2.29 \\
 &  & + Windowed &  & 1.70 & 1.82 & 1.55 & 1.76 & 1.77 & 1.56 & 2.19 & 2.73 & 1.18 & \best{4.35} & 3.57 & 1.97 & 2.03 & 2.17 \\
 &  & + SpecExtend &  & 3.82 & 3.41 & 3.86 & 2.74 & 1.86 & 1.59 & 3.11 & 3.18 & 2.44 & 4.31 & 3.84 & 2.06 & 2.13 & 2.95 \\
\ourrow \cellcolor{white} & \cellcolor{white} & \cellcolor{white}+ \method & \cellcolor{white}\multirow{-4}{*}{7} & \best{5.03} & \best{4.98} & \best{6.64} & \best{4.84} & \best{4.41} & \best{5.60} & \best{5.32} & \best{5.13} & \best{2.77} & 4.05 & \best{4.18} & \best{2.72} & \best{2.65} & \best{4.49} \\
\addlinespace[3pt]
\multirow{-13}{*}[4.5pt]{Qwen3-8B} & \multirow{-13}{*}[4.5pt]{32K} & DLite & 7 & 3.64 & 3.45 & 2.56 & 3.37 & 3.18 & 2.64 & 3.44 & 3.15 & 1.75 & 3.43 & 2.17 & 2.58 & 2.52 & 2.91 \\
\midrule
 &  & DFlash &  & 1.15 & 1.36 & 1.07 & 1.40 & 1.34 & 1.19 & 1.50 & 1.44 & 1.03 & 1.69 & 1.32 & 1.10 & 1.16 & 1.29 \\
 &  & + Windowed &  & 1.25 & 1.61 & 1.31 & 1.78 & 1.13 & 1.49 & 2.82 & 2.51 & 1.11 & 3.54 & 2.85 & 1.45 & 1.47 & 1.87 \\
 &  & + SpecExtend &  & 1.80 & 1.91 & 3.22 & 2.31 & 1.16 & 1.39 & 3.60 & 2.91 & 1.69 & 3.78 & \best{2.92} & 1.58 & 1.53 & 2.29 \\
\ourrow \cellcolor{white}\multirow{-4}{*}{Llama-3.1-8B} & \cellcolor{white}\multirow{-4}{*}{128K} & \cellcolor{white}+ \method & \cellcolor{white}\multirow{-4}{*}{9} & \best{2.74} & \best{3.96} & \best{5.91} & \best{3.93} & \best{1.71} & \best{2.66} & \best{4.33} & \best{4.01} & \best{2.29} & \best{3.86} & 2.91 & \best{2.54} & \best{2.34} & \best{3.32} \\
\midrule
 &  & DFlash &  & 3.04 & 3.14 & 2.62 & 3.40 & 2.95 & 2.66 & 4.05 & 5.20 & 1.95 & 5.03 & 6.13 & 2.87 & 2.92 & 3.53 \\
 &  & + Windowed &  & 2.61 & 2.75 & 2.34 & 2.81 & 3.04 & 2.53 & 3.15 & 4.18 & 1.76 & 4.82 & 6.56 & 2.65 & 3.01 & 3.25 \\
 &  & + SpecExtend &  & 5.50 & 5.42 & 10.20 & 5.67 & 5.23 & 5.02 & \best{11.05} & 11.88 & 4.31 & 5.43 & 6.82 & 3.32 & 3.32 & 6.40 \\
\ourrow \cellcolor{white} & \cellcolor{white} & \cellcolor{white}+ \method & \cellcolor{white}\multirow{-4}{*}{15} & \best{7.75} & \best{9.78} & \best{12.28} & \best{10.84} & \best{9.63} & \best{8.68} & 10.39 & \best{12.70} & \best{5.25} & \best{5.49} & \best{7.32} & \best{5.39} & \best{4.64} & \best{8.47} \\
\addlinespace[3pt]
\multirow{-5}{*}[1.5pt]{Qwen3.5-9B} & \multirow{-5}{*}[1.5pt]{128K} & DLite & 7 & 4.13 & 3.59 & 3.17 & 3.39 & 3.59 & 3.29 & 4.74 & 3.92 & 2.49 & 3.53 & 3.24 & 3.58 & 3.36 & 3.54 \\
\midrule
 &  & DFlash &  & 2.93 & 3.29 & 2.59 & 3.32 & 3.36 & 2.48 & 3.80 & 5.02 & 2.20 & 4.55 & 4.83 & 3.18 & 3.39 & 3.46 \\
 &  & + Windowed &  & 2.54 & 3.15 & 1.99 & 2.72 & 3.20 & 2.37 & 3.12 & 4.09 & 1.75 & 4.12 & 5.57 & 3.10 & 3.59 & 3.18 \\
 &  & + SpecExtend &  & 5.50 & 4.54 & 10.01 & 5.53 & 5.53 & 6.24 & 7.36 & 12.62 & 5.54 & 4.78 & \best{5.91} & 3.81 & 4.04 & 6.26 \\
\ourrow \cellcolor{white}\multirow{-4}{*}{Qwen3.5-27B} & \cellcolor{white}\multirow{-4}{*}{128K} & \cellcolor{white}+ \method & \cellcolor{white}\multirow{-4}{*}{15} & \best{9.44} & \best{5.89} & \best{12.19} & \best{10.61} & \best{9.79} & \best{9.29} & \best{8.37} & \best{12.68} & \best{5.67} & \best{4.92} & 5.82 & \best{5.39} & \best{5.29} & \best{8.10} \\
\midrule
 &  & DFlash &  & 4.62 & 3.77 & 3.26 & 4.10 & 3.78 & 2.88 & 5.09 & 5.57 & 2.73 & 4.98 & \best{5.11} & 3.56 & 3.38 & 4.06 \\
 &  & + Windowed &  & 2.75 & 2.64 & 1.88 & 2.82 & 3.09 & 2.28 & 3.17 & 3.75 & 1.93 & 4.74 & 4.41 & 2.73 & 3.07 & 3.02 \\
 &  & + SpecExtend &  & 5.46 & 5.46 & \best{6.74} & 5.65 & 5.57 & 5.20 & 10.12 & 8.33 & 5.42 & 5.08 & 4.89 & 3.37 & 3.48 & 5.75 \\
\ourrow \cellcolor{white}\multirow{-4}{*}{Qwen3.6-27B} & \cellcolor{white}\multirow{-4}{*}{128K} & \cellcolor{white}+ \method & \cellcolor{white}\multirow{-4}{*}{15} & \best{11.00} & \best{10.39} & 6.69 & \best{10.83} & \best{8.97} & \best{7.37} & \best{10.71} & \best{9.12} & \best{5.84} & \best{5.52} & 4.80 & \best{5.59} & \best{4.77} & \best{7.81} \\
\bottomrule
\end{tabular}
\end{table*}
% ===== END tables/tab_ruler_tasks.tex =====
% ===== BEGIN tables/tab_agentlongbench.tex =====
\begin{table*}[t]
\centering
\caption{\tauval on AgentLongBench by question type, with the lengths and baselines of \cref{tab:main}, up to 4,096 new tokens and thinking as the chat template sets it. A cell averages one question type over the four settings (knowledge-intensive or knowledge-free, concise or verbose tool responses) that fit the window. Tool output: count frequency, find duplicates, find target offsets; environment feedback: count correctness, count frequency, round with the largest value, weighted summation; Inter.: intersection; Avg.: mean over the eight types. $k$: draft tokens per step. Bold: the best per drafter and column. DLite: the released drafters of \citet{xu2026dlite}, run with their own code, to which we add top-p sampling.}
\label{tab:agentlongbench}
\small
\setlength{\tabcolsep}{4.5pt}
\begin{tabular}{lllc *{9}{r}}
\toprule
 & & & & \multicolumn{3}{c}{Tool output} & \multicolumn{4}{c}{Environment feedback} & \multicolumn{1}{c}{Final} & \\
\cmidrule(lr){5-7}\cmidrule(lr){8-11}\cmidrule(lr){12-12}
Target & Len & Drafter & $k$ & Freq. & Dup. & Offs. & Corr. & Freq. & Round & Sum & Inter. & Avg. \\
\midrule
 &  & EAGLE-3 &  & 2.57 & 2.56 & 2.94 & 2.62 & 2.81 & 3.10 & 2.93 & 2.66 & 2.77 \\
 &  & + Windowed &  & 2.47 & 2.62 & 2.59 & 2.86 & 3.05 & 3.19 & 3.09 & 2.67 & 2.82 \\
 &  & + SpecExtend &  & 2.93 & 2.92 & 3.00 & \best{3.27} & \best{3.32} & \best{3.64} & \best{3.64} & 3.05 & 3.22 \\
\ourrow \cellcolor{white} & \cellcolor{white} & \cellcolor{white}+ \method & \cellcolor{white}\multirow{-4}{*}{7} & \best{3.90} & \best{3.82} & \best{4.61} & 3.25 & 3.27 & 3.35 & 3.58 & \best{3.67} & \best{3.68} \\
\addlinespace[3pt]
 &  & DFlash &  & 1.97 & 1.94 & 2.09 & 1.63 & 1.68 & 1.78 & 1.71 & 1.91 & 1.84 \\
 &  & + Windowed &  & 2.64 & 2.60 & 2.57 & 2.92 & 3.04 & 3.23 & 3.10 & 2.74 & 2.86 \\
 &  & + SpecExtend &  & 2.83 & 2.76 & 2.96 & 3.02 & 3.04 & 3.26 & 3.34 & 2.81 & 3.00 \\
\ourrow \cellcolor{white} & \cellcolor{white} & \cellcolor{white}+ \method & \cellcolor{white}\multirow{-4}{*}{7} & \best{4.35} & \best{4.18} & \best{5.06} & \best{3.30} & \best{3.37} & \best{3.56} & \best{3.72} & \best{4.03} & \best{3.95} \\
\addlinespace[3pt]
 &  & DSpark &  & 2.69 & 2.59 & 2.82 & 2.38 & 2.41 & 2.59 & 2.56 & 2.60 & 2.58 \\
 &  & + Windowed &  & 2.96 & 2.85 & 2.80 & 3.37 & 3.48 & 3.75 & 3.72 & 2.98 & 3.24 \\
 &  & + SpecExtend &  & 3.13 & 3.21 & 3.21 & 3.70 & 3.64 & 3.94 & 4.04 & 3.30 & 3.52 \\
\ourrow \cellcolor{white} & \cellcolor{white} & \cellcolor{white}+ \method & \cellcolor{white}\multirow{-4}{*}{7} & \best{4.86} & \best{4.40} & \best{5.51} & \best{3.78} & \best{3.72} & \best{4.03} & \best{4.22} & \best{4.57} & \best{4.39} \\
\addlinespace[3pt]
\multirow{-13}{*}[4.5pt]{Qwen3-4B} & \multirow{-13}{*}[4.5pt]{32K} & DLite & 7 & 3.05 & 2.98 & 3.20 & 2.60 & 2.61 & 2.79 & 2.89 & 2.84 & 2.87 \\
\midrule
 &  & EAGLE-3 &  & 2.24 & 2.22 & 2.50 & 2.09 & 2.11 & 2.41 & 2.38 & 2.37 & 2.29 \\
 &  & + Windowed &  & 2.37 & 2.44 & 2.39 & 2.57 & 2.65 & 2.86 & 2.87 & 2.51 & 2.58 \\
 &  & + SpecExtend &  & 2.81 & 2.84 & 2.78 & \best{3.23} & \best{3.26} & \best{3.46} & \best{3.61} & 2.99 & 3.12 \\
\ourrow \cellcolor{white} & \cellcolor{white} & \cellcolor{white}+ \method & \cellcolor{white}\multirow{-4}{*}{7} & \best{3.91} & \best{3.66} & \best{4.86} & 2.97 & 3.06 & 3.29 & 3.46 & \best{3.55} & \best{3.60} \\
\addlinespace[3pt]
 &  & DFlash &  & 2.29 & 2.22 & 2.41 & 2.18 & 2.19 & 2.36 & 2.38 & 2.32 & 2.29 \\
 &  & + Windowed &  & 2.59 & 2.69 & 2.47 & 2.87 & 2.95 & 3.10 & 3.18 & 2.83 & 2.83 \\
 &  & + SpecExtend &  & 2.78 & 2.85 & 2.87 & 3.15 & 3.09 & 3.31 & 3.37 & 2.87 & 3.04 \\
\ourrow \cellcolor{white} & \cellcolor{white} & \cellcolor{white}+ \method & \cellcolor{white}\multirow{-4}{*}{7} & \best{4.12} & \best{3.95} & \best{5.20} & \best{3.21} & \best{3.16} & \best{3.39} & \best{3.60} & \best{3.93} & \best{3.82} \\
\addlinespace[3pt]
 &  & DSpark &  & 2.90 & 2.89 & 2.98 & 2.89 & 2.94 & 3.09 & 3.17 & 2.93 & 2.97 \\
 &  & + Windowed &  & 2.87 & 2.92 & 2.57 & 3.38 & 3.43 & 3.63 & 3.72 & 3.11 & 3.20 \\
 &  & + SpecExtend &  & 3.09 & 3.12 & 2.99 & 3.61 & \best{3.69} & 3.81 & 3.97 & 3.29 & 3.45 \\
\ourrow \cellcolor{white} & \cellcolor{white} & \cellcolor{white}+ \method & \cellcolor{white}\multirow{-4}{*}{7} & \best{4.43} & \best{4.33} & \best{5.63} & \best{3.64} & 3.67 & \best{3.89} & \best{4.04} & \best{4.17} & \best{4.22} \\
\addlinespace[3pt]
\multirow{-13}{*}[4.5pt]{Qwen3-8B} & \multirow{-13}{*}[4.5pt]{32K} & DLite & 7 & 2.84 & 2.94 & 3.19 & 2.59 & 2.60 & 2.82 & 2.83 & 2.74 & 2.82 \\
\midrule
 &  & DFlash &  & 1.53 & 1.53 & 1.49 & 1.36 & 1.51 & 1.37 & 1.84 & 1.44 & 1.51 \\
 &  & + Windowed &  & 2.96 & 3.78 & 2.53 & 2.96 & 3.48 & 2.47 & 3.76 & 2.77 & 3.09 \\
 &  & + SpecExtend &  & 3.63 & 4.37 & 3.02 & 3.29 & 3.79 & 2.57 & 4.21 & 3.47 & 3.54 \\
\ourrow \cellcolor{white}\multirow{-4}{*}{Llama-3.1-8B} & \cellcolor{white}\multirow{-4}{*}{128K} & \cellcolor{white}+ \method & \cellcolor{white}\multirow{-4}{*}{9} & \best{4.05} & \best{5.05} & \best{3.65} & \best{3.50} & \best{4.27} & \best{2.85} & \best{4.38} & \best{3.94} & \best{3.96} \\
\midrule
 &  & DFlash &  & 3.68 & 3.92 & 3.99 & 5.29 & 8.03 & 7.23 & 7.25 & 4.01 & 5.42 \\
 &  & + Windowed &  & 3.27 & 3.50 & 3.57 & 5.12 & 8.36 & 6.95 & 6.97 & 3.84 & 5.20 \\
 &  & + SpecExtend &  & 5.43 & 5.56 & 5.72 & 6.18 & 8.90 & 8.23 & 8.33 & 5.57 & 6.74 \\
\ourrow \cellcolor{white} & \cellcolor{white} & \cellcolor{white}+ \method & \cellcolor{white}\multirow{-4}{*}{15} & \best{6.19} & \best{6.70} & \best{6.50} & \best{6.55} & \best{9.60} & \best{9.23} & \best{8.80} & \best{6.24} & \best{7.48} \\
\addlinespace[3pt]
\multirow{-5}{*}[1.5pt]{Qwen3.5-9B} & \multirow{-5}{*}[1.5pt]{128K} & DLite & 7 & 3.53 & 3.66 & 3.53 & 3.59 & 3.99 & 4.17 & 4.01 & 3.43 & 3.74 \\
\midrule
 &  & DFlash &  & 4.01 & 4.41 & 4.29 & 5.14 & 7.47 & 6.26 & 6.00 & 5.13 & 5.34 \\
 &  & + Windowed &  & 3.51 & 3.54 & 3.46 & 5.46 & 7.57 & 6.74 & 6.44 & 4.70 & 5.18 \\
 &  & + SpecExtend &  & 5.79 & 5.93 & 5.85 & 5.98 & 8.67 & 7.61 & \best{7.35} & 6.69 & 6.73 \\
\ourrow \cellcolor{white}\multirow{-4}{*}{Qwen3.5-27B} & \cellcolor{white}\multirow{-4}{*}{128K} & \cellcolor{white}+ \method & \cellcolor{white}\multirow{-4}{*}{15} & \best{6.98} & \best{7.33} & \best{7.20} & \best{6.16} & \best{9.93} & \best{8.17} & 7.26 & \best{8.25} & \best{7.66} \\
\midrule
 &  & DFlash &  & 5.99 & 6.10 & 6.18 & 5.92 & 7.73 & 6.80 & 6.45 & 6.14 & 6.41 \\
 &  & + Windowed &  & 3.93 & 4.02 & 3.75 & 5.61 & 7.29 & 6.50 & 6.36 & 4.38 & 5.23 \\
 &  & + SpecExtend &  & 6.36 & 6.61 & 6.73 & 6.15 & 8.26 & 7.03 & 6.83 & 6.53 & 6.81 \\
\ourrow \cellcolor{white}\multirow{-4}{*}{Qwen3.6-27B} & \cellcolor{white}\multirow{-4}{*}{128K} & \cellcolor{white}+ \method & \cellcolor{white}\multirow{-4}{*}{15} & \best{8.21} & \best{8.15} & \best{8.79} & \best{6.30} & \best{8.87} & \best{7.36} & \best{6.94} & \best{8.18} & \best{7.85} \\
\bottomrule
\end{tabular}
\end{table*}
% ===== END tables/tab_agentlongbench.tex =====

\FloatBarrier%

\paragraph{A fine-tuned drafter on the distance task.}
\label{sec:appendix-distance-ft}
No released drafter shows whether training on longer texts lets a drafter use text that lies farther back: all 12 have a range of 4K or less, set by the attention window for those trained on longer inputs. We therefore repeat the distance task in a 32K input with a drafter that has no such window, our fine-tune of Qwen3-4B DFlash on documents of up to 32K tokens (\cref{tab:alternatives}). By the definition of \cref{sec:knee}, its range is 32K, its training length. \Cref{tab:proximity-ft} gives the result: the drop moves from 4K towards 32K. On numbers, the fine-tuned drafter produces 7.30 tokens per step with the needle 128 tokens back, still 7.08 at 7K, then 6.10 at 15K and 3.27 at 30K; the released drafter is down from 4.78 to 1.71 at 7K. In relative terms the two fall alike. Dividing $\tau$ by its value at 128 tokens and averaging the three families as in \cref{tab:effective-range}, the fine-tuned drafter keeps 73\% at 15K, half its range, and 52\% at 30K, about its whole range; the released drafter keeps 79\% at 2K and 59\% at 4K. The fine-tuned drafter's training documents grow rare towards its range: 94\% of them are longer than 7K tokens, 25\% longer than 15K and 1\% longer than 30K. On the passage, it starts to fall at 4K already (5.81, against 6.61 at 128 tokens). Length costs the fine-tuned drafter little, since a 32K input lies wholly within its range: with the numbers 512 tokens back, it produces 7.54 tokens per step in an 8K input and 7.17 in a 32K input. The released drafter falls from 7.50 to 4.57, because most of a 32K input lies beyond its range; this is the part of the loss with length that the distance cap of \cref{sec:clamp} removes, and what remains is the dilution of Cause 2. It is also why the released drafter is lower in \cref{tab:proximity-ft} even with the needle 128 tokens back. \method lifts the released drafter to the level of the fine-tuned one without training, 6.35--7.71 on numbers at every distance, and keeps the fine-tuned one at 6.98--7.71, where alone it ends at 3.27. On RULER at 32K, \method is likewise ahead of this fine-tune, 4.03 against 3.32 (\cref{tab:alternatives}). Training on longer texts thus extends the effective range, as Cause 1 of \cref{sec:exposure} predicts, and \method still helps at the distances that few training texts reach.

% ===== BEGIN tables/tab_proximity_ft.tex =====
\begin{table}[h]
\centering
\caption{\tauval of Qwen3-4B DFlash on the distance task: the released drafter, trained on sequences of up to 4K tokens, and our fine-tune on documents of up to 32K tokens, each alone and with \method (shaded). The needle lies $d$ tokens back in a 32K input; last column: 512 tokens back in an 8K input. Bold: the better of a drafter alone and with \method. \method's dip at 2K: \cref{sec:appendix-ablation}.}
\label{tab:proximity-ft}
\small
\setlength{\tabcolsep}{5pt}
\begin{tabular}{l rrrrrrrr r}
\toprule
 & \multicolumn{8}{c}{Distance $d$ in a 32K input} & 8K input \\
\cmidrule(lr){2-9} \cmidrule(l){10-10}
Drafter & 128 & 512 & 1K & 2K & 4K & 7K & 15K & 30K & $d = 512$ \\
\midrule
\multicolumn{10}{l}{\textit{numbers}} \\
\quad Released & 4.78 & 4.57 & 4.21 & 3.17 & 2.20 & 1.71 & 1.38 & 1.38 & 7.50 \\
\ourrow \quad + \method & \best{7.65} & \best{7.41} & \best{7.44} & \best{6.35} & \best{7.41} & \best{7.26} & \best{7.71} & \best{7.65} & \best{7.69} \\
\quad Fine-tuned & 7.30 & 7.17 & 7.24 & \best{7.06} & 7.03 & 7.08 & 6.10 & 3.27 & 7.54 \\
\ourrow \quad + \method & \best{7.48} & \best{7.33} & \best{7.31} & 6.98 & \best{7.29} & \best{7.39} & \best{7.62} & \best{7.71} & \best{7.61} \\
\addlinespace[2pt]
\multicolumn{10}{l}{\textit{passage}} \\
\quad Released & 3.75 & 3.66 & 3.47 & 2.90 & 1.69 & 1.60 & 1.30 & 1.29 & 6.04 \\
\ourrow \quad + \method & \best{6.80} & \best{6.72} & \best{6.78} & \best{3.72} & \best{6.30} & \best{6.05} & \best{6.44} & \best{6.29} & \best{6.76} \\
\quad Fine-tuned & 6.61 & 6.62 & 6.74 & \best{6.52} & 5.81 & 5.22 & 3.48 & 2.05 & 6.74 \\
\ourrow \quad + \method & \best{6.78} & \best{6.76} & \best{6.85} & 6.14 & \best{6.57} & \best{6.51} & \best{6.49} & \best{6.31} & \best{6.85} \\
\addlinespace[2pt]
\multicolumn{10}{l}{\textit{multi-doc QA}} \\
\quad Released & 2.35 & 2.28 & 2.32 & 2.19 & 1.98 & 1.98 & 1.89 & 1.82 & 3.62 \\
\ourrow \quad + \method & \best{4.18} & \best{3.94} & \best{3.95} & \best{3.64} & \best{3.96} & \best{4.03} & \best{3.90} & \best{3.88} & \best{4.32} \\
\quad Fine-tuned & 3.68 & 3.49 & 3.55 & 3.46 & 3.43 & 3.46 & 3.09 & 2.92 & 4.32 \\
\ourrow \quad + \method & \best{4.14} & \best{3.97} & \best{3.96} & \best{3.90} & \best{3.99} & \best{4.13} & \best{3.95} & \best{3.96} & \best{4.44} \\
\bottomrule
\end{tabular}
\end{table}
% ===== END tables/tab_proximity_ft.tex =====
% ===== END latex/Appendix.tex =====

\end{document}